\PassOptionsToPackage{most,breakable}{tcolorbox}
\PassOptionsToPackage{dvipsnames,table}{xcolor}
\PassOptionsToPackage{numbers,sort&compress}{natbib}
\documentclass[11pt]{article}

\usepackage[preprint]{ropedia}

\usepackage[T1]{fontenc}
\usepackage[utf8]{inputenc}
\usepackage{amsmath,amssymb}
\usepackage{amsfonts}
\usepackage{mathpazo}
\usepackage[xcharter,bigdelims,vvarbb]{newtxmath}
\usepackage[scaled]{helvet}
\usepackage[scaled=1.1]{zlmtt}
\usepackage{pifont}
\usepackage{booktabs}
\usepackage{multirow}
\usepackage{tabularx}
\usepackage{subcaption}
\usepackage[export]{adjustbox}
\usepackage{makecell}
\usepackage{enumitem}
\usepackage{titletoc}
\usepackage{wrapfig}
\usepackage{nicefrac}
\usepackage{microtype}
\usepackage{graphicx}
\usepackage{capt-of}
\usepackage{xspace}
\usepackage{float}
\usepackage{listings}
\usepackage{longtable}
\usepackage{xurl}
\setlist[itemize]{leftmargin=2em}

\usepackage{tikz}
\usepackage{array}
\usepackage{tcolorbox}
\usepackage{threeparttable}

\newcommand{\projecttitle}{Ego Hands' Last Exam\xspace}

\newcommand{\benchmark}{EHLE\xspace} %
\newcommand{\baseline}{RopediaXHand\xspace} %
\newcommand{\baselinemono}{RopediaXHand-Mono\xspace} %
\newcommand{\baselinestereo}{RopediaXHand-Stereo\xspace} %
\newcommand{\baselinedet}{RopediaXHand-Detector\xspace} %
\newcommand{\method}{\benchmark} %

\definecolor{rpink}{HTML}{3D3A38}      %
\definecolor{rpgreen}{HTML}{4F8F35}    %
\definecolor{rpcoral}{HTML}{B4564A}    %
\definecolor{rptan}{HTML}{B08A3E}      %
\definecolor{rpblue}{HTML}{2D76A3}     %
\definecolor{rpgrey}{HTML}{6B7177}     %
\definecolor{codebg}{HTML}{F6F4EE}     %
\definecolor{oursbg}{HTML}{E2EFD6}     %
\colorlet{dahaccent}{ropediadeepgreen}

\colorlet{findingback}{oursbg}
\colorlet{findingframe}{ropediadeepgreen}
\colorlet{findingaccent}{ropediaaccent}

\newtcolorbox{findingquote}{enhanced, breakable, left=6pt, right=6pt, top=4pt, bottom=4pt,
  colback=findingback, colframe=findingframe, coltext=ropediaink, boxrule=0pt,
  borderline west={1.3pt}{0pt}{findingaccent}, arc=1pt, outer arc=1pt, before skip=6pt, after skip=6pt}

\newcommand{\runin}[1]{\par\medskip\noindent{\sffamily\bfseries\color{dahaccent}#1}\enspace}

\newcommand{\blocktitle}[2][rpink]{\rule{0pt}{2.5ex}{\scriptsize\sffamily\bfseries\color{#1}#2}}

\lstdefinestyle{ropedia}{
  language=Python, basicstyle=\ttfamily\small\color{rpink},
  backgroundcolor=\color{codebg}, frame=leftline, framerule=1.6pt,
  rulecolor=\color{dahaccent}, framesep=6pt, xleftmargin=8pt,
  aboveskip=5pt, belowskip=3pt, columns=fullflexible, keepspaces=true,
  showstringspaces=false, breaklines=true,
  keywordstyle=\color{rpblue}\bfseries, stringstyle=\color{rptan},
  commentstyle=\color{rpgrey}\itshape, morekeywords={self}}
\makeatletter\renewcommand\@seccntformat[1]{\csname the#1\endcsname.\quad}\makeatother

\usepackage[normalem]{ulem}

\RequirePackage{xfp}
\definecolor{heatbase}{HTML}{234F13}

\newcommand{\heatcellpct}[3]{\cellcolor{heatbase!#1!white}{\ifnum#1>73\relax\color{white}\else\color{black}\fi#3{#2}}}
\newcommand{\heatcell}[4]{\heatcellpct{\fpeval{round(100*max(0,min(1,(#1-#2)/(#3-#2)))^2,0)}}{#1}{#4}}   %
\newcommand{\heatcellr}[4]{\heatcellpct{\fpeval{round(100*max(0,min(1,(#3-#1)/(#3-#2)))^2,0)}}{#1}{#4}}  %
\newcommand{\hR}[2][\heatplain]{\heatcell{#2}{60}{100}{#1}}   %
\newcommand{\hD}[2][\heatplain]{\heatcellr{#2}{0}{4}{#1}}     %
\newcommand{\hS}[2][\heatplain]{\heatcellr{#2}{0}{10}{#1}}    %

\newcommand{\qualvideo}[1]{https://ropedia.github.io/EHLE/videos/#1.mp4}
\newlength{\quallab}
\newcommand{\qualrow}[3]{\noindent\parbox[c]{\quallab}{\raggedright\scriptsize\sffamily #1\\[1.5pt]{\tiny\href{\qualvideo{#3}}{\textcolor{ropediadeepgreen}{$\blacktriangleright$\,video}}}}%
  \parbox[c]{\dimexpr\linewidth-\quallab\relax}{\href{\qualvideo{#3}}{\includegraphics[width=\linewidth]{#2}}}\par\vspace{1.2pt}}
\newcommand{\qualcol}[2]{\makebox[\dimexpr\linewidth/#1\relax][c]{\tiny\sffamily\bfseries\begin{tabular}[b]{@{}c@{}}#2\end{tabular}}}
\definecolor{qualL}{RGB}{47,128,255}\definecolor{qualR}{RGB}{255,176,0}\definecolor{qualS}{RGB}{40,210,40}\definecolor{qualK}{RGB}{0,225,225}
\definecolor{qualE}{RGB}{255,31,61}\definecolor{qualP}{RGB}{230,0,230}\definecolor{qualO}{RGB}{175,175,175}
\newcommand{\qualln}[2]{\mbox{\begin{tikzpicture}[baseline=-0.6ex]\draw[#1] (0,0) -- (0.45,0);\end{tikzpicture}\,{\tiny\sffamily #2}}\hspace{1.1em}}
\newcommand{\qualmiss}[1]{\mbox{\begin{tikzpicture}[baseline=-0.6ex]\draw[black!85,line width=1.5pt,dash pattern=on 0.6pt off 0.9pt] (0,0) -- (0.45,0);\draw[white,line width=0.8pt,dash pattern=on 0.6pt off 0.9pt] (0,0) -- (0.45,0);\end{tikzpicture}\,{\tiny\sffamily #1}}\hspace{1.1em}}
\newcommand{\qualhardlegend}{\par\vspace{2.5pt}\noindent\hspace*{\quallab}\parbox{\dimexpr\linewidth-\quallab\relax}{\centering
  \qualln{qualL,line width=0.9pt}{Left hand}\qualln{qualR,line width=0.9pt}{Right hand}\qualmiss{Missed hand}\qualln{qualO,line width=0.5pt}{Bystander hand}\\[1.5pt]
  \qualln{qualS,line width=0.9pt}{Wrong side}\qualln{qualK,line width=0.9pt}{Keypoint offset}\qualln{qualE,line width=0.9pt}{On no hand / look-alike}\qualln{qualP,line width=0.9pt}{On bystander hand}}\par}
\newcommand{\qualgr}[1]{\makebox[\dimexpr\linewidth/4\relax][c]{\tiny\sffamily #1}}
\newcommand{\qualgrades}[4]{\noindent\hspace*{\quallab}\parbox{\dimexpr\linewidth-\quallab\relax}{\qualgr{#1}\qualgr{#2}\qualgr{#3}\qualgr{#4}}\par\vspace{4pt}}

\firstpagelogos{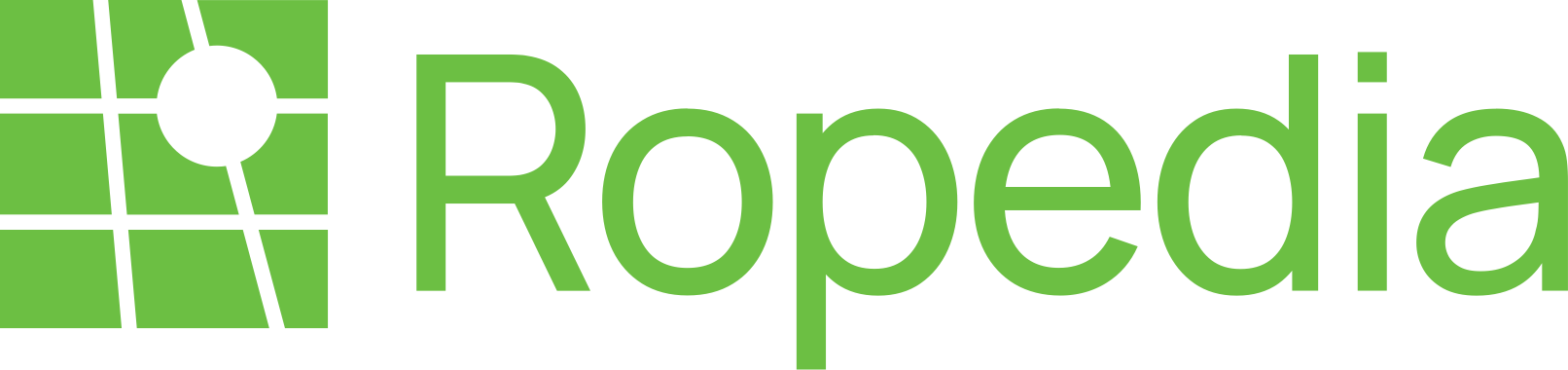}{}{}
\abstractlogo{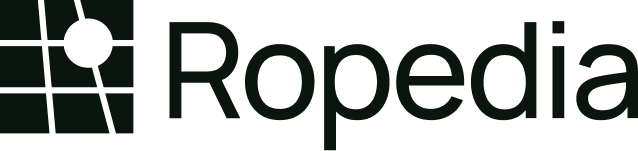}

\title{\projecttitle}

\newcommand{\authorfootnotes}{%
  \begingroup
  \renewcommand{\thefootnote}{}%
  \footnotetext{Technical Report.}%
  \endgroup
  \addtocounter{footnote}{-1}%
}

\author{{\sffamily\bfseries Ropedia Research Team}}

\begin{document}
\maketitle
\authorfootnotes

\begin{paperresources}
\begin{tabular}{@{}l@{\hspace{4pt}}l@{\hspace{10pt}}l@{}}
\resourceprojecticon & \textbf{Website:} & \href{https://ropedia.github.io/EHLE}{{\ttfamily\fontsize{8}{9}\selectfont ropedia.github.io/EHLE}} \\
\resourcegithubicon & \textbf{Code:} & \href{https://github.com/Ropedia/EHLE}{{\ttfamily\fontsize{8}{9}\selectfont github.com/Ropedia/EHLE}} \\
\resourcehficon & \textbf{Data:} & \href{https://huggingface.co/datasets/ropedia-ai/EHLE}{{\ttfamily\fontsize{8}{9}\selectfont huggingface.co/datasets/ropedia-ai/EHLE}} \\
\end{tabular}
\end{paperresources}

\noindent
\begin{minipage}{\textwidth}
\centering
\includegraphics[width=\linewidth,trim=0 16bp 0 19bp,clip]{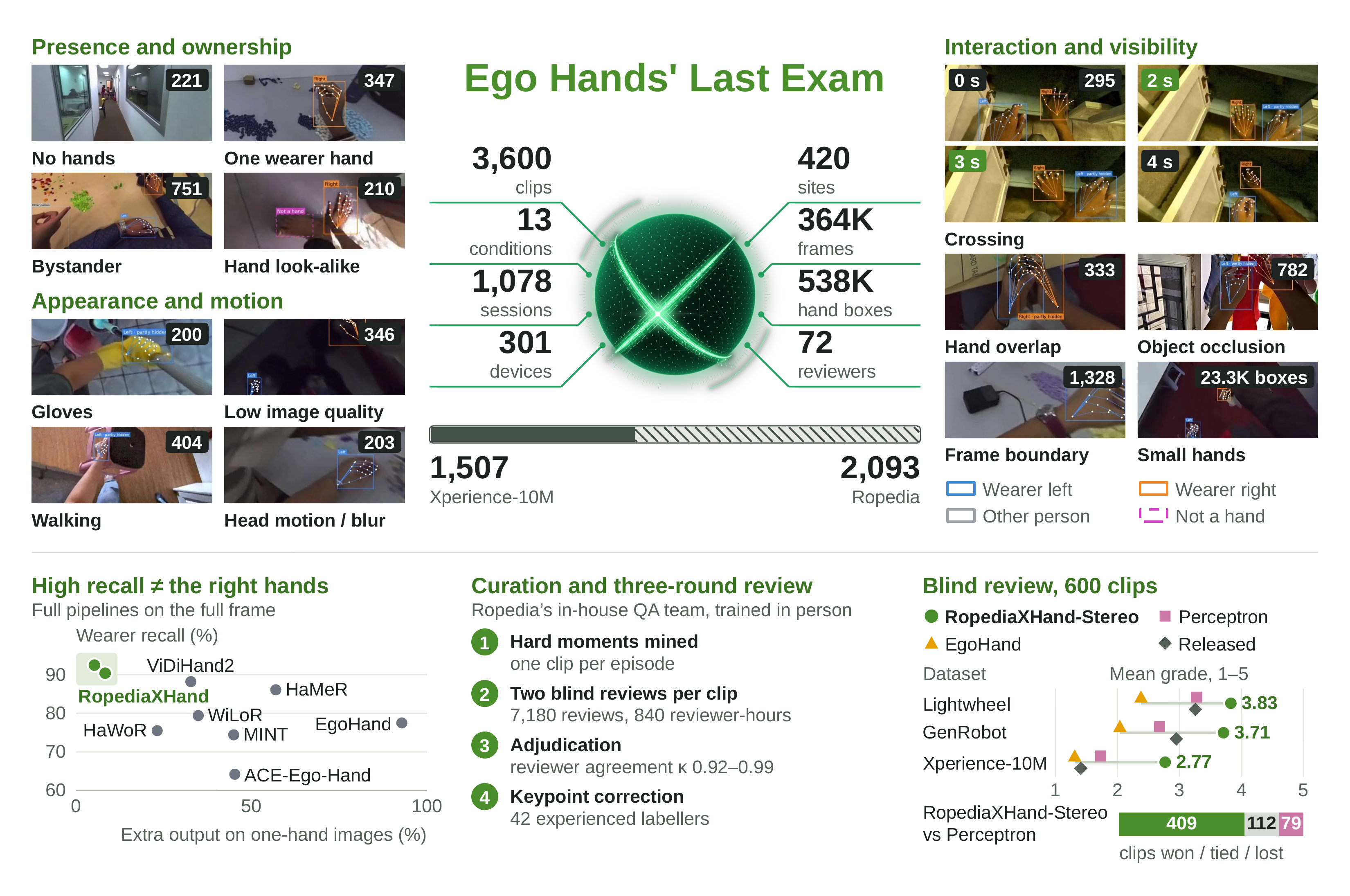}
\captionof{figure}[\benchmark{} overview.]{\textbf{\benchmark{}: a stress test for complete egocentric hand-annotation systems.}\\
3{,}600 stereo clips. 13 hard conditions. Detection, ownership, side and continuity evaluated together.}
\label{fig:teaser}
\end{minipage}
\par\vspace{8pt}

\begin{abstract}
Hand pose annotations are increasingly generated at scale for egocentric video datasets, yet their quality remains difficult to compare.
Whole-video averages can obscure failures in challenging moments, while evaluations using ground-truth hand boxes bypass detection errors.
We introduce \textbf{Ego Hands' Last Exam (\benchmark)}, a benchmark of 3{,}600 five-second stereo clips
spanning 13 hard conditions, with clean and randomly sampled clips for comparison.
Reference labels are established through human review and correction of model proposals in both views, with adjudication of disputed left-view hand labels.
We evaluate eight hand-detector configurations from seven detector families and nine full annotation pipelines on wearer-hand detection, ownership, left/right assignment and temporal consistency.
Finding the correct hands remains a bottleneck for reliable hand estimation. Across the evaluated systems, high detection recall does not ensure correct wearer identification, left/right assignment or temporal continuity. Evaluation by hard condition reveals these distinct failures, which aggregate detection scores alone can obscure.
In a blind human study of 600 clips from Lightwheel, GenRobot and Xperience-10M, \baselinestereo{} receives the highest mean annotation-quality rating on all three sources, ahead of Perceptron, EgoHand and the released labels.
We release the benchmark, reference annotations, evaluation code, and standardized protocol to support reproducible comparison of current and future systems.

\end{abstract}

\section{Introduction}
\label{sec:introduction}

Egocentric video of everyday human activity has become a major source of training data for robot learning~\cite{kareer2025egomimic,zheng2026egoscale,gao2026dreamdojo,ropedia2026w0,nvidia2026gr00t2,dyna2026dyna2}, offering manipulation demonstrations at greater scale and lower cost than teleoperation~\cite{ye2026data}. The trade-off is alignment: unlike teleoperation, egocentric video does not record the actions and states behind an interaction, so the hand motion used as the action signal must be estimated from it. Automated systems~\cite{egohand2026,macrohands2026,perceptron2026} produce hand annotations in large corpora such as Xperience-10M~\cite{ropedia2026xperience10m}, EgoDex~\cite{egodex2025}, Gen-HumanEgo~\cite{genrobot2026humanego}, and EgoStandard~\cite{lightwheel2026egosuite}. The value of these corpora, however, rests on the accuracy of those annotations, which is costly to verify at scale. A reliable evaluation would therefore let dataset builders and users compare annotation systems, locate where they fail, and guide their improvement.

Complete egocentric hand annotation requires five capabilities: 1) detection, finding hands when present and reporting none when absent; 2) ownership, distinguishing the wearer’s hands from other people’s; 3) side, assigning anatomical left or right; 4) temporal continuity, maintaining consistent hand labels and coverage across frames; and 5) pose, estimating each hand’s pose in camera space. A failure in any of these capabilities can leave an interaction incompletely or incorrectly annotated. These difficulties arise naturally: hands occlude one another or leave the frame, cross during manipulation, and appear alongside other people's hands.

Such failures are also brief: in a production quality review of about 2,700 hours of video annotated by an earlier version of our pipeline, reviewers flagged hand errors on 4.3\,\% of frames, yet roughly two thirds of episodes contained at least one flagged moment. For each error type, the median cumulative flagged time per affected episode was 1.8--3.5\,s, within episodes typically lasting about four minutes.\footnote{31,607 episodes (2,701 h at 30 fps; median episode length 4.1 min) of Ropedia recordings, reviewed in September 2026. Median flagged time per error type in an episode: missing keypoints 3.4–3.5 s, misaligned keypoints 3.1–3.2 s, swapped hands 2.6 s, extra keypoints 1.8–1.9 s. These are per-episode totals for each type; a single flagged segment is no longer than its episode's total.} Brief but widespread, they are easy for current evaluation to miss in two reinforcing ways. First, averages over whole videos or uniformly sampled frames are dominated by the routine remainder, so a few short failures leave little trace. Second, evaluation protocols expose different parts of the problem: supplied-box pose evaluations bypass detection to isolate reconstruction~\cite{banerjee2024hot3d,han2022umetrack,hands23report}, while full-frame detection benchmarks focus on localization and sometimes side or ownership~\cite{bambach2015egohands,darkhalil2022visor,shan2020understanding,cheng2023hands23}. EgoHandBench combines detection, pose and temporal evaluation across public datasets~\cite{wang2026vidihand2}; EHLE emphasizes reviewed hard conditions and explicit tests of presence and ownership on shared clips. Separating detection, identity, and reconstruction failures on the same footage therefore calls for a shared protocol that scores complete systems against human-reviewed reference labels.

We introduce \textbf{Ego Hands' Last Exam (\benchmark)}, a benchmark designed to close both gaps. Rather than averaging over whole recordings, it is built from short clips centered on hard conditions, with detector-selected clean clips and randomly sampled clips for comparison. Rather than supplying hand boxes, it scores complete systems on the full frame against reviewed reference labels. The benchmark comprises 3,600 five-second stereo clips drawn from Xperience-10M~\cite{ropedia2026xperience10m} and from recordings collected by Ropedia. They come from 1{,}078 recording sessions on 301 recording devices in residential, commercial, care, and industrial settings, cover 15 environment types in Xperience-10M and 420 registered sites in Ropedia's recordings, and span 13 hard conditions. The hard condition each clip shows and the hands present are established through human review: two reviewers independently check and correct the model's proposals in both views, with additional adjudication of disputed left-view hand labels. Full-frame detection is evaluated together with ownership, wearer-hand left/right assignment, and track continuity, with missed hands counted explicitly; camera-space hand placement is scored against references triangulated from final left-view keypoints and right-view locations obtained through human annotation or dense stereo matching. Joint-level 3D accuracy is evaluated separately on public benchmarks~\cite{rim2026show3d,kwon2021h2o,fan2023arctic}.

We evaluate hand detectors and full annotation pipelines, including \textbf{\baselinemono{}} and \textbf{\baselinestereo{}}, our monocular and stereo variants, and NVIDIA's EgoHand~\cite{egohand2026}. Finding the correct hands remains a bottleneck for reliable hand estimation. High detection recall alone does not establish correct wearer identification, left/right assignment or temporal continuity. Evaluation by condition reveals these distinct failures, which aggregate detection scores alone can obscure. Section~\ref{sec:experiments} compares systems on each requirement and examines the effect of matching conventions.
A complementary blind human study compares \baselinestereo{} with EgoHand, the commercial Perceptron service and released labels on clips from Lightwheel, GenRobot and Xperience-10M. \baselinestereo{} receives the highest mean annotation-quality rating on all three sources. The released Xperience-10M labels come from an earlier version of our own pipeline. The study assesses perceived annotation quality, complementing the benchmark's scoring against reviewed references.

\runin{Contributions.}
\begin{itemize}[nosep]
\item \textbf{An evaluation set focused on hard moments:} 3{,}600 short stereo clips covering 13 hard conditions across residential, commercial, care, and industrial settings, complemented by clean and randomly sampled reference clips.
\item \textbf{Reviewed reference labels and an end-to-end protocol:} human-reviewed model proposals with adjudicated left-view hand labels, supporting separate measurement of detection, ownership, left/right assignment, and track continuity, with missed hands counted explicitly.
\item \textbf{A diagnosis that guides future systems:} by scoring current systems across the pipeline's stages and the hard conditions, the benchmark shows where they fail and what the next iteration must fix.
\item \textbf{A public release for reproducible evaluation:} the benchmark clips, reference annotations, evaluation code, and protocol, to assess current systems and support future improvements.
\end{itemize}

\section{Related Work}
\label{sec:related}
Table~\ref{tab:bench_compare} compares evaluation tasks, inputs and reference-label evidence; Appendix~\ref{app:comparison} presents the full 108-dataset census and the reference-label audit.

\runin{Full-frame detection and identity.} EgoHands labels wearer and other-person hands with anatomical side~\cite{bambach2015egohands}. VISOR evaluates hand--object segmentation with side labels~\cite{darkhalil2022visor}; 100DOH and hands23 provide boxes, side and contact~\cite{shan2020understanding,cheng2023hands23}. ContactHands focuses on localization and contact~\cite{narasimhaswamy2020contacthands}. MECCANO and ENIGMA-51 extend evaluation to industrial activities~\cite{ragusa2021meccano,ragusa2024enigma51}. Among the benchmarks in Table~\ref{tab:bench_compare}, only EgoHands scores ownership and none scores frames without hands. Our protocol measures presence, ownership, side and continuity on shared clips, with separate hard-condition results.

\runin{Hand pose reconstruction.} FreiHAND, HO-3D, DexYCB and InterHand2.6M support third-person pose evaluation~\cite{zimmermann2019freihand,hampali2020ho3d,chao2021dexycb,moon2020interhand}; ARCTIC, HOT3D and UmeTrack provide egocentric 3D references from physical capture~\cite{fan2023arctic,banerjee2024hot3d,han2022umetrack}. HInt evaluates 2D joints given a hand box~\cite{pavlakos2024hamer}, while SHOW3D and Ego-Exo4D cover in-the-wild egocentric motion~\cite{rim2026show3d,grauman2024egoexo4d}. Supplied-box protocols isolate pose quality; full-frame protocols also test hand recovery. Accurate pose within a supplied crop does not establish detection, ownership or continuity in a complete annotation pipeline. EgoHandBench evaluates detection, 3D, 2D and temporal behavior across public datasets~\cite{wang2026vidihand2}. Our contribution emphasizes reviewed condition labels and explicit presence and ownership tests.

\runin{Hard conditions.} EgoHands includes other people's hands, and MacroHands evaluates wearer detection and bystander outputs on private data~\cite{bambach2015egohands,macrohands2026}. POV-Surgery and MC-hands-1M include gloves in largely synthetic images~\cite{wang2023povsurgery,boutis2022mchands}; BlurHand and EgoBlur address blur~\cite{oh2023blurhand,lee2025egoblur}; ThermoHands and EgoEVHands use thermal and event cameras for difficult illumination~\cite{ding2025thermohands,wang2026egoevhands}. HInt annotates occlusion, and HIC includes interacting hands in third-person views~\cite{pavlakos2024hamer,tzionas2016hic}. Among the datasets in our census, none has a dedicated set for empty frames, hand-like distractors, walking with the hands at the sides, or entry and exit at the frame boundary, and none scores wearer side and identity through crossings in egocentric stereo. \benchmark{} combines 13 conditions in one egocentric evaluation, including absent hands, distractors, crossings, occlusion, gloves, frame boundaries and motion, with clean and random references.

\runin{Annotation quality at scale.} Xperience-10M, EgoDex, Gen-HumanEgo and EgoStandard release annotations from trackers or models~\cite{ropedia2026xperience10m,egodex2025,genrobot2026humanego,lightwheel2026egosuite}. In the releases checked in November 2026, none includes a held-out hand test set labelled independently of the released labels (Appendix~\ref{app:comparison}). Human studies such as EgoHand's~\cite{egohand2026} assess perceived quality, complementing reference-based error measures. We use both: benchmark scoring and blind grading of system outputs and released labels on the same clips.

\begin{table}[t]
\centering
\caption{\textbf{\benchmark\ and selected egocentric hand datasets.} Det.: detection; Side: anatomical side; Owner: wearer/other; Empty: empty-frame scoring; Vis.: reference visibility labels; Hard: difficult subsets; IAA: inter-annotator agreement (n/a: sensor-derived labels). Protocols and sources: Appendix~\ref{app:comparison}.}
\label{tab:bench_compare}
\scriptsize
\setlength{\tabcolsep}{3pt}
\begin{tabular}{lcccccccccc}
\toprule
\rowcolor{oursbg}\textbf{Benchmark} & \textbf{Year} & \textbf{Hidden test} & \textbf{Input} & \textbf{Det.} & \textbf{Side} & \textbf{Owner} & \textbf{Empty} & \textbf{Vis.} & \textbf{Hard} & \textbf{IAA} \\
\midrule
\multicolumn{11}{l}{\blocktitle{3D, physical ground truth}} \\
HOT3D~\cite{banerjee2024hot3d} & 2024 & yes & GT box & -- & -- & -- & -- & -- & -- & n/a \\
UmeTrack~\cite{han2022umetrack} & 2022 & server & 96\,px crop & -- & -- & -- & -- & -- & hand--hand & n/a \\
ARCTIC-ego~\cite{fan2023arctic} & 2023 & yes & crop & -- & -- & -- & -- & -- & -- & n/a \\
\multicolumn{11}{l}{\blocktitle{2D, manual labels}} \\
EgoHands~\cite{bambach2015egohands} & 2015 & no & frame & \checkmark & \checkmark & \checkmark & -- & -- & -- & -- \\
VISOR HOS~\cite{darkhalil2022visor} & 2022 & yes & frame & \checkmark & \checkmark & -- & -- & -- & -- & \checkmark \\
HInt~\cite{pavlakos2024hamer} & 2024 & no & box & -- & -- & -- & -- & \checkmark & occl. & \checkmark \\
100DOH / hands23~\cite{shan2020understanding,cheng2023hands23} & 2020/23 & no & frame & \checkmark & \checkmark & -- & -- & -- & -- & -- \\
MECCANO~\cite{ragusa2021meccano,ragusa2023meccano} & 2021/23 & n.r. & frame & \checkmark & -- & -- & -- & -- & -- & -- \\
ENIGMA-51~\cite{ragusa2024enigma51} & 2024 & n.r. & frame & \checkmark & \checkmark & -- & -- & -- & -- & -- \\
\midrule
\rowcolor{oursbg}\textbf{\benchmark} & 2026 & public (planned) & stereo clip & \checkmark & \checkmark & \checkmark & \checkmark & per box & 13 & track labels$^\dagger$ \\
\bottomrule
\end{tabular}
\\[2pt]{\scriptsize $^\dagger$ Agreement between the two reviews is reported in Section~\ref{sec:quality}.}
\end{table}

\section{Benchmark Design}
\label{sec:benchmark}

\begin{figure}[htbp]
\centering
\includegraphics[width=\linewidth,trim=0 92bp 0 95bp,clip]{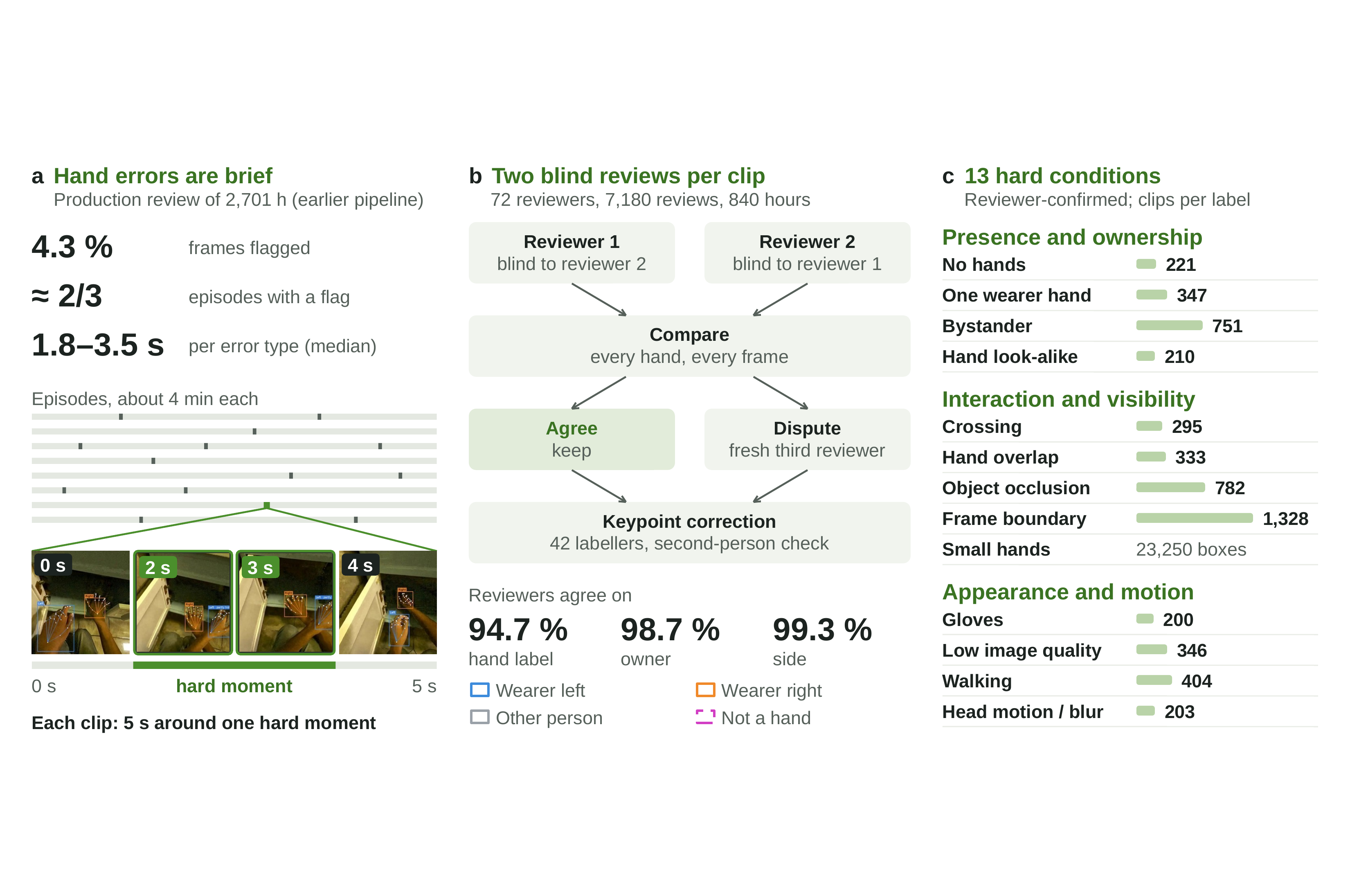}
\caption{\textbf{Benchmark design.} (a) Five-second clips target hard moments. (b) Review and adjudication turn model proposals into reference labels. (c) Overlapping conditions expose distinct failure modes.}
\label{fig:benchmark-design}
\end{figure}

\benchmark{} evaluates hand annotation on short egocentric clips centered on difficult events, with clean and randomly sampled clips for comparison. Figure~\ref{fig:benchmark-design} summarizes the design; Sections~\ref{sec:qc} and~\ref{sec:evaluation} describe reference annotation and scoring.

\subsection{Task and system outputs}
\label{sec:scope}
\benchmark{} evaluates complete hand-annotation systems on five-second synchronized stereo clips. Systems receive full frames and camera calibration and may use one or both views and temporal context within the clip. Hand boxes are supplied only in designated reference-box experiments.

The task is to find the wearer's hands, identify their anatomical side, and maintain accurate annotations through difficult interactions. Systems output hand boxes and, where supported, confidence scores, ownership labels, track identities and hand joints. Section~\ref{sec:evaluation} defines the evaluation measures, and Section~\ref{sec:setup} specifies each system's inputs and configuration.

\subsection{Difficult conditions and reference sets}
\label{sec:categories}
\benchmark{} covers 13 conditions spanning presence and ownership, interaction and visibility, and appearance and motion. These conditions target distinct annotation failures, including predictions when no hand is present, confusion with bystander hands, missed occluded hands and incorrect side assignments during crossings (Table~\ref{tab:categories}).

Reviewers confirm the conditions present in each clip. Conditions can overlap, and a clip contributes to every confirmed condition. Most condition results evaluate the full five-second clip, retaining the context around the targeted event. Event-window analyses additionally measure errors during the difficult moment itself; confirmed no-hands results use these windows, while small-hand results use eligible individual boxes.

\begin{table*}[!tbp]
\centering
\caption{\textbf{Hard conditions and the failures they expose.} Conditions overlap; italics mark sublabels. Definitions apply within event windows, except the per-box small-hand subset. Full criteria: Table~\ref{tab:condition_guide}.}
\label{tab:categories}
\small
\setlength{\tabcolsep}{4pt}
\begin{tabularx}{\linewidth}{@{}>{\raggedright\arraybackslash}p{0.15\linewidth}>{\raggedright\arraybackslash}X>{\raggedright\arraybackslash}p{0.2\linewidth}>{\raggedright\arraybackslash}p{0.22\linewidth}@{}}
\toprule
\textbf{Condition} & \textbf{Definition} & \textbf{Failure it exposes} & \textbf{Key metrics} \\
\midrule
\multicolumn{4}{@{}l}{\textbf{Presence and ownership}} \\
No hands & No real hand of anyone is visible. & Hands output where none exist. & FP/image in no-hands windows. \\
One wearer hand & Exactly one wearer hand is visible; the other is outside the image or fully hidden. & An extra hand or a wrong side. & Recall; side error. \\
Bystander & A real hand belonging to someone other than the wearer is visible. & Another person's hand taken as the wearer's. & Owner accuracy; others output as wearer; recall. \\
Hand-like distractors & Feet, reflected or depicted hands, mannequins, or empty gloves; a proposal on one is labelled not a hand. & A look-alike output as a hand. & False detections per image. \\
\midrule
\multicolumn{4}{@{}l}{\textbf{Interaction and visibility}} \\
Crossing & The wearer's hands swap left--right order in the image. & Side taken from image position. & Side error; side flips. \\
Hand--hand overlap & Another hand hides part or all of a wearer hand. & A hand missed, merged or swapped. & Recall; side error; dropouts. \\
Hand--object occlusion & An object hides part or all of a wearer hand. & A partly hidden hand missed. & Recall, including partly hidden hands. \\
Frame boundary & A wearer hand is \emph{cut by the border}, or \emph{enters or leaves} the image. & A cut-off, entering or leaving hand missed. & Recall by sublabel. \\
Small hands & Wearer hands occupying a small image region, evaluated in a defined box-size subset of Xperience-10M. & A hand with few pixels missed. & AP50 and recall in the size bin. \\
\midrule
\multicolumn{4}{@{}l}{\textbf{Appearance and motion}} \\
Gloves & A wearer hand wears a glove of any kind. & A gloved hand missed or given the wrong side. & Recall; side error. \\
Low image quality & Hand detail is lost through \emph{low light}, \emph{overexposure}, or \emph{low resolution}. & A hand missed or its side confused. & Recall and side error by sublabel. \\
Walking & The wearer walks; hands may be outside the image. & Hands missed or swapped while walking. & Recall; side flips. \\
Fast head motion / blur & The view jumps within a few frames, or \emph{motion blur} smears a hand or the image. & A hand missed or its side confused. & Recall and side error by sublabel. \\
\bottomrule
\end{tabularx}
\end{table*}

\runin{Reference sets.} Clean and randomly sampled clips provide complementary reference sets. Clean clips are selected using a central 2.55-second window with confident detections of one hand of each side on every frame, away from image borders. Random clips are sampled uniformly over time from Xperience-10M, with episode and session caps. These sets distinguish performance under detector-selected favorable conditions from performance on clips sampled without targeting a particular failure.

\subsection{Sources, sampling and composition}
\label{sec:clips}
\label{sec:data}
\label{sec:stats}
\benchmark{} contains 3{,}600 clips from Xperience-10M~\cite{ropedia2026xperience10m} and Ropedia recordings, spanning 1{,}078 recording sessions and 301 recording devices (Table~\ref{tab:scale}). Candidate events are identified using hand proposals, face detections, head motion and image brightness. Clips are sampled randomly within conditions, subject to episode and session caps, and retained following human review. This process targets difficult events within the candidate pool rather than exhaustively identifying every failure in the source recordings.

Clips contain 101 frames per view at 20\,fps for Xperience-10M and 151 at 30\,fps for Ropedia recordings. Annotation review covers 101 frames per view; intermediate frames in the 30-fps release receive interpolated labels and are excluded from scoring. All clips form a single test set.

Condition coverage varies across sources: Xperience-10M contributes most bystander clips, while Ropedia recordings contribute most object-occlusion clips. Table~\ref{tab:coverage} reports confirmed condition coverage, including 131 clean and 91 randomly sampled reference clips. Appendix~\ref{app:sampling} provides sampling caps, source formats and detailed inclusion rules.

\begin{table}[t]
\centering
\caption{\textbf{Collection and annotation inventory.} Reviewed counts: 101 frames per clip and view; released counts include interpolated frames. Left/right: camera view. $^\dagger$Environment types / sites. $^\ddagger$Excludes gloves. Counting details: Appendix~\ref{app:sampling}.}
\label{tab:scale}
\small
\setlength{\tabcolsep}{4pt}
\begin{tabularx}{\linewidth}{@{}Xccc@{}}
\toprule
\textbf{Quantity} & \textbf{Xperience-10M} & \textbf{Ropedia's recordings} & \textbf{Total} \\
\midrule
Clips & 1{,}507 & 2{,}093 & 3{,}600 \\
Recording sessions & 79 & 999 & 1{,}078 \\
Recording devices & 19 & 282 & 301 \\
Environment types / sites$^\dagger$ & 15 / -- & 35 / 420 & -- \\
\midrule
Reviewed images per view & 152{,}207 & 211{,}393 & 363{,}600 \\
Released frames per view & 152{,}207 (20\,fps) & 316{,}043 (30\,fps) & 468{,}250 \\
Wearer boxes, left / right & 187{,}954 / 172{,}091 & 350{,}088 / 343{,}116 & 538{,}042 / 515{,}207 \\
Other-person boxes, left / right & 57{,}557 / 72{,}938 & 2{,}430 / 2{,}929 & 59{,}987 / 75{,}867 \\
Left-view wearer boxes partly / fully hidden (\%)$^\ddagger$ & 28.9 / 0.3 & 42.8 / 0.3 & 37.6 / 0.3 \\
\bottomrule
\end{tabularx}
\end{table}

\begin{table}[t]
\centering
\caption{\textbf{Reviewer-confirmed condition coverage.} Counts are clips (recording sessions); conditions overlap. The final panel counts Xperience-10M wearer boxes. Inclusion rules: Appendix~\ref{app:sampling}.}
\label{tab:coverage}
\small
\begin{tabular}{@{}lrrr@{}}
\toprule
\textbf{Condition} & \makecell{\textbf{Xperience-10M}\\Clips (sessions)} & \makecell{\textbf{Ropedia's recordings}\\Clips (sessions)} & \textbf{Total} \\
\midrule
\multicolumn{4}{@{}l}{\emph{Presence and ownership}} \\
No hands & 161 (59) & 60 (58) & 221 \\
One wearer hand & 230 (69) & 117 (104) & 347 \\
Bystander & 659 (75) & 92 (89) & 751 \\
Hand-like distractors & 82 (47) & 128 (121) & 210 \\
\multicolumn{4}{@{}l}{\emph{Interaction and visibility}} \\
Crossing & 113 (56) & 182 (180) & 295 \\
Hand--hand overlap & 216 (67) & 117 (106) & 333 \\
Hand--object occlusion & 159 (60) & 623 (498) & 782 \\
Frame boundary & 516 (75) & 812 (550) & 1{,}328 \\
\multicolumn{4}{@{}l}{\emph{Appearance and motion}} \\
Gloves & -- & 200 (100) & 200 \\
Low image quality & 45 (28) & 301 (201) & 346 \\
Walking & 148 (53) & 256 (223) & 404 \\
Fast head motion / blur & 129 (58) & 74 (73) & 203 \\
\midrule
\multicolumn{4}{@{}l}{\emph{Reference sets}} \\
Clean & 60 (60) & 71 (71) & 131 \\
Random & 91 (44) & -- & 91 \\
\midrule
\multicolumn{4}{@{}l}{\emph{Per-box subset (wearer boxes, not clips)}} \\
Small hands & 23{,}250 & -- & 23{,}250 \\
\bottomrule
\end{tabular}
\end{table}

\section{Benchmark Annotation Pipeline}
\label{sec:qc}

Reference annotations are constructed through human review and correction of \baselinestereo{} proposals. Reviewers inspect both camera views, correct hand labels and individually check keypoints. Disputed left-view labels undergo adjudication, while selected keypoints receive additional correction and checking (Table~\ref{tab:rounds}).

\begin{table}[t]
\centering
\caption{\textbf{Annotation rounds.} Both camera views are reviewed. Keypoints are individually checked; subsequent correction rounds address selected hand-frames.}
\label{tab:rounds}
\small
\begin{tabularx}{\linewidth}{@{}lXl@{}}
\toprule
\textbf{Round} & \textbf{Labels and decisions} & \textbf{Review per clip} \\
\midrule
1 & Boxes, owner, side, visibility, conditions, keypoint inspection and error flags; accept/reject & Two, independent \\
Adjudication & Left-view disputes and unresolved sampled conditions & Rules, then a third reviewer \\
2 & Additional correction of selected 2D keypoints in both views & One labeller + checker \\
3 & Corrections to clips returned by the checker & Another labeller + checker \\
\bottomrule
\end{tabularx}
\end{table}

\subsection{Hand labels and adjudication}
\label{sec:reviewers}
\label{sec:labels}
\label{sec:review}
Two reviewers independently inspect each clip without seeing each other's decisions. They check both camera views, correct wearer-hand boxes, add missed wearer hands, and label ownership, anatomical side, visibility and conditions. They can also split tracks and reject duplicate or non-hand predictions. Other-person annotations identify proposed bystander hands but do not provide exhaustive bystander coverage.

The team comprised 72 reviewers for hand labels and adjudication and 42 experienced keypoint labellers. All received training. Appendix~\ref{app:guide} gives annotation conventions and tolerances; Appendix~\ref{app:review_detail} details training, adjudication and the handling of unresolved labels.

\subsection{Keypoint review and correction}
\label{sec:keypoints}
All keypoints are individually checked by reviewers and either accepted or corrected. Acceptance without modification constitutes review; manual editing is not required. Hand-frames selected through box changes, missing predictions or reviewer error flags receive additional keypoint annotation. Labellers accept or replace suggestions, move joints manually, or interpolate between annotated frames. A second person checks the resulting annotations and returns errors for correction (Appendix~\ref{app:keypoint_procedure}). For keypoint evaluation, we use hand-frames that underwent additional annotation and verification, including model suggestions accepted during these rounds. Hand-frames accepted during initial inspection remain outside this evaluation pool. We also report results on reviewer-edited references to assess sensitivity to accepted suggestions.

\label{sec:3dreference}
Camera-space references are triangulated from the final left-view keypoints and right-view locations obtained through human annotation or dense stereo matching~\cite{wen2025foundationstereo}. The resulting reference supports hand-level placement evaluation; joint-level 3D accuracy is evaluated separately on public benchmarks. Appendix~\ref{app:stereo_reference_details} details reference construction and eligibility.

\subsection{Annotation quality}
\label{sec:quality}
Reviewer agreement is 94.7\,\% for track labels ($\kappa=0.92$), 98.7\,\% for ownership ($\kappa=0.97$), and 99.3\,\% for anatomical side ($\kappa=0.99$). Reviewers added or corrected 57{,}997 of 538{,}042 left-view wearer boxes. These agreement measures describe consistency between reviewers working from shared proposals; they do not independently measure final annotation accuracy. Appendix~\ref{app:annotation_quality} specifies the populations, exclusions and additional quality diagnostics.

\section{Evaluation Protocol}
\label{sec:evaluation}

We evaluate all 3{,}600 clips, with separate results for clean and randomly sampled reference clips. Reviewers inspect both camera views. Primary detection and hand-label results use adjudicated left-view annotations; cross-view evaluation additionally uses reviewed right-view annotations. Scoring uses the designated review frames and regions, excluding intermediate frames with interpolated labels.

\subsection{Hand detection}
\label{sec:detmetrics}
Wearer recall measures how many reference wearer hands a system finds. High recall alone does not establish reliable annotation: a system may also produce extra hands or assign the wrong owner or anatomical side. Labelled-hand precision measures the fraction of predictions that match an annotated hand, while predictions per image in confirmed no-hands windows measure spurious output when no real hand is visible.

Detection matching is one-to-one at IoU $\geq 0.5$ and does not require the predicted owner or side to be correct; these are evaluated separately. Hidden wearer hands remain detection targets, and ignore-region matches are excluded. For systems with confidence scores, wearer AP50 summarizes precision and recall across thresholds, with labelled bystander hands ignored. Appendix~\ref{app:moved_metrics} defines additional unmatched-output diagnostics and their interpretation under incomplete bystander labels.

\subsection{Ownership and anatomical side}
Owner accuracy measures whether a matched hand is correctly identified as belonging to the wearer or another person. For pipelines that return only wearer hands, a matched bystander hand is an ownership error. Methods that return hands without identifying their owner are instead assessed by how often they output labelled bystander hands.

Side error measures incorrect left/right assignments among matched wearer hands with a side prediction. Recall and the proportion of matches receiving a side prediction are reported alongside it, because a low side-error rate does not establish that the system finds and labels every hand.

\subsection{Temporal and cross-view consistency}
Frame-level accuracy does not establish consistent annotation over time. Dropouts count interruptions between the first and last detection of a reference track, averaged over tracks detected at least once. Side flips~\cite{enact2025} count changes in predicted anatomical side per 100 successive matched-observation pairs, including pairs separated by misses.

Cross-view correctness measures how often a hand receives the correct anatomical side in both camera images, among hands matched in both views. Agreement alone is insufficient: both views can receive the same incorrect label.

\subsection{Pose}
\label{sec:reconmetrics}
PCK@0.1 measures image-space joint accuracy: the fraction of evaluated joints within 10\,\% of the reference keypoint box's longer side, using same-side hand matching at IoU $\geq 0.3$. Reference keypoints are the hand-frames annotated in the keypoint correction rounds (Section~\ref{sec:keypoints}). The pipeline comparison reports PCK on the hand-frames that all nine pipelines match, so every pipeline is scored on the same hands. Keypoint recall@0.1 additionally scores all eligible reference hand-frames at the same joint-distance threshold, counting all joints of missed hands as failures. The supplied-box comparison scores every non-glove reference hand-frame.

Camera-space hand-centre error measures 3D placement, using the distance between predicted and reference centres, each defined as the mean of 21 joints. We report median error on common matches. This does not establish reconstruction coverage, so successful-reconstruction recall at 50\,mm (SRR@50) measures the fraction of all eligible reference hand-frames whose matched prediction has a hand-centre error within 50\,mm, counting missed hands as failures. Public 3D evaluations define their metrics alongside the corresponding results.

\runin{Reporting.} Overall results count each clip once; condition results include each clip in every confirmed condition. Unless stated otherwise, brackets show 95\,\% confidence intervals from resampling recording sessions, accounting for dependence between clips from the same session. Bold and underline mark the best and second-best values within each comparison group; ties share ranks. Appendix~\ref{app:metrics} gives implementation and reporting details, and Appendix~\ref{app:comparison_details} records reference construction and sensitivity checks.

\section{Experiments}
\label{sec:experiments}

\subsection{Systems and setup}
\label{sec:setup}

We compare nine complete annotation pipelines: \baselinestereo{} and \baselinemono{} (Stereo and Mono below), EgoHand-v1~\cite{egohand2026}, HaWoR~\cite{zhang2025hawor}, WiLoR~\cite{potamias2024wilor}, HaMeR~\cite{pavlakos2024hamer}, ACE-Ego-Hand~\cite{liu2026aceegohand}, MINT~\cite{zhu2026mint} and ViDiHand2~\cite{wang2026vidihand2}. Each uses its own hand-localization stage; EgoHand uses the released tracked RT-DETR configuration. Detector comparisons include \baselinedet{}, Hands23~\cite{cheng2023hands23}, RTMW~\cite{jiang2024rtmw}, WiLoR's detector~\cite{potamias2024wilor}, NVIDIA RT-DETR~\cite{zhao2024detrs,egohand2026} and MediaPipe Hands~\cite{zhang2020mediapipe}. RT-DETR is evaluated in raw and released per-frame configurations; InterFormer with its EgoHOS checkpoint~\cite{zhang2022egohos} is reported in the appendix (Table~\ref{tab:detroster_more} and Appendices~\ref{app:main_tables}--\ref{app:morediag}).

\runin{RopediaXHand components.} \baselinedet{} is our per-frame detector, which predicts hand boxes, anatomical side and ownership. Mono and Stereo are temporal annotation pipelines sharing the \baseline{} hand-pose model; Mono uses one camera view, while Stereo processes both views jointly. Appendix~\ref{app:sampling} states the benchmark training exclusions.

On \benchmark{}, all pipelines other than Stereo use the left view. Every system in Table~\ref{tab:consistency_main} also runs separately on the right view for cross-view evaluation. These comparisons assess the configured systems, whose inputs and temporal processing differ. Experiments with supplied reference boxes are identified separately to distinguish hand-model accuracy from full-pipeline performance. Table~\ref{tab:config_records} records versions, inputs and thresholds.

\subsection{Evaluation on \benchmark{}}
\label{sec:hardexperiment}
\label{sec:exp_robustness}

We evaluate complete annotation systems on all 3{,}600 clips, examining hand detection, ownership, left/right assignment, temporal continuity and pose. Results by condition identify where systems fail, while detector-selected clean clips and clips sampled without targeting a particular difficult event provide reference comparisons.

\subsubsection{Detection and hand presence}
\label{sec:exp_cond_presence}

\begin{table*}[!tbp]
\centering
\caption{\textbf{Benchmark detection, left view.} All 3{,}600 clips; clean/random subsets: 131/91 clips. IoU~0.5. Empty-reference FP/img differs from confirmed no-hands scoring (Table~\ref{tab:presence_main}); unmatched outputs can include unlabelled bystander hands. n/a: no confidence output. Details: Appendix~\ref{app:comparison_details}.}
\label{tab:detroster}
\scriptsize
\setlength{\tabcolsep}{3pt}
\begin{adjustbox}{max width=\textwidth}
\begin{tabular}{lccccccccc}
\toprule
 & \multicolumn{5}{c}{\textbf{Whole benchmark (3{,}600 clips)}} & \multicolumn{4}{c}{\textbf{Reference clips}} \\
\cmidrule(lr){2-6}\cmidrule(lr){7-10}
\textbf{System} & \makecell{Wearer AP50\\(0--100) $\uparrow$} & \makecell{Wearer recall\\(\%) $\uparrow$} & \makecell{Precision\\(\%) $\uparrow$} & \makecell{Unmatched output\\(\%) $\downarrow$} & \makecell{Empty-reference\\FP/img (count/image) $\downarrow$}  & \makecell{Clean: wearer\\recall (\%) $\uparrow$} & \makecell{Clean:\\precision (\%) $\uparrow$} & \makecell{Random: wearer\\recall (\%) $\uparrow$} & \makecell{Random:\\precision (\%) $\uparrow$} \\
\midrule
\multicolumn{10}{l}{\textit{Full pipelines}} \\
RopediaXHand-Stereo & n/a & \textbf{92.5}\,{\tiny[91, 94]} & \textbf{97.9} & \textbf{5.2} & \textbf{0.009}  & \textbf{99.1}\,{\tiny[99, 100]} & \textbf{99.5} & \underline{83.3}\,{\tiny[78, 89]} & \textbf{97.5} \\
RopediaXHand-Mono & n/a & \underline{90.4}\,{\tiny[89, 91]} & \underline{96.2} & \underline{8.3} & \underline{0.021}  & \underline{97.9}\,{\tiny[97, 99]} & \underline{99.0} & 79.6\,{\tiny[74, 85]} & \underline{93.6} \\
EgoHand-v1 + RT-DETR & n/a & 77.5\,{\tiny[76, 79]} & 59.1 & 92.8 & 1.818  & 93.6\,{\tiny[92, 96]} & 92.7 & 64.8\,{\tiny[58, 72]} & 41.8 \\
HaWoR & n/a & 75.5\,{\tiny[74, 77]} & 87.4 & 23.1 & 0.211  & 91.4\,{\tiny[89, 93]} & 98.1 & 65.0\,{\tiny[58, 71]} & 77.5 \\
WiLoR & \underline{75.4} & 79.4\,{\tiny[78, 81]} & 75.2 & 34.8 & 0.163  & 92.9\,{\tiny[90, 95]} & 89.7 & 64.2\,{\tiny[58, 70]} & 53.3 \\
HaMeR & 72.0 & 86.1\,{\tiny[85, 87]} & 64.1 & 56.9 & 0.368  & 95.8\,{\tiny[94, 97]} & 82.6 & 81.6\,{\tiny[77, 86]} & 47.1 \\
ACE-Ego-Hand & 44.1 & 64.2\,{\tiny[62, 66]} & 64.4 & 45.2 & 0.095  & 61.9\,{\tiny[56, 68]} & 62.0 & 46.2\,{\tiny[39, 53]} & 47.1 \\
MINT & 67.1 & 74.4\,{\tiny[73, 76]} & 72.3 & 44.9 & 0.241  & 93.5\,{\tiny[91, 95]} & 94.1 & 70.0\,{\tiny[63, 77]} & 63.1 \\
ViDiHand2 & \textbf{84.3} & 88.2\,{\tiny[87, 89]} & 84.5 & 32.7 & 0.174  & 97.1\,{\tiny[96, 98]} & 96.6 & \textbf{85.9}\,{\tiny[81, 90]} & 77.7 \\
\midrule
\multicolumn{10}{l}{\textit{Detectors}} \\
RopediaXHand-Detector & \textbf{94.3} & \textbf{93.4}\,{\tiny[93, 94]} & \underline{95.3} & \underline{11.8} & \underline{0.101}  & \textbf{99.2}\,{\tiny[99, 100]} & \textbf{99.1} & \textbf{84.5}\,{\tiny[79, 89]} & \underline{91.7} \\
Hands23 & \underline{86.9} & \underline{86.8}\,{\tiny[86, 88]} & 80.3 & 29.2 & 0.185  & \underline{96.2}\,{\tiny[95, 98]} & 93.2 & 77.9\,{\tiny[73, 83]} & 64.1 \\
RTMW whole-body & 71.6 & 86.6\,{\tiny[86, 88]} & 57.0 & 62.6 & 0.889  & 94.9\,{\tiny[93, 96]} & 79.1 & \underline{80.1}\,{\tiny[75, 85]} & 40.4 \\
WiLoR detector & 77.2 & 79.3\,{\tiny[78, 81]} & 75.2 & 34.7 & 0.163  & 92.9\,{\tiny[90, 95]} & 89.7 & 64.2\,{\tiny[58, 70]} & 53.3 \\
NVIDIA RT-DETR, raw & 71.9 & 72.0\,{\tiny[70, 74]} & 77.1 & 37.2 & 0.245  & 88.6\,{\tiny[86, 91]} & 91.4 & 58.8\,{\tiny[52, 66]} & 58.4 \\
NVIDIA RT-DETR, per-frame mode & 66.3 & 71.0\,{\tiny[69, 73]} & 74.7 & 46.5 & 0.256  & 87.7\,{\tiny[85, 91]} & 91.0 & 57.5\,{\tiny[50, 65]} & 55.9 \\
MediaPipe Hands & n/a & 45.7\,{\tiny[44, 47]} & \textbf{96.3} & \textbf{3.0} & \textbf{0.009}  & 67.9\,{\tiny[64, 72]} & \underline{98.3} & 42.4\,{\tiny[36, 48]} & \textbf{94.8} \\
\bottomrule
\end{tabular}
\end{adjustbox}
\end{table*}

Finding wearer hands remains a bottleneck: the seven external pipelines miss 11.8--35.8\,\% of reference wearer hands at the evaluated operating points. With monocular input, \baselinemono{} achieves 90.4\,\% wearer recall, compared with ViDiHand2's 88.2\,\%, HaMeR's 86.1\,\% and EgoHand's 77.5\,\%. Stereo reaches 92.5\,\%, the highest among pipelines. Among detectors, \baselinedet{} leads with 94.3 wearer AP50 and 93.4\,\% recall (Table~\ref{tab:detroster}).

Confirmed no-hands windows separately test whether a pipeline suppresses predictions when no real hand is visible. Stereo produces 0.002 predictions per image, compared with ViDiHand2's 0.12 and EgoHand's 1.83 (Table~\ref{tab:presence_main}).

\begin{table*}[!tbp]
\centering
\caption{\textbf{Presence and ownership under selected conditions.} Left view, IoU~0.5. No-hands FP/img uses confirmed event windows; owner accuracy uses matched hands on bystander clips. n/a: no ownership claim; 0.00: below 0.005/image. Full results: Tables~\ref{tab:cond_det}, \ref{tab:cond_cons} and~\ref{tab:owner}.}
\label{tab:presence_main}
\scriptsize
\setlength{\tabcolsep}{3pt}
\begin{adjustbox}{max width=\textwidth}
\begin{tabular}{lcccccc}
\toprule
\textbf{System} & \makecell{No hands\\FP/img $\downarrow$} & \makecell{One hand\\recall $\uparrow$} & \makecell{One hand\\side error $\downarrow$} & \makecell{Bystander\\wearer recall $\uparrow$} & \makecell{Bystander\\owner accuracy $\uparrow$} & \makecell{Distractors\\False/img $\downarrow$} \\
\midrule
\multicolumn{7}{l}{\textit{Full pipelines}} \\
RopediaXHand-Stereo & \textbf{0.00} & \underline{89.6} & 1.1 & \underline{78.5} & 93.7 & \textbf{0.01} \\
RopediaXHand-Mono & \underline{0.01} & 88.7 & 0.8 & 76.8 & 93.3 & \underline{0.04} \\
EgoHand-v1 + RT-DETR & 1.83 & 76.3 & 24.5 & 62.7 & 94.2 & 0.82 \\
HaWoR & 0.16 & 76.9 & 3.1 & 53.8 & 65.3 & 0.12 \\
WiLoR & 0.08 & 75.9 & 6.3 & 67.0 & n/a & 0.20 \\
HaMeR & 0.11 & 83.1 & 12.1 & 78.0 & n/a & 0.39 \\
ACE-Ego-Hand & 0.03 & 60.4 & \textbf{0.2} & 44.9 & \textbf{97.9} & 0.11 \\
MINT & 0.09 & 76.6 & \underline{0.6} & 63.4 & 95.9 & 0.24 \\
ViDiHand2 & 0.12 & \textbf{90.1} & 0.7 & \textbf{79.5} & \underline{97.4} & 0.15 \\
\midrule
\multicolumn{7}{l}{\textit{Detectors}} \\
RopediaXHand-Detector & \underline{0.02} & \textbf{93.3} & \textbf{4.5} & \textbf{81.5} & 88.1 & \underline{0.06} \\
Hands23 & 0.04 & \underline{88.7} & 10.2 & \underline{78.2} & n/a & 0.21 \\
RTMW whole-body & 0.47 & 86.9 & 6.4 & 74.9 & n/a & 0.79 \\
WiLoR detector & 0.08 & 75.9 & \underline{6.3} & 67.0 & n/a & 0.20 \\
NVIDIA RT-DETR, raw & 0.17 & 70.2 & 31.5 & 60.6 & n/a & 0.22 \\
NVIDIA RT-DETR, per-frame mode & 0.17 & 69.4 & 31.4 & 59.0 & n/a & 0.21 \\
MediaPipe Hands & \textbf{0.00} & 45.7 & 12.9 & 37.0 & n/a & \textbf{0.02} \\
\bottomrule
\end{tabular}
\end{adjustbox}
\end{table*}

Appendix~\ref{app:morediag} reports sensitivity to matching rules, box conventions and thresholds. Unmatched-output results are interpreted alongside the bystander-label audit in Appendix~\ref{app:unmatched_audit}. Table~\ref{tab:detroster} also reports performance on clean and randomly sampled reference clips.

\subsubsection{Ownership, side and temporal continuity}
\label{sec:exp_tracking}

Finding a hand does not establish whose hand it is or its anatomical side. WiLoR and HaMeR output 74.9\,\% and 93.6\,\% of labelled other-person hands; neither assigns ownership, so both require an additional wearer-selection step (Table~\ref{tab:owner}). Among wearer-only pipelines, ACE-Ego-Hand, ViDiHand2, MINT and EgoHand reach 94.2--97.9\,\% owner accuracy on bystander clips, Stereo and Mono 93.7\,\% and 93.3\,\%, and HaWoR 65.3\,\% (Table~\ref{tab:presence_main}). On anatomical side, Stereo and ViDiHand2 have the lowest overall error at 0.3\,\%, followed by Mono at 0.4\,\%, while HaMeR reaches 3.3\,\% and EgoHand 8.8\,\%. When only one wearer hand is visible, HaMeR's error rises to 12.1\,\% and EgoHand's to 24.5\,\% (Tables~\ref{tab:consistency_main} and~\ref{tab:presence_main}). Ownership selection and left/right assignment therefore expose different weaknesses among systems that successfully localize hands.

\begin{table*}[!tbp]
\centering
\caption{\textbf{Side assignment and continuity.} Left view, IoU~0.5; the final two columns use hands matched in both views. Flips and dropouts are conditional on matched observations. Definitions: Section~\ref{sec:evaluation}; condition breakdowns: Table~\ref{tab:cond_cons}.}
\label{tab:consistency_main}
\scriptsize
\setlength{\tabcolsep}{3pt}
\begin{adjustbox}{max width=\textwidth}
\begin{tabular}{lccccccc}
\toprule
\textbf{System} & \makecell{Side error\\(\%) $\downarrow$} & \makecell{Side flips\\/100 pairs $\downarrow$} & \makecell{Dropouts\\/matched track $\downarrow$} & \makecell{Never-matched\\tracks (\%) $\downarrow$} & \makecell{Their share of\\track frames (\%) $\downarrow$} & \makecell{Cross-view\\agreement (\%) $\uparrow$} & \makecell{Correct in\\both views (\%) $\uparrow$} \\
\midrule
\multicolumn{8}{l}{\textit{Full pipelines}} \\
RopediaXHand-Stereo & \textbf{0.3} & \textbf{0.07} & \textbf{0.37} & 13.3 & 2.4 & \textbf{99.9} & \textbf{99.7} \\
RopediaXHand-Mono & \underline{0.4} & \underline{0.18} & \underline{0.67} & \underline{10.8} & \underline{2.1} & 99.4 & 99.4 \\
EgoHand-v1 + RT-DETR & 8.8 & 1.76 & 1.62 & 19.3 & 4.1 & 93.2 & 88.9 \\
HaWoR & 2.3 & 0.54 & 1.77 & 21.2 & 6.0 & 98.2 & 97.7 \\
WiLoR & 5.0 & 3.09 & 2.04 & 15.1 & 3.8 & 95.6 & 94.1 \\
HaMeR & 3.3 & 2.91 & 1.73 & \textbf{10.2} & \textbf{1.3} & 95.5 & 94.5 \\
ACE-Ego-Hand & 0.6 & 0.28 & 3.07 & 18.9 & 7.6 & 99.4 & 99.3 \\
MINT & 0.5 & 0.29 & 1.77 & 20.2 & 5.3 & 99.4 & 99.3 \\
ViDiHand2 & \textbf{0.3} & \underline{0.18} & 0.93 & 11.8 & 2.8 & \underline{99.6} & \underline{99.5} \\
\midrule
\multicolumn{8}{l}{\textit{Detectors}} \\
RopediaXHand-Detector & \textbf{1.7} & \textbf{1.00} & \textbf{0.48} & \textbf{3.8} & \textbf{1.2} & \textbf{98.0} & \textbf{97.5} \\
Hands23 & 7.4 & 3.61 & \underline{1.25} & 9.3 & 1.8 & 93.6 & 90.4 \\
RTMW whole-body & \underline{2.4} & \underline{1.78} & 1.77 & \underline{8.7} & \underline{1.3} & \underline{97.3} & \underline{96.7} \\
WiLoR detector & 5.1 & 3.16 & 2.05 & 15.1 & 3.7 & 95.5 & 94.0 \\
NVIDIA RT-DETR, raw & 22.4 & 8.84 & 2.37 & 19.7 & 5.0 & 42.9 & 23.6 \\
NVIDIA RT-DETR, per-frame mode & 22.1 & 8.63 & 2.65 & 20.1 & 5.0 & 42.8 & 23.5 \\
MediaPipe Hands & 14.4 & 8.40 & 3.71 & 33.1 & 14.2 & 87.3 & 81.5 \\
\bottomrule
\end{tabular}
\end{adjustbox}
\end{table*}

Maintaining coverage and side identity over time further separates the pipelines. Mono has 0.67 internal dropouts per matched track, compared with ViDiHand2's 0.93 and 1.62--3.07 across the other external pipelines; Stereo has the fewest at 0.37. Mono also records fewer side flips than EgoHand and WiLoR: 0.18 per 100 matched observation pairs, versus 1.76 and 3.09. ViDiHand2 matches Mono's flip rate, while Stereo reaches 0.07 (Table~\ref{tab:consistency_main}). Among recovered tracks, Mono combines stable side assignments with fewer interruptions than the external pipelines. Stereo has the fewest internal dropouts and the lowest side-flip rate. These measures describe recovered tracks; Table~\ref{tab:consistency_main} separately reports tracks missed entirely and their share of reference hand-frames.

Cross-view evaluation tests whether anatomical side remains consistent and correct across camera images. The evaluated monocular systems process each view independently, while Stereo uses both views jointly. On hands matched in both views, we measure side agreement and the proportion assigned the correct side in both images; agreement alone can conceal a shared incorrect assignment. Stereo and ViDiHand2 assign the correct anatomical side in both views on 99.7\,\% and 99.5\,\% of jointly matched hands, Mono, ACE-Ego-Hand and MINT on 99.3 to 99.4\,\%, HaWoR on 97.7\,\%, HaMeR and WiLoR on 94.5\,\% and 94.1\,\%, and EgoHand on 88.9\,\%. Among detectors, \baselinedet{} reaches 97.5\,\%, RTMW 96.7\,\%, WiLoR's detector 94.0\,\% and Hands23 90.4\,\%, while NVIDIA's RT-DETR~\cite{egohand2026} in its raw-detection configuration reaches 23.6\,\% (Table~\ref{tab:consistency_main}). This exposes substantial differences in side consistency across views, beyond whether each image contains a correctly localized hand.

\subsubsection{Performance under difficult conditions}
\label{sec:exp_cond}

\begin{figure}[!tp]
\centering
\noindent\hspace*{\quallab}\parbox[b]{\dimexpr\linewidth-\quallab\relax}{%
\qualcol{9}{RopediaXHand-\\Stereo}\qualcol{9}{RopediaXHand-\\Mono}\qualcol{9}{ViDiHand2}\qualcol{9}{HaMeR}\qualcol{9}{WiLoR}%
\qualcol{9}{EgoHand-v1\\+ RT-DETR}\qualcol{9}{HaWoR}\qualcol{9}{MINT}\qualcol{9}{ACE-Ego-\\Hand}}\par\vspace{2pt}
\qualrow{No hands}{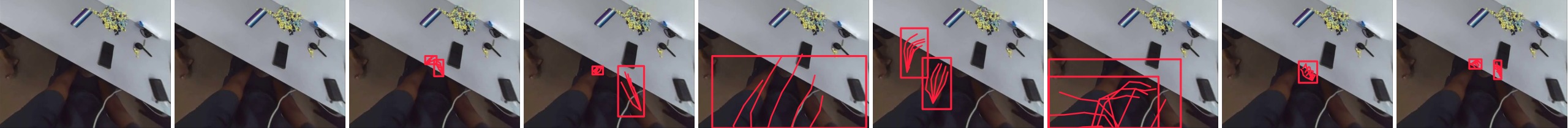}{hard_01_no_hands}
\qualrow{One wearer hand}{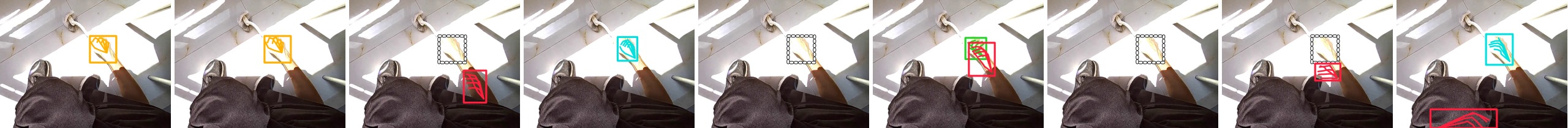}{hard_02_one_wearer_hand}
\qualrow{Bystander}{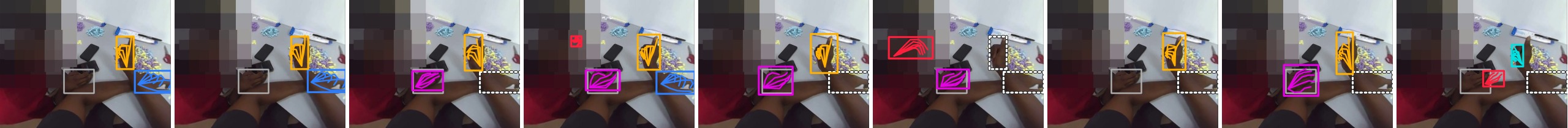}{hard_03_bystander}
\qualrow{Hand-like distractors}{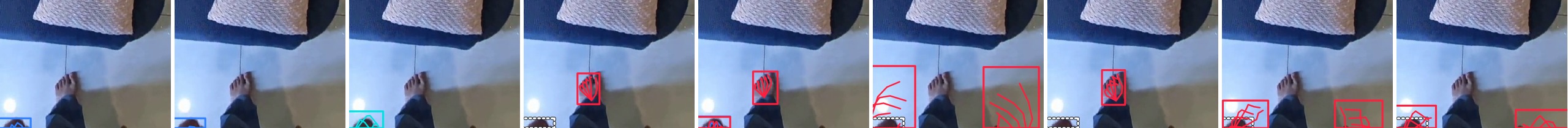}{hard_04_hand_like_distractors}
\qualrow{Crossing}{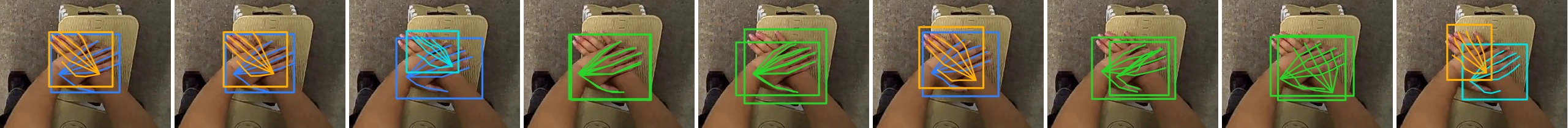}{hard_05_crossing}
\qualrow{Hand--hand overlap}{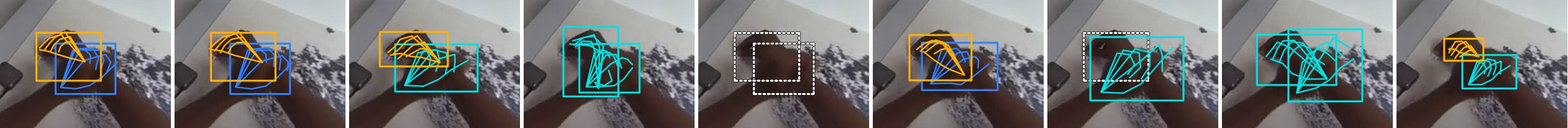}{hard_06_hand_hand_overlap}
\qualrow{Hand--object occlusion}{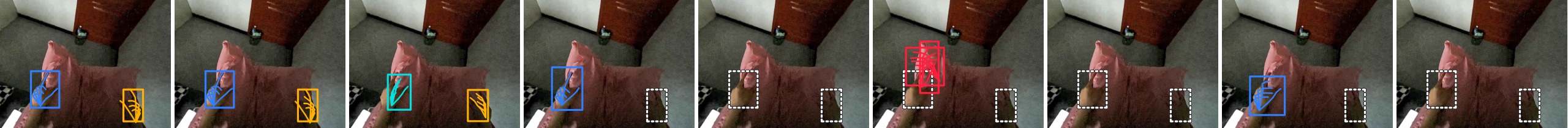}{hard_07_hand_object_occlusion}
\qualrow{Frame boundary}{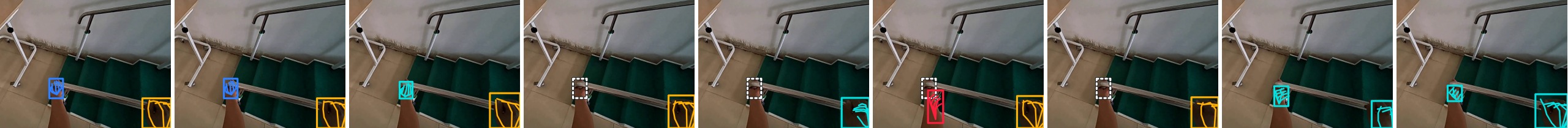}{hard_08_frame_boundary}
\qualrow{Small hands}{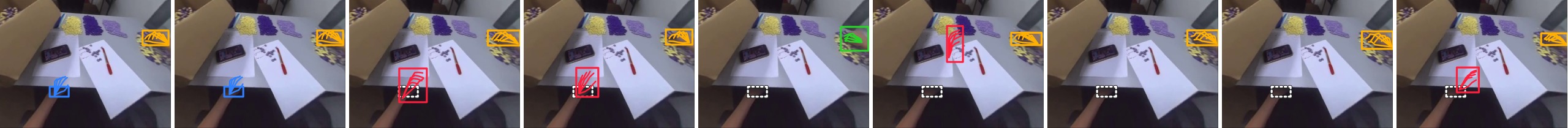}{hard_09_small_hands}
\qualrow{Gloves}{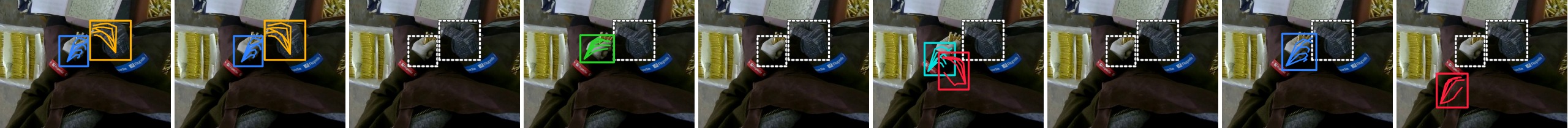}{hard_10_gloves}
\qualrow{Low image quality}{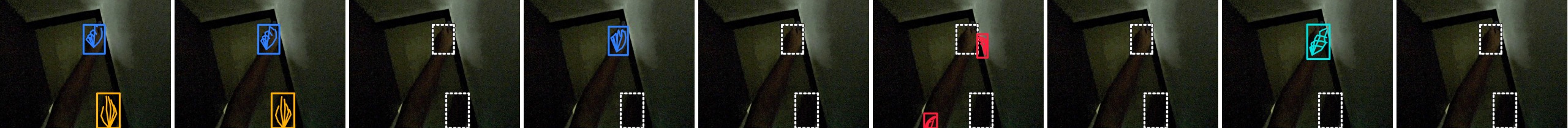}{hard_11_low_image_quality}
\qualrow{Walking}{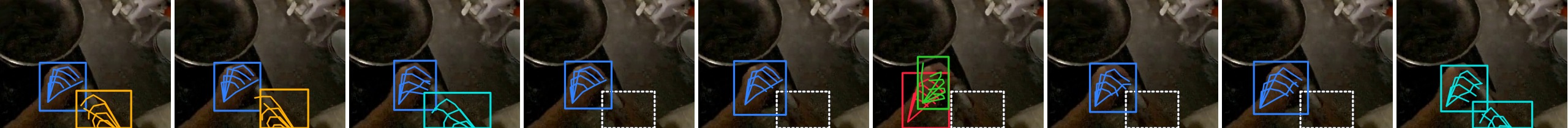}{hard_12_walking}
\qualrow{Fast head motion / blur}{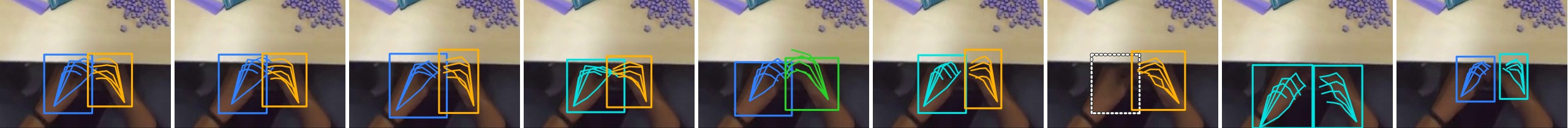}{hard_13_fast_head_motion_blur}
\qualhardlegend
\caption{\textbf{Full pipelines on one frame per hard condition.} Each row uses the same left-view crop. Colours mark output status; turquoise marks keypoint offsets. Dotted white boxes mark missed wearer hands. Examples illustrate characteristic failures, not their frequency. Matching and flagging: Appendix~\ref{app:qualitative}. Rows link to clip videos.}
\label{fig:qual_hard}
\end{figure}

Condition-level results distinguish failures in visibility, appearance and motion that the overall scores combine. Table~\ref{tab:conditions_heat} summarizes all nine pipelines; Figure~\ref{fig:qual_hard} shows one frame per condition. Appendices~\ref{app:main_tables} and~\ref{app:percat} give complete results and intervals.

\begin{table*}[!tbp]
\centering
\caption{\textbf{Pipelines under difficult conditions.} Left view, IoU~0.5; dropouts per matched track. Darker shading is better: recall 60--100\,\%, dropouts 4--0, side error 10--0\,\%. Bold/underline: best/second-best. Subset definitions and full results: Appendix~\ref{app:comparison_details}.}
\label{tab:conditions_heat}
\scriptsize
\setlength{\tabcolsep}{3pt}
\renewcommand{\arraystretch}{1.15}
\begin{adjustbox}{max width=\textwidth}
\begin{tabular}{l*{12}{c}}
\toprule
 & \multicolumn{8}{c}{\textbf{Wearer recall (\%) $\uparrow$}} & \multicolumn{2}{c}{\textbf{Dropouts $\downarrow$}} & \multicolumn{2}{c}{\textbf{Side error (\%) $\downarrow$}} \\
\cmidrule(lr){2-9}\cmidrule(lr){10-11}\cmidrule(lr){12-13}
\textbf{Pipeline} & \makecell{Hand\\overlap} & \makecell{Object occl.,\\partly hidden} & \makecell{Cut by\\border} & \makecell{Enters/\\leaves} & \makecell{Small\\hands} & Gloves & Walking & \makecell{Fast head\\motion} & \makecell{Hand\\overlap} & Gloves & Crossing & \makecell{Low\\light} \\
\midrule
\baselinestereo{} & \hR[\textbf]{93.5} & \hR[\textbf]{95.3} & \hR[\textbf]{91.5} & \hR[\textbf]{89.5} & \hR[\textbf]{82.4} & \hR[\underline]{92.6} & \hR[\textbf]{90.3} & \hR[\textbf]{90.6} & \hD[\textbf]{0.54} & \hD[\textbf]{0.43} & \hS[\textbf]{0.3} & \hS{0.2} \\
\baselinemono{} & \hR[\underline]{91.4} & \hR[\underline]{92.7} & \hR[\underline]{90.1} & \hR[\underline]{86.9} & \hR[\underline]{80.7} & \hR[\textbf]{92.7} & \hR[\underline]{89.4} & \hR[\underline]{88.0} & \hD[\underline]{0.85} & \hD[\underline]{0.57} & \hS{0.7} & \hS{0.2} \\
EgoHand-v1 + RT-DETR & \hR{79.8} & \hR{77.4} & \hR{79.2} & \hR{73.3} & \hR{42.9} & \hR{68.0} & \hR{75.2} & \hR{73.5} & \hD{2.19} & \hD{1.92} & \hS{19.8} & \hS{4.1} \\
HaWoR & \hR{76.8} & \hR{77.1} & \hR{78.4} & \hR{72.6} & \hR{51.3} & \hR{57.3} & \hR{77.9} & \hR{71.3} & \hD{2.40} & \hD{3.71} & \hS{2.8} & \hS{3.6} \\
WiLoR & \hR{79.8} & \hR{78.9} & \hR{83.8} & \hR{78.1} & \hR{54.7} & \hR{59.2} & \hR{80.8} & \hR{75.9} & \hD{3.14} & \hD{3.55} & \hS{5.7} & \hS{9.5} \\
HaMeR & \hR{87.6} & \hR{82.9} & \hR{85.7} & \hR{82.6} & \hR{79.4} & \hR{82.0} & \hR{81.9} & \hR{85.2} & \hD{2.24} & \hD{2.63} & \hS{2.8} & \hS{2.6} \\
ACE-Ego-Hand & \hR{56.6} & \hR{62.1} & \hR{70.7} & \hR{66.3} & \hR{49.3} & \hR{62.8} & \hR{71.9} & \hR{62.5} & \hD{3.87} & \hD{3.99} & \hS{1.1} & \hS[\underline]{0.1} \\
MINT & \hR{82.1} & \hR{75.1} & \hR{75.5} & \hR{66.4} & \hR{54.4} & \hR{66.5} & \hR{65.8} & \hR{67.6} & \hD{2.00} & \hD{2.19} & \hS{0.9} & \hS{0.3} \\
ViDiHand2 & \hR{90.3} & \hR{87.0} & \hR{89.4} & \hR{86.4} & \hR{77.3} & \hR{75.7} & \hR{86.3} & \hR{87.6} & \hD{1.16} & \hD{1.58} & \hS[\underline]{0.6} & \hS[\textbf]{0.0} \\
\bottomrule
\end{tabular}
\end{adjustbox}
\end{table*}

\runin{Interaction and visibility.}\label{sec:exp_cond_interaction}
Under object occlusion, Mono recovers 92.7\,\% of partly hidden wearer hands, compared with ViDiHand2's 87.0\,\%, HaMeR's 82.9\,\% and EgoHand's 77.4\,\%; Stereo reaches 95.3\,\%. Hand overlap also disrupts continuity: Mono has 0.85 dropouts per matched track, compared with ViDiHand2's 1.16, HaMeR's 2.24 and WiLoR's 3.14. Stereo has the fewest at 0.54 (Table~\ref{tab:conditions_heat}). These results show strengths in both recovering occluded hands and maintaining their tracks through overlap. Small hands remain a separate challenge: Mono and Stereo reach 80.7\,\% and 82.4\,\% recall, only modestly above HaMeR's 79.4\,\%, the strongest external result (Table~\ref{tab:cond_det}).

\runin{Appearance and motion.}\label{sec:exp_cond_appearance}
Gloves produce larger gaps between systems. Mono and Stereo achieve 92.7\,\% and 92.6\,\% recall, compared with HaMeR's 82.0\,\%, ViDiHand2's 75.7\,\% and EgoHand's 68.0\,\%, with fewer dropouts. Under fast head motion, Mono and ViDiHand2 are much closer at 88.0\,\% and 87.6\,\%, while HaMeR reaches 85.2\,\% and EgoHand 73.5\,\%. Stereo leads at 90.6\,\%. During walking, Mono and Stereo reach 89.4\,\% and 90.3\,\%, compared with ViDiHand2's 86.3\,\% (Table~\ref{tab:conditions_heat}). The relative gains thus vary by condition, with glove handling more clearly separating Mono from its closest competitors than fast head motion. Low-resolution and motion-blur results have fewer than 30 sessions and are not ranked (Table~\ref{tab:cond_cons}).

\runin{Brief events.} On Xperience-10M crossing clips, EgoHand's side error rises from 15.5\,\% over the whole clip to 31.0\,\% within the crossing window. Within that window, HaMeR scores 3.4\,\%, Mono 2.4\,\% and Stereo 0.4\,\% (Table~\ref{tab:eventwin}). Event-window scoring therefore reveals the severity of brief failures that even five-second averages can dilute.

\begin{table}[t]
\centering
\caption{\textbf{Event-window versus whole-clip scores on Xperience-10M.} Main values: event windows; parentheses: whole five-second clips. Same predictions, left view, IoU~0.5. Rankings use event-window values; headers give median window lengths. Scoring details: Appendix~\ref{app:comparison_details}.}
\label{tab:eventwin}
\scriptsize
\setlength{\tabcolsep}{3pt}
\begin{adjustbox}{max width=\columnwidth}
\begin{tabular}{lcccccc}
\toprule
 & \multicolumn{3}{c}{\textbf{Crossing} (median 0.40\,s)} & \multicolumn{3}{c}{\textbf{Fast head motion / blur} (0.45\,s)} \\
\cmidrule(lr){2-4}\cmidrule(lr){5-7}
\textbf{System} & \makecell{Side error\\(\%) $\downarrow$} & \makecell{Wearer recall\\(\%) $\uparrow$} & \makecell{Unmatched\\(/100 frames) $\downarrow$} & \makecell{Side error\\(\%) $\downarrow$} & \makecell{Wearer recall\\(\%) $\uparrow$} & \makecell{Unmatched\\(/100 frames) $\downarrow$} \\
\midrule
\baselinestereo{} & \textbf{0.4}\,{\tiny(0.8)} & \textbf{90.2}\,{\tiny(86.8)} & \textbf{5.6}\,{\tiny(5.0)} & \underline{0.2}\,{\tiny(1.1)} & \textbf{85.3}\,{\tiny(84.5)} & \textbf{8.3}\,{\tiny(7.3)} \\
\baselinemono{} & 2.4\,{\tiny(2.1)} & \underline{85.5}\,{\tiny(81.6)} & \underline{8.9}\,{\tiny(9.7)} & 0.8\,{\tiny(1.2)} & 81.0\,{\tiny(81.0)} & \underline{13.0}\,{\tiny(10.9)} \\
EgoHand-v1 + RT-DETR & 31.0\,{\tiny(15.5)} & 57.8\,{\tiny(64.9)} & 89.9\,{\tiny(76.9)} & 23.5\,{\tiny(17.6)} & 53.3\,{\tiny(62.3)} & 127.5\,{\tiny(110.0)} \\
HaWoR & 3.8\,{\tiny(5.1)} & 64.1\,{\tiny(63.1)} & 14.5\,{\tiny(18.1)} & 4.1\,{\tiny(4.3)} & 56.1\,{\tiny(56.7)} & 35.6\,{\tiny(37.0)} \\
WiLoR & 7.2\,{\tiny(7.7)} & 58.9\,{\tiny(65.8)} & 70.2\,{\tiny(69.7)} & 8.2\,{\tiny(7.4)} & 66.1\,{\tiny(62.5)} & 97.2\,{\tiny(108.9)} \\
HaMeR & 3.4\,{\tiny(4.2)} & 81.4\,{\tiny(82.1)} & 108.9\,{\tiny(122.9)} & 8.5\,{\tiny(5.3)} & 78.2\,{\tiny(79.5)} & 184.3\,{\tiny(189.9)} \\
ACE-Ego-Hand & 2.8\,{\tiny(4.1)} & 44.5\,{\tiny(43.8)} & 102.0\,{\tiny(101.8)} & \textbf{0.0}\,{\tiny(0.1)} & 59.3\,{\tiny(50.8)} & 58.3\,{\tiny(72.3)} \\
MINT & 4.7\,{\tiny(2.4)} & 68.1\,{\tiny(70.5)} & 49.6\,{\tiny(46.3)} & 0.3\,{\tiny(0.3)} & 62.0\,{\tiny(62.8)} & 69.3\,{\tiny(71.1)} \\
ViDiHand2 & \underline{1.7}\,{\tiny(1.6)} & 84.6\,{\tiny(83.3)} & 31.7\,{\tiny(32.2)} & \textbf{0.0}\,{\tiny(0.3)} & \underline{84.7}\,{\tiny(82.2)} & 34.4\,{\tiny(38.6)} \\
\bottomrule
\end{tabular}
\end{adjustbox}
\end{table}

\subsubsection{2D keypoint localization}
\label{sec:exp_recon}

High detection recall does not ensure accurate keypoints. We evaluate localization on 17{,}858 hand-frames matched by all nine pipelines, drawn from 77{,}391 eligible hand-frames in 2{,}080 clips annotated during the keypoint correction rounds. Stereo scores 79.9 PCK@0.1, followed by Mono at 77.0, HaMeR at 76.9 and WiLoR at 75.4; ViDiHand2 and EgoHand score 59.9 and 55.3. On reviewer-edited references, Stereo and HaMeR are closer at 65.9 and 64.8, while Mono scores 63.3 (Table~\ref{tab:pck_bench}). The strongest detection results therefore do not necessarily translate into the most accurate joint localization. Appendix~\ref{app:pck} details reference provenance and eligibility.

Common-match PCK measures localization only on hands recovered by every pipeline. We additionally report keypoint recall across all 77{,}391 eligible reference hand-frames, using the same localization threshold and counting every joint of an unmatched hand as a failure. Mono, HaMeR and Stereo are closely grouped at 43.3\,\%, 43.2\,\% and 42.6\,\%, respectively (Table~\ref{tab:pck_bench}). This measures how often a complete pipeline both finds a hand and localizes its joints accurately.

\begin{table}[t]
\centering
\begin{minipage}[t]{0.58\textwidth}
\vspace{0pt}
\centering
\caption{\textbf{2D keypoint accuracy, left view.} PCK@0.1: 17{,}858 common matches, including 6{,}719 edited references. Keypoint recall: all 77{,}391 eligible hand-frames in 2{,}080 clips, including gloves; misses score zero. Eligibility: Appendix~\ref{app:comparison_details}.}
\label{tab:pck_bench}
\small
\setlength{\tabcolsep}{4pt}
\begin{adjustbox}{max width=\linewidth}
\begin{tabular}{@{}lccc@{}}
\toprule
\textbf{System} & \makecell{PCK@0.1,\\common set $\uparrow$} & \makecell{PCK@0.1,\\edited $\uparrow$} & \makecell{Keypoint recall\\@0.1 (\%) $\uparrow$} \\
\midrule
\baselinestereo{} & \textbf{79.9}\,{\tiny[78, 82]} & \textbf{65.9}\,{\tiny[62, 69]} & 42.6\,{\tiny[40.5, 45.2]} \\
\baselinemono{} & \underline{77.0}\,{\tiny[75, 79]} & 63.3\,{\tiny[60, 67]} & 43.3\,{\tiny[41.4, 45.7]} \\
EgoHand-v1 + RT-DETR & 55.3\,{\tiny[53, 58]} & 47.1\,{\tiny[44, 50]} & 20.3\,{\tiny[18.8, 22.0]} \\
HaWoR & 46.8\,{\tiny[44, 49]} & 41.8\,{\tiny[39, 45]} & 18.3\,{\tiny[17.0, 19.8]} \\
WiLoR & 75.4\,{\tiny[74, 77]} & 62.7\,{\tiny[60, 66]} & 36.0\,{\tiny[34.1, 38.1]} \\
HaMeR & 76.9\,{\tiny[75, 79]} & \underline{64.8}\,{\tiny[62, 68]} & 43.2\,{\tiny[41.5, 45.0]} \\
ACE-Ego-Hand & 26.2\,{\tiny[25, 28]} & 23.6\,{\tiny[21, 26]} & 13.5\,{\tiny[12.7, 14.5]} \\
MINT & 29.0\,{\tiny[27, 31]} & 24.8\,{\tiny[23, 27]} & 13.4\,{\tiny[12.6, 14.3]} \\
ViDiHand2 & 59.9\,{\tiny[58, 62]} & 51.7\,{\tiny[49, 55]} & 31.7\,{\tiny[30.2, 33.3]} \\
\bottomrule
\end{tabular}
\end{adjustbox}
\end{minipage}\hfill
\begin{minipage}[t]{0.40\textwidth}
\vspace{0pt}
\centering
\caption{\textbf{Hand models with reference boxes and sides.} PCK@0.1 on 69{,}838 eligible hand-frames in 1{,}913 non-glove clips; 31{,}061 edited references. Dyn-HaMR, EgoHand and HaWoR receive whole tracks. Eligibility: Appendix~\ref{app:comparison_details}.}
\label{tab:pck_samebox}
\small
\setlength{\tabcolsep}{4pt}
\begin{adjustbox}{max width=\linewidth}
\begin{tabular}{@{}lcc@{}}
\toprule
\textbf{Hand model} & \makecell{PCK@0.1,\\all eligible $\uparrow$} & \makecell{PCK@0.1,\\edited $\uparrow$} \\
\midrule
\baseline{} & \textbf{61.8}\,{\tiny[60, 63]} & \textbf{43.0}\,{\tiny[41, 45]} \\
HaMeR & \underline{52.2}\,{\tiny[51, 54]} & \underline{39.3}\,{\tiny[37, 41]} \\
WiLoR & 51.6\,{\tiny[50, 53]} & 38.7\,{\tiny[37, 41]} \\
Dyn-HaMR & 48.4\,{\tiny[47, 50]} & 36.5\,{\tiny[35, 39]} \\
EgoHand-v1 & 38.4\,{\tiny[37, 40]} & 30.6\,{\tiny[29, 32]} \\
HaWoR & 32.1\,{\tiny[30, 34]} & 25.4\,{\tiny[23, 27]} \\
\bottomrule
\end{tabular}
\end{adjustbox}
\end{minipage}
\end{table}

Supplying reference boxes and anatomical sides separates hand-model accuracy from detection. Across 69{,}838 eligible non-glove hand-frames, \baseline{} scores 61.8 PCK@0.1, compared with HaMeR's 52.2, WiLoR's 51.6 and EgoHand's 38.4. Its paired lead over HaMeR is 9.6 points (95\,\% CI: 8.4--10.8), and remains positive on reviewer-edited references at 3.8 points (2.8--4.9). On hands missed by HaMeR's full pipeline, supplying reference boxes yields scores of 46.4 for \baseline{} and 29.8 for HaMeR. These results show that detection and pose estimation both contribute to failures on difficult hands (Table~\ref{tab:pck_samebox}).

On the non-glove condition subsets, Stereo's common-set PCK gains over HaMeR span walking, low light, overexposure, border cuts, occlusion and hand overlap. Paired intervals do not resolve differences for fast head motion or bystander clips. Most reviewer-edited condition differences are also unresolved, and HaMeR leads on edited fast-motion references (Table~\ref{tab:pck_cond}).

\subsubsection{Camera-space hand placement}
\label{sec:bench3d}

Accurate image-space localization does not establish where the hand lies in 3D. The stereo reference measures hand-level placement on 15{,}531 hand-frames matched by all nine pipelines. Mono achieves a median hand-centre error of 34.4\,mm, compared with EgoHand's 31.9\,mm and ViDiHand2's 36.7\,mm; WiLoR and HaMeR have larger errors of 40.5\,mm and 44.4\,mm. Stereo reaches 14.6\,mm, less than half the error of EgoHand, the strongest external pipeline on this measure (Table~\ref{tab:bench3d}).

This separation persists on matches with reviewer-confirmed right-view keypoints: Stereo's error is 15.9\,mm versus EgoHand's 34.0\,mm, with a paired lead of 18.1\,mm (95\,\% CI: 14.5--22.1). Stereo retains the lowest median hand-centre error on reviewer-confirmed references, after depth scaling, and across the tested reference offsets and condition subsets (Appendix~\ref{app:comparison_details}). These checks support its hand-placement advantage across the reference and scoring variants. Joint-level 3D accuracy is evaluated separately on public benchmarks in Section~\ref{sec:public_benchmarks}.

\begin{table}[t]
\centering
\caption{\textbf{Camera-space hand placement on \benchmark{}.} Median errors on 15{,}531 common matches (confirmed: 5{,}702 with reviewer-confirmed right-view keypoints). SRR@50: share of all 65{,}717 eligible reference hand-frames (confirmed: 34{,}779) whose matched hand centre lies within 50\,mm; misses count as failures. Scaled: one depth scale per system; depth spread: IQR of log depth ratio. Reference construction: Appendix~\ref{app:comparison_details}.}
\label{tab:bench3d}
\small
\setlength{\tabcolsep}{3pt}
\begin{adjustbox}{max width=\columnwidth}
\begin{tabular}{@{}lcccccc@{}}
\toprule
 & \multicolumn{4}{c}{\textbf{All right-view sources}} & \multicolumn{2}{c}{\textbf{Confirmed right view}} \\
\cmidrule(lr){2-5}\cmidrule(lr){6-7}
\textbf{System} & \makecell{Hand centre\\(mm) $\downarrow$} & \makecell{Scaled\\(mm) $\downarrow$} & \makecell{Depth spread\\(\%) $\downarrow$} & \makecell{SRR@50\\(\%) $\uparrow$} & \makecell{Hand centre\\(mm) $\downarrow$} & \makecell{SRR@50\\(\%) $\uparrow$} \\
\midrule
\baselinestereo{} & \textbf{14.6}\,{\tiny[13, 16]} & \textbf{14.2} & \textbf{6.6} & \textbf{50.4} & \textbf{15.9}\,{\tiny[14, 18]} & \textbf{41.9} \\
\baselinemono{} & 34.4\,{\tiny[32, 38]} & 35.3 & 16.1 & 34.7 & 38.1\,{\tiny[34, 43]} & 27.4 \\
EgoHand-v1 + RT-DETR & \underline{31.9}\,{\tiny[30, 35]} & 30.8 & 13.7 & 28.4 & \underline{34.0}\,{\tiny[30, 38]} & 23.3 \\
HaWoR & 59.9\,{\tiny[53, 68]} & 35.9 & 16.6 & 19.1 & 64.2\,{\tiny[55, 75]} & 14.6 \\
HaMeR & 44.4\,{\tiny[41, 48]} & 39.7 & 19.3 & 31.0 & 46.7\,{\tiny[42, 53]} & 25.4 \\
WiLoR & 40.5\,{\tiny[37, 45]} & 37.5 & 18.4 & 30.2 & 41.3\,{\tiny[36, 47]} & 23.8 \\
ViDiHand2 & 36.7\,{\tiny[33, 41]} & \underline{27.8} & \underline{13.3} & \underline{40.0} & 39.0\,{\tiny[35, 44]} & \underline{35.2} \\
MINT & 57.0\,{\tiny[53, 62]} & 38.3 & 16.5 & 24.2 & 59.4\,{\tiny[54, 67]} & 20.8 \\
ACE-Ego-Hand & 198.3\,{\tiny[184, 209]} & 55.8 & 23.3 & 3.7 & 193.5\,{\tiny[177, 210]} & 4.0 \\
\bottomrule
\end{tabular}
\end{adjustbox}
\end{table}

\subsection{Evaluation on public benchmarks}
\label{sec:public_benchmarks}

\subsubsection{Detection on public datasets}
\label{sec:public2d}

We evaluate detectors on common held-out subsets of Hands23-EPIC and HInt, and the released EgoDaily test split. On Hands23-EPIC, \baselinedet{} achieves 97.7 AP50, compared with Hands23's 97.2 and WiLoR's 94.1. On EgoDaily, it reaches 96.4 AP50, ahead of WiLoR at 90.1 and Hands23 at 85.9 (Table~\ref{tab:public2d_det}). HInt reports annotated-target recall only because other hands are not exhaustively labelled. Appendix~\ref{app:public2d_details} details test populations and scoring.

\begin{table*}[t]
\centering
\caption{\textbf{Public detection benchmarks.} IoU~0.5 on common held-out Hands23-EPIC/HInt subsets and the EgoDaily test split. HInt measures annotated-target recall only. --: no confidence output. Populations and settings: Appendix~\ref{app:public2d_details}.}
\label{tab:public2d_det}
\scriptsize
\setlength{\tabcolsep}{3pt}
\begin{adjustbox}{max width=\textwidth}
\begin{tabular}{lcccccccc}
\toprule
 & \multicolumn{2}{c}{\textbf{Hands23-EPIC}} & \multicolumn{2}{c}{\textbf{HInt recall (\%)}} & \multicolumn{2}{c}{\textbf{EgoDaily AP50}} & \multicolumn{2}{c}{\textbf{\benchmark{}}} \\
\cmidrule(lr){2-3}\cmidrule(lr){4-5}\cmidrule(lr){6-7}\cmidrule(lr){8-9}
\textbf{System} & AP50 & Recall (\%) & EPIC & Ego4D & All activities & \makecell{Wearer\\running} & All-hand AP50 & \makecell{Wearer\\recall (\%)} \\
\midrule
RopediaXHand-Detector & \textbf{97.7} & \textbf{98.3} & \textbf{92.0} & \textbf{93.4} & \textbf{96.4} & \textbf{83.5} & \textbf{95.0} & \textbf{93.4} \\
Hands23 & \underline{97.2} & \underline{97.3} & \underline{91.3} & 87.9 & 85.9 & 31.2 & \underline{87.2} & \underline{86.8} \\
WiLoR detector & 94.1 & 92.0 & 88.6 & 84.5 & \underline{90.1} & \underline{56.6} & 77.1 & 79.3 \\
RTMW whole-body & 89.5 & 92.6 & 89.1 & \underline{89.5} & 83.6 & 51.3 & 73.9 & 86.6 \\
NVIDIA RT-DETR, raw & 88.1 & 87.3 & 84.9 & 77.0 & 66.6 & 11.1 & 65.5 & 72.0 \\
MediaPipe Hands & -- & 45.4 & 47.4 & 43.8 & -- & -- & -- & 45.7 \\
\bottomrule
\end{tabular}
\end{adjustbox}
\end{table*}

Performance varies substantially by activity. On EgoDaily's office-object tasks, including typing and writing, all confidence-scored detectors reach 98.1--98.9 AP50. During wearer running, \baselinedet{} scores 83.5, compared with WiLoR's 56.6, Hands23's 31.2 and NVIDIA's RT-DETR at 11.1 (Table~\ref{tab:egodaily_activities}).

On EgoHandBench's six datasets with training splits, Mono scores 98.6 F1 under the official rule, close to MINT's 98.5 and above WiLoR's 97.0 and HaMeR's 93.1. ViDiHand2 and ACE-Ego-Hand, trained on the benchmark's training splits, lead at 100.0 and 99.6. The matching rule matters: under IoU~0.5, Mono scores 98.0 F1, while MINT falls to 78.7 (Table~\ref{tab:public2d_ehb6}). Appendix~\ref{app:public2d_details} specifies both scoring rules.

\begin{table}[t]
\centering
\caption{\textbf{Pipeline detection on EgoHandBench (\%).} Unweighted mean over six datasets. Official F1 uses the benchmark rule; IoU~0.5 scores use the alternative localization rule (Appendix~\ref{app:public2d_details}). $^\dagger$Trained on the benchmark training splits.}
\label{tab:public2d_ehb6}
\scriptsize
\setlength{\tabcolsep}{4pt}
\begin{tabular}{lcccc}
\toprule
\textbf{System} & Official F1 $\uparrow$ & \makecell{IoU 0.5\\recall $\uparrow$} & \makecell{IoU 0.5\\precision $\uparrow$} & \makecell{IoU 0.5\\F1 $\uparrow$} \\
\midrule
ViDiHand2$^\dagger$ & \textbf{100.0} & \textbf{99.5} & \textbf{99.5} & \textbf{99.5} \\
ACE-Ego-Hand$^\dagger$ & \underline{99.6} & \underline{98.8} & \textbf{99.5} & \underline{99.1} \\
\baselinemono{} & 98.6 & 96.8 & \underline{99.3} & 98.0 \\
MINT & 98.5 & 78.0 & 79.3 & 78.7 \\
WiLoR & 97.0 & 94.2 & 98.4 & 96.2 \\
HaMeR & 93.1 & 89.5 & 91.9 & 90.6 \\
\bottomrule
\end{tabular}
\end{table}

Public benchmarks still expose substantial detection failures, particularly during motion. \benchmark{} complements these evaluations with explicit tests of ownership, side assignment and continuity across targeted difficult conditions.

\subsubsection{2D localization with reference boxes on HInt}

All models receive the same reference boxes, sides and image regions, isolating keypoint localization from detection. On EPIC-VISOR, \baseline{} reaches 85.6 PCK@0.1, compared with WiLoR's 80.2 and HaMeR's 77.6. On Ego4D, it scores 78.5, compared with WiLoR's 72.3 and HaMeR's 72.0. Table~\ref{tab:hint_givenbox} also reports EgoHand, Dyn-HaMR and HaWoR.

\begin{table}[t]
\centering
\caption{\textbf{HInt keypoints with reference boxes and sides.} EPIC-VISOR/Ego4D: 1{,}906/1{,}714 hands. Same image region; released weights. Rows ordered by EPIC-VISOR PCK@0.1. Crop and scoring details: Appendix~\ref{app:comparison_details}.}
\label{tab:hint_givenbox}
\scriptsize
\setlength{\tabcolsep}{4pt}
\begin{adjustbox}{max width=\columnwidth}
\begin{tabular}{lcccccc}
\toprule
 & \multicolumn{3}{c}{\textbf{EPIC-VISOR, PCK (\%) $\uparrow$}} & \multicolumn{3}{c}{\textbf{Ego4D, PCK (\%) $\uparrow$}} \\
\cmidrule(lr){2-4}\cmidrule(lr){5-7}
\textbf{System} & @0.05 & @0.1 & @0.15 & @0.05 & @0.1 & @0.15 \\
\midrule
\baseline{} hand model & \textbf{54.1} & \textbf{85.6} & \textbf{94.4} & \textbf{48.2} & \textbf{78.5} & \textbf{89.5} \\
WiLoR, released model & \underline{48.2} & \underline{80.2} & 91.4 & \underline{41.4} & \underline{72.3} & 85.4 \\
EgoHand-v1, released model & 39.5 & 77.7 & \underline{92.4} & 30.9 & 68.0 & \underline{86.0} \\
HaMeR, released model & 44.5 & 77.6 & 89.7 & 39.9 & 72.0 & 84.9 \\
Dyn-HaMR, released model & 37.0 & 75.4 & 89.7 & 36.2 & 71.0 & 85.1 \\
HaWoR, released model & 17.7 & 48.7 & 70.7 & 15.9 & 45.0 & 67.2 \\
\bottomrule
\end{tabular}
\end{adjustbox}
\end{table}

\subsubsection{Full-frame 3D accuracy on SHOW3D}
\label{sec:public3d}

We follow the full-frame SHOW3D protocol~\cite{macrohands2026,rim2026show3d} on 72 held-out scenes without reference boxes. Cam-MPJPE measures unaligned camera-space joint error; recall requires the correct side and box IoU above 0.5. PA-MPJPE measures pose error after similarity alignment. RopediaXHand also uses the released headset trajectory, and Stereo uses a second camera. Appendix~\ref{app:comparison_details} records inputs and sampling.

\begin{table}[t]
\centering
\caption{\textbf{SHOW3D full-frame 3D accuracy.} 72 test scenes, 116{,}740 hands; no reference boxes. RopediaXHand also uses the released headset trajectory. Brackets: 95\,\% scene-bootstrap intervals. Adapters and sampling: Appendix~\ref{app:comparison_details}.}
\label{tab:public3d}
\small
\begin{tabular}{@{}lcccc@{}}
\toprule
\textbf{System} & \textbf{Cameras} & \makecell{Cam-MPJPE\\(mm) $\downarrow$} & \makecell{Recall\\(\%) $\uparrow$} & \makecell{PA-MPJPE\\(mm) $\downarrow$} \\
\midrule
\baselinestereo{} & 2 & \textbf{15.8}\,{\tiny[15.0, 16.6]} & \textbf{98.4}\,{\tiny[97.7, 99.0]} & 10.0 \\
\baselinemono{} & 1 & \underline{26.7}\,{\tiny[24.3, 29.2]} & \underline{97.0}\,{\tiny[95.4, 98.4]} & 10.3 \\
\midrule
ViDiHand2 & 1 & 36.1\,{\tiny[32.4, 39.9]} & 94.9\,{\tiny[92.4, 97.0]} & 10.2 \\
EgoHand-v1 + RT-DETR & 1 & 48.1\,{\tiny[41.4, 55.8]} & 85.8\,{\tiny[81.7, 89.5]} & \textbf{9.1} \\
WiLoR & 1 & 51.0\,{\tiny[40.9, 66.2]} & 73.2\,{\tiny[67.2, 78.6]} & \underline{9.9} \\
MINT & 1 & 54.2\,{\tiny[49.4, 58.8]} & 80.0\,{\tiny[75.9, 83.9]} & 12.1 \\
HaWoR & 1 & 58.0\,{\tiny[43.5, 83.1]} & 88.4\,{\tiny[84.9, 91.6]} & 10.0 \\
HaMeR & 1 & 62.7\,{\tiny[50.2, 79.4]} & 77.7\,{\tiny[72.4, 82.4]} & 10.7 \\
ACE-Ego-Hand & 1 & 70.9\,{\tiny[65.3, 76.1]} & 66.1\,{\tiny[61.2, 71.2]} & 11.2 \\
\bottomrule
\end{tabular}
\end{table}

Mono achieves 26.7\,mm Cam-MPJPE, compared with ViDiHand2's 36.1\,mm, EgoHand's 48.1\,mm and WiLoR's 51.0\,mm. Its recall is 97.0\,\%, compared with 94.9\,\% for ViDiHand2 and 85.8\,\% for EgoHand. Stereo achieves the lowest camera-space error and highest recall, at 15.8\,mm and 98.4\,\%.

After similarity alignment, EgoHand has the lowest error at 9.1\,mm, followed by WiLoR at 9.9\,mm. Stereo and Mono score 10.0\,mm and 10.3\,mm, respectively. Their advantage is therefore in camera-space reconstruction and coverage, while EgoHand leads aligned pose accuracy.

\subsubsection{3D accuracy with reference boxes on H2O and ARCTIC}
\label{sec:egohand_protocol}

We follow EgoHand's single-frame protocol~\cite{egohand2026} on H2O~\cite{kwon2021h2o} and ARCTIC~\cite{fan2023arctic}. Each model receives a box derived from the projected ground-truth MANO mesh and applies its own crop rule. MPJPE measures wrist-relative joint error, PA-MPJPE applies similarity alignment, and RTE measures camera-space wrist error.

\begin{table}[t]
\centering
\caption{\textbf{3D accuracy with reference boxes: EgoHand protocol.} Mean (90th percentile), mm. H2O: subject-4 test; ARCTIC: egocentric validation. ARCTIC baselines use published results~\cite{egohand2026}; $^\dagger$trained on ARCTIC, not ranked. Setup: Appendix~\ref{app:comparison_details}.}
\label{tab:egohand_protocol}
\small
\setlength{\tabcolsep}{4pt}
\begin{tabular}{@{}llccc@{}}
\toprule
& \textbf{System} & \makecell{MPJPE\\(mm) $\downarrow$} & \makecell{PA-MPJPE\\(mm) $\downarrow$} & \makecell{RTE\\(mm) $\downarrow$} \\
\midrule
\multirow{5}{*}{\rotatebox{90}{\textbf{H2O}}}
& \baseline{} hand model & \textbf{8.64} {\tiny(12.75)} & \textbf{4.44} {\tiny(6.17)} & \textbf{14.17} {\tiny(26.33)} \\
& EgoHand-v1~\cite{egohand2026} & \underline{11.02} {\tiny(15.85)} & 5.70 {\tiny(7.46)} & 23.60 {\tiny(39.39)} \\
& WiLoR~\cite{potamias2024wilor} & 16.88 {\tiny(27.45)} & \underline{5.57} {\tiny(7.94)} & \underline{21.57} {\tiny(42.99)} \\
& HaMeR~\cite{pavlakos2024hamer} & 17.95 {\tiny(28.84)} & 6.41 {\tiny(9.27)} & 23.91 {\tiny(45.70)} \\
& HaWoR~\cite{zhang2025hawor} & 15.09 {\tiny(21.81)} & 6.27 {\tiny(8.87)} & 31.97 {\tiny(54.30)} \\
\midrule
\multirow{5}{*}{\rotatebox{90}{\textbf{ARCTIC}}}
& \baseline{} hand model & \textbf{15.02} {\tiny(22.70)} & \textbf{6.41} {\tiny(9.32)} & \textbf{23.40} {\tiny(42.30)} \\
& EgoHand-v1~\cite{egohand2026} & \underline{17.53} {\tiny(24.78)} & \underline{9.04} {\tiny(12.27)} & \underline{23.88} {\tiny(42.26)} \\
& HaMeR~\cite{pavlakos2024hamer} & 26.44 {\tiny(38.05)} & 10.33 {\tiny(15.18)} & 48.35 {\tiny(87.70)} \\
& Dyn-HaMR~\cite{yu2025dynhamr} & 26.60 {\tiny(38.41)} & 10.46 {\tiny(15.40)} & 50.40 {\tiny(91.61)} \\
& WiLoR$^\dagger$~\cite{potamias2024wilor} & 14.27 {\tiny(21.19)} & 6.31 {\tiny(9.33)} & 37.16 {\tiny(69.46)} \\
\bottomrule
\end{tabular}
\end{table}

On H2O, \baseline{} leads all three measures. Its MPJPE is 8.64\,mm, compared with EgoHand's 11.02\,mm, the strongest external result. It achieves 4.44\,mm PA-MPJPE and 14.17\,mm RTE, compared with WiLoR's 5.57\,mm and 21.57\,mm, the best external values for those measures.

On ARCTIC, \baseline{} achieves 15.02\,mm MPJPE and 6.41\,mm PA-MPJPE, compared with EgoHand's published 17.53\,mm and 9.04\,mm. Their RTE values are closer, at 23.40\,mm and 23.88\,mm. WiLoR reaches lower MPJPE and PA-MPJPE at 14.27\,mm and 6.31\,mm, but its training data include ARCTIC, so it is shown separately from the ranking.

\subsection{Human assessment of annotation quality}
\label{sec:humanstudy}

We conduct a blind study on 600 five-second clips, 200 each from Lightwheel, GenRobot and Xperience-10M, mostly selected for difficult conditions. Three graders independently score four anonymous annotation overlays, presented in randomized positions: released labels, Perceptron, EgoHand-v1 with RT-DETR, and RopediaXHand-Stereo. All panels use the same video and rendering style; grades range from 1 to 5, with 5 best. Graders assess hand coverage, extra hands, side assignment, keypoint alignment and temporal stability. Stereo uses both cameras, while Perceptron and EgoHand use monocular input.  Appendix~\ref{app:humanstudy} details selection and grading.

Stereo receives the highest mean grade on every source. Overall, it scores 3.44, compared with 2.57 for Perceptron, 2.56 for released labels and 1.92 for EgoHand. Its paired lead over Perceptron is 0.87 (95\% CI: 0.78–0.96): Stereo scores higher on 409 clips, ties on 112 and scores lower on 79. The advantage persists under stricter review filtering and grader normalization.

On Lightwheel, Stereo scores 3.83, ahead of Perceptron at 3.28 and released labels at 3.26. On GenRobot, it scores 3.71, followed by released labels at 2.95 and Perceptron at 2.68. On Xperience-10M, Stereo scores 2.77, compared with 1.73 for Perceptron and 1.41 for released labels. The latter come from our earlier pipeline, so this comparison measures an annotation update. Together, the results show a consistent advantage in perceived annotation quality over the open-source EgoHand–RT-DETR pipeline, the commercial Perceptron service, and released annotations from Lightwheel and GenRobot.

\begin{table}[t]
\centering
\caption{\textbf{Blind annotation grades (1--5; 5 best).} Three graders per clip. $\Delta$: paired Stereo--Perceptron difference; brackets: 95\,\% clip-bootstrap interval. W/T/L: clip-mean wins/ties/losses. Mean grades ranked within rows. Aggregation: Appendix~\ref{app:humanstudy}.}
\label{tab:blindrun_prop}
\scriptsize
\setlength{\tabcolsep}{3pt}
\begin{tabular}{lccccccc}
\toprule
\textbf{Source} & \textbf{Usable clips} & \textbf{\baselinestereo} & \textbf{Perceptron} & \textbf{EgoHand + RT-DETR} & \textbf{Released labels} & \textbf{$\Delta$ vs Perceptron [CI]} & \textbf{W/T/L} \\
\midrule
Lightwheel & 200 & \textbf{3.83} & \underline{3.28} & 2.38 & 3.26 & $+$0.56 [$+$0.42, $+$0.70] & 113/44/43 \\
GenRobot & 200 & \textbf{3.71} & 2.68 & 2.04 & \underline{2.95} & $+$1.02 [$+$0.88, $+$1.18] & 150/28/22 \\
Xperience-10M & 200 & \textbf{2.77} & \underline{1.73} & 1.31 & 1.41 & $+$1.04 [$+$0.90, $+$1.20] & 146/40/14 \\
\midrule
All three & 600 & \textbf{3.44} & \underline{2.57} & 1.92 & 2.56 & $+$0.87 [$+$0.78, $+$0.96] & 409/112/79 \\
\bottomrule
\end{tabular}
\end{table}

\begin{figure}[!t]
\setlength{\quallab}{1.95cm}
\centering
\noindent\hspace*{\quallab}\parbox[b]{\dimexpr\linewidth-\quallab\relax}{%
\qualcol{4}{RopediaXHand-Stereo}\qualcol{4}{Perceptron}\qualcol{4}{EgoHand-v1 + RT-DETR}\qualcol{4}{Released labels}}\par\vspace{2pt}
\qualrow{Lightwheel\\{\tiny one wearer hand}}{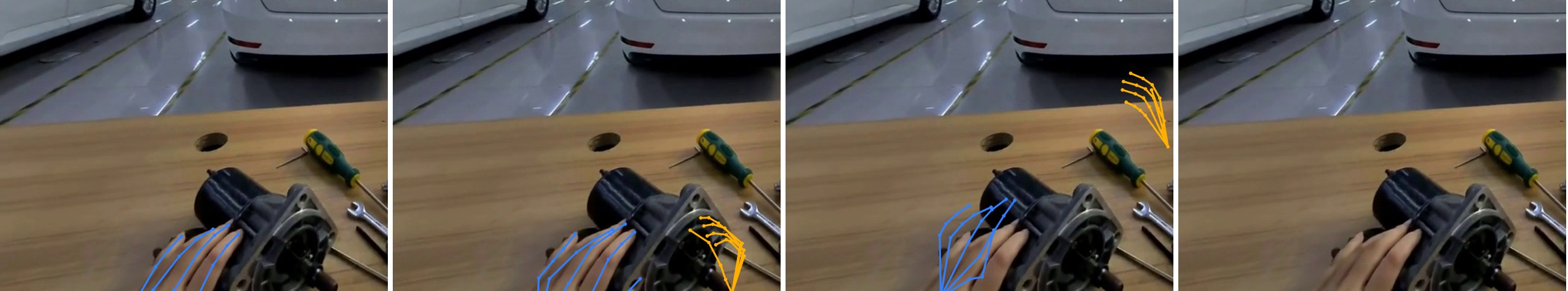}{blind_lightwheel}
\qualgrades{\textbf{4.00} (4, 5, 3)}{1.67 (3, 1, 1)}{1.67 (3, 1, 1)}{1.67 (3, 1, 1)}
\qualrow{GenRobot\\{\tiny hand-like distractor}}{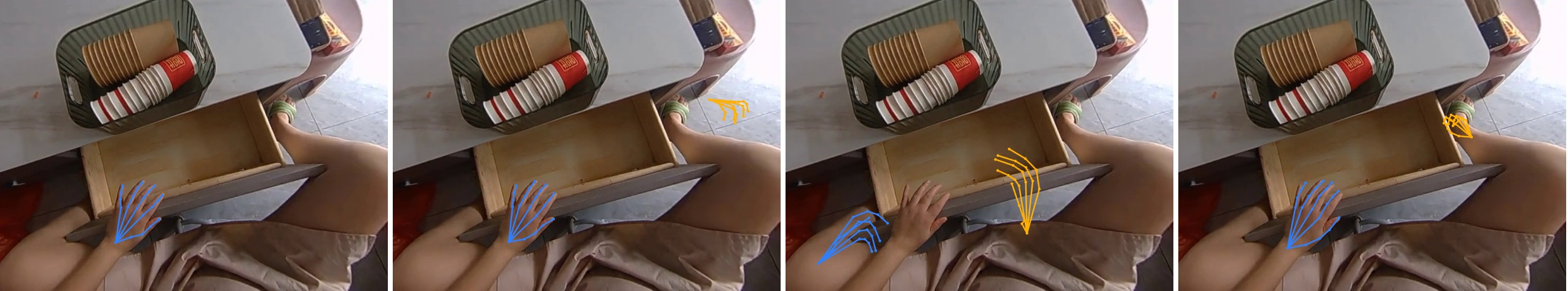}{blind_genrobot}
\qualgrades{\textbf{4.33} (5, 5, 3)}{1.33 (1, 2, 1)}{1.33 (1, 2, 1)}{1.67 (1, 3, 1)}
\qualrow{Xperience-10M\\{\tiny bystander}}{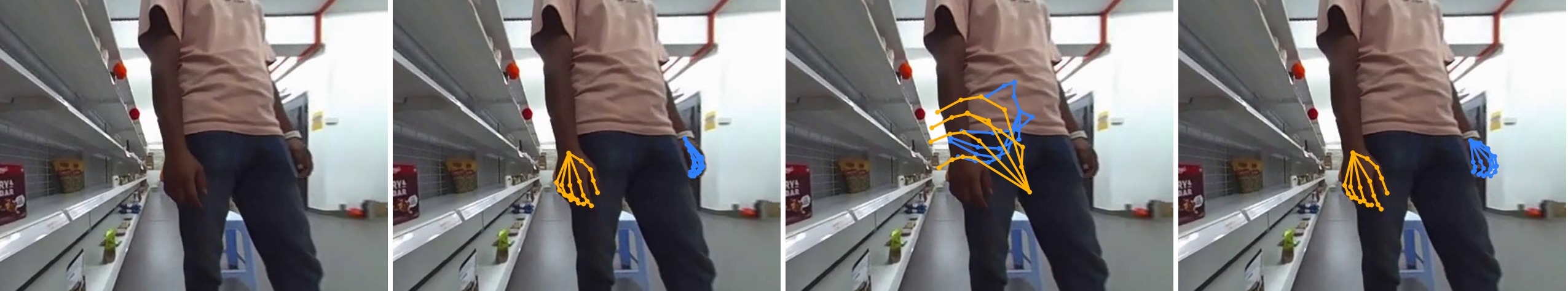}{blind_xperience10m}
\qualgrades{\textbf{4.33} (4, 5, 4)}{1.00 (1, 1, 1)}{1.00 (1, 1, 1)}{1.00 (1, 1, 1)}
\caption{\textbf{Blind-study examples from three sources.} Values show mean (individual) grades; blue/amber mark left/right hands. Graders saw anonymous, randomly positioned panels. Examples were selected where graders preferred Stereo; aggregate results are in Table~\ref{tab:blindrun_prop}. Rows link to clip videos.}
\label{fig:qual_blind}
\end{figure}

\label{sec:exp_findings}

\section{Limitations}
\label{sec:discussion}

EHLE targets short, challenging events. Its scores measure performance under these conditions rather than the frequency of failures in everyday recordings, and five-second clips do not assess long-term tracking. Although recordings span diverse environments and activities, viewpoint diversity is limited by the represented camera placements and fields of view, predominantly HOMIE Gen 1 and Gen 2 with additional industrial rigs for glove clips. Generalization to other capture configurations remains untested.

Reference labels are initialized by RopediaXHand-Stereo using our detector, then reviewed and corrected by annotators who can also add missed wearer hands. This shared initialization may influence comparisons with these systems. Other-person annotations cover proposal-identified hands, limiting evaluations that require exhaustive labels for all visible hands.

\section{Conclusion}
\label{sec:conclusion}

Ego Hands’ Last Exam (\benchmark{}) evaluates hand annotation systems on 3,600 reviewed stereo clips spanning 13 hard conditions, alongside clean and randomly sampled clips. Full-frame scoring exposes failures in detection, ownership, left/right assignment, continuity and pose that whole-video averages or supplied-box evaluation can obscure. Finding the correct hands remains a bottleneck: the seven external pipelines miss 11.8–35.8\% of wearer hands at the evaluated operating points. RopediaXHand-Stereo achieves the highest overall wearer recall, the fewest internal dropouts per recovered track and the lowest side-flip rate among the tested pipelines. It also receives the highest mean quality grade on all three sources in a 600-clip blind study.

We release the clips, reference annotations, evaluation code and protocol to make these failures reproducible and guide improvements toward reliable hand annotations for robot learning.

{
\small
\bibliography{references}

\begin{thebibliography}{128}
\providecommand{\natexlab}[1]{#1}

\bibitem[{Akada et~al.(2024)Akada, Wang, Golyanik, and
  Theobalt}]{akada2024unrealego2}
Hiroyasu Akada, Jian Wang, Vladislav Golyanik, and Christian Theobalt. 2024.
\newblock \href {https://arxiv.org/abs/2401.00889} {{3D} human pose perception
  from egocentric stereo videos}.
\newblock In \emph{CVPR}.

\bibitem[{Akada et~al.(2022)Akada, Wang, Shimada, Takahashi, Theobalt, and
  Golyanik}]{akada2022unrealego}
Hiroyasu Akada, Jian Wang, Soshi Shimada, Masaki Takahashi, Christian Theobalt,
  and Vladislav Golyanik. 2022.
\newblock \href {https://arxiv.org/abs/2208.01633} {{UnrealEgo}: A new dataset
  for robust egocentric {3D} human motion capture}.
\newblock In \emph{ECCV}.

\bibitem[{Armagan et~al.(2020)}]{armagan2020hands2019}
Anil Armagan and 1 others. 2020.
\newblock \href {https://arxiv.org/abs/2003.13764} {Measuring generalisation to
  unseen viewpoints, articulations, shapes and objects for {3D} hand pose
  estimation under {Hand-Object} interaction}.
\newblock In \emph{ECCV}.

\bibitem[{Bambach et~al.(2015)Bambach, Lee, Crandall, and
  Yu}]{bambach2015egohands}
Sven Bambach, Stefan Lee, David~J. Crandall, and Chen Yu. 2015.
\newblock Lending a hand: Detecting hands and recognizing activities in complex
  egocentric interactions.
\newblock In \emph{ICCV}.

\bibitem[{Banerjee et~al.(2025)Banerjee, Shkodrani, Moulon, Hampali, Han,
  Zhang, Zhang, Fountain, Miller, Basol, Newcombe, Wang, Engel, and
  Hodan}]{banerjee2024hot3d}
Prithviraj Banerjee, Sindi Shkodrani, Pierre Moulon, Shreyas Hampali, Shangchen
  Han, Fan Zhang, Linguang Zhang, Jade Fountain, Edward Miller, Selen Basol,
  Richard Newcombe, Robert Wang, Jakob~Julian Engel, and Tomas Hodan. 2025.
\newblock \href {https://arxiv.org/abs/2411.19167} {{HOT3D}: Hand and object
  tracking in {3D} from egocentric {Multi-View} videos}.
\newblock In \emph{CVPR}.

\bibitem[{Bansal et~al.(2026)Bansal, Zhu, Tripathi, Zhao, Black, and
  Damen}]{bansal2026epiccontact}
Siddhant Bansal, Zhifan Zhu, Shashank Tripathi, Jiahe Zhao, Michael~J. Black,
  and Dima Damen. 2026.
\newblock \href {https://arxiv.org/abs/2606.30598} {Towards in-the-wild
  egocentric {3D} {Hand-Object} pose estimation}.
\newblock In \emph{ECCV}.

\bibitem[{Boutis et~al.(2022)Boutis, Batzos, Konstantoudakis, Dimou, and
  Daras}]{boutis2022mchands}
Prodromos Boutis, Zisis Batzos, Konstantinos Konstantoudakis, Anastasios Dimou,
  and Petros Daras. 2022.
\newblock {MC-hands-1M}: A glove-wearing hand dataset for pose estimation.
\newblock \emph{arXiv preprint arXiv:2210.10428}.

\bibitem[{Brahmbhatt et~al.(2020)Brahmbhatt, Tang, Twigg, Kemp, and
  Hays}]{brahmbhatt2020contactpose}
Samarth Brahmbhatt, Chengcheng Tang, Christopher~D. Twigg, Charles~C. Kemp, and
  James Hays. 2020.
\newblock \href {https://arxiv.org/abs/2007.09545} {{ContactPose}: A dataset of
  grasps with object contact and hand pose}.
\newblock In \emph{ECCV}.

\bibitem[{Cao et~al.(2021)Cao, Radosavovic, Kanazawa, and Malik}]{cao2021mow}
Zhe Cao, Ilija Radosavovic, Angjoo Kanazawa, and Jitendra Malik. 2021.
\newblock \href {https://arxiv.org/abs/2012.09856} {Reconstructing
  {Hand-Object} interactions in the wild}.
\newblock In \emph{ICCV}.

\bibitem[{Chao et~al.(2021)Chao, Yang, Xiang, Molchanov, Handa, Tremblay,
  Narang, Van~Wyk, Iqbal, Birchfield, Kautz, and Fox}]{chao2021dexycb}
Yu-Wei Chao, Wei Yang, Yu~Xiang, Pavlo Molchanov, Ankur Handa, Jonathan
  Tremblay, Yashraj~S. Narang, Karl Van~Wyk, Umar Iqbal, Stan Birchfield, Jan
  Kautz, and Dieter Fox. 2021.
\newblock \href {https://arxiv.org/abs/2104.04631} {{DexYCB}: A benchmark for
  capturing hand grasping of objects}.
\newblock In \emph{CVPR}.

\bibitem[{Chen et~al.(2026)Chen, Chen, Duan, Hu, Huang, Iqbal, Li, Lim, Liu,
  Pang, Qiu, Saito, Su, Wang, and Xie}]{egohand2026}
Chao-Yeh Chen, Tiffany Chen, Lin Duan, Tianyi Hu, Yu-Hsiang Huang, Umar Iqbal,
  Jiefeng Li, Edy Lim, Yanchen Liu, Yihan Pang, Hang Qiu, Jun Saito, Shao Su,
  Qingsi Wang, and Xiufeng Xie. 2026.
\newblock {EgoHand}: Monocular {3D} hand reconstruction from egocentric video.
\newblock \emph{arXiv preprint arXiv:2610.30293}.
\newblock NVIDIA; authors listed alphabetically.

\bibitem[{Cheng et~al.(2023)Cheng, Shan, Hassen, Higgins, and
  Fouhey}]{cheng2023hands23}
Tianyi Cheng, Dandan Shan, Ayda Hassen, Richard Higgins, and David Fouhey.
  2023.
\newblock Towards a richer 2d understanding of hands at scale.
\newblock In \emph{NeurIPS}.

\bibitem[{Cho et~al.(2024)Cho, Lee, Yi, Kim, Woo, Kim, Ha, Lee, Ryu, Woo, and
  Kim}]{cho2024hograspnet}
Woojin Cho, Jihyun Lee, Minjae Yi, Minje Kim, Taeyun Woo, Donghwan Kim, Taewook
  Ha, Hyokeun Lee, Je-Hwan Ryu, Woontack Woo, and Tae-Kyun Kim. 2024.
\newblock \href {https://arxiv.org/abs/2409.04033} {Dense {Hand-Object(HO})
  {GraspNet} with full grasping taxonomy and dynamics}.
\newblock In \emph{ECCV}.

\bibitem[{Cruz and Chan(2019)}]{cruz2019egodaily}
Sergio Cruz and Antoni Chan. 2019.
\newblock \href {https://doi.org/10.1016/j.imavis.2019.06.002} {Is that my
  hand? an egocentric dataset for hand disambiguation}.
\newblock \emph{Image and Vision Computing}, 89:131--143.

\bibitem[{Cui et~al.(2024)Cui, Sunar, and Su}]{cui2024egoexohandsdib}
Cui Cui, Mohd~Shahrizal Sunar, and Goh~Eg Su. 2024.
\newblock \href {https://doi.org/10.1016/j.dib.2024.111003} {A dataset of
  egocentric and exocentric view hands in interactive senses}.
\newblock \emph{Data in Brief}, 57:111003.

\bibitem[{Darjana et~al.(2025)Darjana, Fujii, Saito, and
  Kajita}]{darjana2025egosurgeryhts}
Nathan Darjana, Ryo Fujii, Hideo Saito, and Hiroki Kajita. 2025.
\newblock {EgoSurgery-HTS}: A dataset for egocentric {Hand-Tool} segmentation
  in open surgery videos.
\newblock \emph{arXiv preprint arXiv:2503.18755}.

\bibitem[{Darkhalil et~al.(2026)Darkhalil, Damen, and Fouhey}]{hoidetr2026}
Ahmad Darkhalil, Dima Damen, and David Fouhey. 2026.
\newblock Improving and evaluating {Hand-Object} interaction detection.
\newblock \emph{arXiv preprint arXiv:2606.17384}.
\newblock Introduces the HD-EPIC-HOI benchmark.

\bibitem[{Darkhalil et~al.(2022)Darkhalil, Shan, Zhu, Ma, Kar, Higgins, Fidler,
  Fouhey, and Damen}]{darkhalil2022visor}
Ahmad Darkhalil, Dandan Shan, Bin Zhu, Jian Ma, Amlan Kar, Richard Higgins,
  Sanja Fidler, David Fouhey, and Dima Damen. 2022.
\newblock {EPIC-KITCHENS VISOR} benchmark: Video segmentations and object
  relations.
\newblock In \emph{NeurIPS Datasets and Benchmarks}.

\bibitem[{Das et~al.(2015)Das, Ohn-Bar, and Trivedi}]{das2015viva}
Nikhil Das, Eshed Ohn-Bar, and Mohan~M. Trivedi. 2015.
\newblock \href {https://doi.org/10.1109/itsc.2015.473} {On performance
  evaluation of driver hand detection algorithms: Challenges, dataset, and
  metrics}.
\newblock In \emph{ITSC}.

\bibitem[{Deng et~al.(2025)Deng, Wang, and Chau}]{deng2025egohoibench}
Kunyuan Deng, Yi~Wang, and Lap-Pui Chau. 2025.
\newblock Egocentric {Human-Object} interaction detection: A new benchmark and
  method.
\newblock \emph{arXiv preprint arXiv:2506.14189}.

\bibitem[{Ding et~al.(2025)Ding, Zhu, Wen, Liu, and Lu}]{ding2025thermohands}
Fangqiang Ding, Yunzhou Zhu, Xiangyu Wen, Gaowen Liu, and Chris~Xiaoxuan Lu.
  2025.
\newblock \href {https://arxiv.org/abs/2403.09871} {{ThermoHands}: A benchmark
  for {3D} hand pose estimation from egocentric thermal images}.
\newblock In \emph{ACM SenSys}.

\bibitem[{{Dyna Robotics}(2026)}]{dyna2026dyna2}
{Dyna Robotics}. 2026.
\newblock \href {https://dyna.co/dyna-2} {{Dyna-2}: A 1-million-hour scaling
  law for world-action models}.

\bibitem[{Fan et~al.(2023)Fan, Taheri, Tzionas, Kocabas, Kaufmann, Black, and
  Hilliges}]{fan2023arctic}
Zicong Fan, Omid Taheri, Dimitrios Tzionas, Muhammed Kocabas, Manuel Kaufmann,
  Michael~J. Black, and Otmar Hilliges. 2023.
\newblock {ARCTIC}: A dataset for dexterous bimanual hand-object manipulation.
\newblock In \emph{CVPR}.

\bibitem[{Fan et~al.(2024)}]{hands23report}
Zicong Fan and 1 others. 2024.
\newblock \href {https://arxiv.org/abs/2403.16428} {Benchmarks and challenges
  in pose estimation for egocentric hand interactions with objects}.
\newblock In \emph{ECCV}.
\newblock HANDS 2023 challenge report.

\bibitem[{Fang et~al.(2023)Fang, Li, Tang, Xu, Zhu, Xiu, Li, and
  Lu}]{fang2023alphapose}
Hao-Shu Fang, Jiefeng Li, Hongyang Tang, Chao Xu, Haoyi Zhu, Yuliang Xiu,
  Yong-Lu Li, and Cewu Lu. 2023.
\newblock \href {https://doi.org/10.1109/tpami.2022.3222784} {{AlphaPose}:
  {Whole-Body} regional {Multi-Person} pose estimation and tracking in
  {Real-Time}}.
\newblock \emph{IEEE Transactions on Pattern Analysis and Machine
  Intelligence}, 45:7157--7173.

\bibitem[{Fathi et~al.(2011)Fathi, Ren, and Rehg}]{fathi2011gtea}
Alireza Fathi, Xiaofeng Ren, and James~M. Rehg. 2011.
\newblock \href {https://doi.org/10.1109/cvpr.2011.5995444} {Learning to
  recognize objects in egocentric activities}.
\newblock In \emph{CVPR}.

\bibitem[{Fu et~al.(2025)Fu, Zhang, Jiang, Fu, Funk, Ritchie, and
  Sridhar}]{fu2025gigahands}
Rao Fu, Dingxi Zhang, Alex Jiang, Wanjia Fu, Austin Funk, Daniel Ritchie, and
  Srinath Sridhar. 2025.
\newblock \href {https://arxiv.org/abs/2412.04244} {{GigaHands}: A massive
  annotated dataset of bimanual hand activities}.
\newblock In \emph{CVPR}.

\bibitem[{Gao et~al.(2022)Gao, Xiu, Li, Yang, Wang, Zhang, Zhang, Lu, and
  Tan}]{gao2022dart}
Daiheng Gao, Yuliang Xiu, Kailin Li, Lixin Yang, Feng Wang, Peng Zhang, Bang
  Zhang, Cewu Lu, and Ping Tan. 2022.
\newblock \href {https://arxiv.org/abs/2210.07650} {{DART}: Articulated hand
  model with diverse accessories and rich textures}.
\newblock In \emph{NeurIPS Datasets and Benchmarks}.

\bibitem[{Gao et~al.(2026)Gao, Liang, Zheng, Malik, Ye, Yu, Tseng, Dong, Mo,
  Lin et~al.}]{gao2026dreamdojo}
Shenyuan Gao, William Liang, Kaiyuan Zheng, Ayaan Malik, Seonghyeon Ye, Sihyun
  Yu, Wei-Cheng Tseng, Yuzhu Dong, Kaichun Mo, Chen-Hsuan Lin, and 1 others.
  2026.
\newblock {Dreamdojo}: A generalist robot world model from large-scale human
  videos.
\newblock \emph{arXiv preprint arXiv:2602.06949}.

\bibitem[{Garcia-Hernando et~al.(2018)Garcia-Hernando, Yuan, Baek, and
  Kim}]{garciahernando2018fpha}
Guillermo Garcia-Hernando, Shanxin Yuan, Seungryul Baek, and Tae-Kyun Kim.
  2018.
\newblock \href {https://arxiv.org/abs/1704.02463} {{First-Person} hand action
  benchmark with {RGB-D} videos and {3D} hand pose annotations}.
\newblock In \emph{CVPR}.

\bibitem[{{GenRobot}(2026{\natexlab{a}})}]{genrobot2026humanego}
{GenRobot}. 2026{\natexlab{a}}.
\newblock {Gen-HumanEgo}.
\newblock \url{https://huggingface.co/datasets/genrobot2025/Gen-HumanEgo}.
\newblock Hugging Face dataset card; accessed 16 Nov 2026.

\bibitem[{{GenRobot}(2026{\natexlab{b}})}]{genrobot2026humanwholebody}
{GenRobot}. 2026{\natexlab{b}}.
\newblock {Gen-HumanWholeBody}.
\newblock
  \url{https://huggingface.co/datasets/genrobot2025/Gen-HumanWholeBody}.
\newblock Hugging Face dataset card; accessed 14 Nov 2026.

\bibitem[{Grauman et~al.(2022)}]{grauman2022ego4d}
Kristen Grauman and 1 others. 2022.
\newblock \href {https://arxiv.org/abs/2110.07058} {{Ego4D}: Around the world
  in {3,000} hours of egocentric video}.
\newblock In \emph{CVPR}.

\bibitem[{Grauman et~al.(2024)}]{grauman2024egoexo4d}
Kristen Grauman and 1 others. 2024.
\newblock {Ego-Exo4D}: Understanding skilled human activity from first- and
  third-person perspectives.
\newblock In \emph{CVPR}.

\bibitem[{Hampali et~al.(2020)Hampali, Rad, Oberweger, and
  Lepetit}]{hampali2020ho3d}
Shreyas Hampali, Mahdi Rad, Markus Oberweger, and Vincent Lepetit. 2020.
\newblock \href {https://arxiv.org/abs/1907.01481} {{HOnnotate}: A method for
  {3D} annotation of hand and object poses}.
\newblock In \emph{CVPR}.

\bibitem[{Han et~al.(2022)Han, Wu, Zhang, Liu et~al.}]{han2022umetrack}
Shangchen Han, Po-chen Wu, Yubo Zhang, Beibei Liu, and 1 others. 2022.
\newblock {UmeTrack}: Unified multi-view end-to-end hand tracking for vr.
\newblock \emph{SIGGRAPH Asia}.
\newblock ArXiv:2211.00099.

\bibitem[{Hara et~al.(2026)Hara, Ikeda, Hatano, and
  Isogawa}]{hara2026eventegohandspp}
Ryosei Hara, Wataru Ikeda, Masashi Hatano, and Mariko Isogawa. 2026.
\newblock \href {https://arxiv.org/abs/2609.17189} {{EventEgoHands++}:
  Event-based egocentric {3D} hand mesh reconstruction with real dataset}.
\newblock \emph{IEEE Access}, 14:148943--148960.

\bibitem[{Hasson et~al.(2019)Hasson, Varol, Tzionas, Kalevatykh, Black, Laptev,
  and Schmid}]{hasson2019obman}
Yana Hasson, Gül Varol, Dimitrios Tzionas, Igor Kalevatykh, Michael~J. Black,
  Ivan Laptev, and Cordelia Schmid. 2019.
\newblock \href {https://arxiv.org/abs/1904.05767} {Learning joint
  reconstruction of hands and manipulated objects}.
\newblock In \emph{CVPR}.

\bibitem[{Hoque et~al.(2026)Hoque, Huang, Yoon, Sivapurapu, and
  Zhang}]{egodex2025}
Ryan Hoque, Peide Huang, David~J. Yoon, Mouli Sivapurapu, and Jian Zhang. 2026.
\newblock \href {https://arxiv.org/abs/2505.11709} {{EgoDex}: Learning
  dexterous manipulation from {Large-Scale} egocentric video}.
\newblock In \emph{ICLR}.

\bibitem[{Jian et~al.(2023)Jian, Liu, Li, Hu, and Liu}]{jian2023affordpose}
Juntao Jian, Xiuping Liu, Manyi Li, Ruizhen Hu, and Jian Liu. 2023.
\newblock \href {https://arxiv.org/abs/2309.08942} {{AffordPose}: A large-scale
  dataset of {Hand-Object} interactions with affordance-driven hand pose}.
\newblock In \emph{ICCV}.

\bibitem[{Jiang et~al.(2024)Jiang, Xie, and Li}]{jiang2024rtmw}
Tao Jiang, Xinchen Xie, and Yining Li. 2024.
\newblock \href {https://arxiv.org/abs/2407.08634} {{RTMW}: Real-time
  multi-person {2D} and {3D} whole-body pose estimation}.
\newblock \emph{Preprint}, arXiv:2407.08634.

\bibitem[{Jin et~al.(2020)Jin, Xu, Xu, Wang, Liu, Qian, Ouyang, and
  Luo}]{jin2020cocowholebody}
Sheng Jin, Lumin Xu, Jin Xu, Can Wang, Wentao Liu, Chen Qian, Wanli Ouyang, and
  Ping Luo. 2020.
\newblock \href {https://arxiv.org/abs/2007.11858} {{Whole-Body} human pose
  estimation in the wild}.
\newblock In \emph{ECCV}.

\bibitem[{Kapitanov et~al.(2024)Kapitanov, Kvanchiani, Nagaev, Kraynov, and
  Makhliarchuk}]{kapitanov2024hagrid}
Alexander Kapitanov, Karina Kvanchiani, Alexander Nagaev, Roman Kraynov, and
  Andrei Makhliarchuk. 2024.
\newblock \href {https://arxiv.org/abs/2206.08219} {{HaGRID} - {HAnd} gesture
  recognition image dataset}.
\newblock In \emph{WACV}.

\bibitem[{Kareer et~al.(2025)Kareer, Patel, Punamiya, Mathur, Cheng, Wang,
  Hoffman, and Xu}]{kareer2025egomimic}
Simar Kareer, Dhruv Patel, Ryan Punamiya, Pranay Mathur, Shuo Cheng, Chen Wang,
  Judy Hoffman, and Danfei Xu. 2025.
\newblock \href {https://arxiv.org/abs/2410.24221} {{EgoMimic}: Scaling
  imitation learning via egocentric video}.
\newblock In \emph{ICRA}.

\bibitem[{Khan and Borji(2018)}]{khan2018handsegwild}
Aisha~Urooj Khan and Ali Borji. 2018.
\newblock \href {https://arxiv.org/abs/1803.03317} {Analysis of hand
  segmentation in the wild}.
\newblock In \emph{CVPR}.

\bibitem[{Kim et~al.(2026)Kim, Roh, Yoon, Lee, Park, Hwang, Kim, and
  Lee}]{kim2026bimanualhoi}
Jonghyun Kim, Junho Roh, Yubin Yoon, Hyotae Lee, Jongkuk Park, Taehwan Hwang,
  Jaechul Kim, and Jungho Lee. 2026.
\newblock \href {https://arxiv.org/abs/2609.12155} {{Single-Query}
  {Person-Centric} bimanual {Hand-Object} interaction detection}.
\newblock In \emph{ECCV}.

\bibitem[{Kong et~al.(2025)}]{kong2025ariagen2pilot}
Chen Kong and 1 others. 2025.
\newblock Aria gen {2} pilot dataset.
\newblock \emph{arXiv preprint arXiv:2510.16134}.

\bibitem[{Kota and Sandamirskaya(2026)}]{kota2026eventegohands}
Bharghav Kota and Yulia Sandamirskaya. 2026.
\newblock A multimodal {RGB} and events dataset for hand detection in
  {First-Person} view.
\newblock \emph{arXiv preprint arXiv:2606.10790}.

\bibitem[{Kulon et~al.(2020)Kulon, Güler, Kokkinos, Bronstein, and
  Zafeiriou}]{kulon2020youtube3dhands}
Dominik Kulon, Riza~Alp Güler, Iasonas Kokkinos, Michael Bronstein, and
  Stefanos Zafeiriou. 2020.
\newblock \href {https://arxiv.org/abs/2004.01946} {{Weakly-Supervised}
  {Mesh-Convolutional} hand reconstruction in the wild}.
\newblock In \emph{CVPR}.

\bibitem[{Kwon et~al.(2021)Kwon, Tekin, Stuhmer, Bogo, and
  Pollefeys}]{kwon2021h2o}
Taein Kwon, Bugra Tekin, Jan Stuhmer, Federica Bogo, and Marc Pollefeys. 2021.
\newblock \href {https://arxiv.org/abs/2104.11181} {{H2O}: Two hands
  manipulating objects for first person interaction recognition}.
\newblock In \emph{ICCV}.

\bibitem[{Lee et~al.(2025)Lee, Namdev, Jang, Kukreja, Shankar, Rosh, Prasad,
  Choi, and Kim}]{lee2025egoblur}
Chae~Eun Lee, Anmol Namdev, Haeri Jang, Prateek Kukreja, Meghana Shankar, Green
  Rosh, Pawan Prasad, Sung Soo~Sean Choi, and Kihwan Kim. 2025.
\newblock \href {https://doi.org/10.1109/ismar67309.2025.00106} {{EgoBlur}:
  Blurry egocentric {XR} dataset for robust fast hand pose estimation}.
\newblock In \emph{ISMAR}.

\bibitem[{Li et~al.(2023)Li, Tian, Zhang, Wang, Zhang, Liu, and
  Chen}]{li2023renderih}
Lijun Li, Linrui Tian, Xindi Zhang, Qi~Wang, Bang Zhang, Mengyuan Liu, and Chen
  Chen. 2023.
\newblock \href {https://arxiv.org/abs/2309.09301} {{RenderIH}: A large-scale
  synthetic dataset for {3D} interacting hand pose estimation}.
\newblock In \emph{ICCV}.

\bibitem[{Li et~al.(2026{\natexlab{a}})}]{li2026egolive}
Yihang Li and 1 others. 2026{\natexlab{a}}.
\newblock {EgoLive}: A {Large-Scale} egocentric dataset from {Real-World} human
  tasks.
\newblock \emph{arXiv preprint arXiv:2604.23570}.

\bibitem[{Li et~al.(2022)Li, Cao, Liang, Liang, Chen, Zhao, and
  Feng}]{li2022egopat3d}
Yiming Li, Ziang Cao, Andrew Liang, Benjamin Liang, Luoyao Chen, Hang Zhao, and
  Chen Feng. 2022.
\newblock \href {https://arxiv.org/abs/2203.13116} {Egocentric prediction of
  action target in {3D}}.
\newblock In \emph{CVPR}.

\bibitem[{Li et~al.(2018)Li, Liu, and Rehg}]{li2018egtea}
Yin Li, Miao Liu, and James~M. Rehg. 2018.
\newblock \href {https://doi.org/10.1007/978-3-030-01228-1_38} {In the eye of
  beholder: Joint learning of gaze and actions in first person video}.
\newblock In \emph{ECCV}.

\bibitem[{Li et~al.(2026{\natexlab{b}})}]{li2026openaoe}
Zishuo Li and 1 others. 2026{\natexlab{b}}.
\newblock {Open-AoE}: An open egocentric manipulation dataset and toolchain for
  embodied learning.
\newblock \emph{arXiv preprint arXiv:2607.14183}.

\bibitem[{{Lightwheel}(2026)}]{lightwheel2026egosuite}
{Lightwheel}. 2026.
\newblock {EgoSuite}: {EgoStandard}, {EgoPro} and {EgoDemo} egocentric
  datasets.
\newblock \url{https://huggingface.co/blog/LightwheelAI/egosuite-open100k}.
\newblock Hugging Face blog and dataset cards; accessed 16 Nov 2026.

\bibitem[{Lin et~al.(2020)Lin, Price, and Martinez}]{lin2020ego2hands}
Fanqing Lin, Brian Price, and Tony Martinez. 2020.
\newblock {Ego2Hands}: A dataset for egocentric two-hand segmentation and
  detection.
\newblock \emph{arXiv preprint arXiv:2011.07252}.

\bibitem[{Liu et~al.(2026{\natexlab{a}})Liu, Zhao, Liang, Pang, Xu, Mu, Qiu,
  Zhang, Wang, Cao et~al.}]{ropedia2026w0}
Tianqi Liu, Hanfei Zhao, Qifeng Liang, Hui~En Pang, Jiarui Xu, Sayang Mu,
  Penghao Qiu, YingSheng Zhang, Jun Wang, Ziang Cao, and 1 others.
  2026{\natexlab{a}}.
\newblock {Ropedia W0}: Scaling loco-manipulation world models across
  embodiments with human experience.
\newblock \emph{arXiv preprint arXiv:2610.26855}.

\bibitem[{Liu et~al.(2025)Liu, Adeniji, Zhan, Haldar, Bhirangi, Abbeel, and
  Pinto}]{liu2025egozero}
Vincent Liu, Ademi Adeniji, Haotian Zhan, Siddhant Haldar, Raunaq Bhirangi,
  Pieter Abbeel, and Lerrel Pinto. 2025.
\newblock {EgoZero}: Robot learning from smart glasses.
\newblock \emph{arXiv preprint arXiv:2505.20290}.

\bibitem[{Liu et~al.(2026{\natexlab{b}})Liu, Wang, Li, Zhao, Cai, Jin, Liu,
  Liu, Huang, Pan, and Li}]{liu2026aceegohand}
Yufei Liu, Xixi Wang, Hao Li, Ganlong Zhao, Kaitong Cai, Chengkai Jin, Chunxiao
  Liu, Jianbo Liu, Siyuan Huang, Xingang Pan, and Hongsheng Li.
  2026{\natexlab{b}}.
\newblock \href {https://arxiv.org/abs/2608.20308} {{ACE-Ego-Hand}: Repurposing
  video diffusion models for occlusion-robust egocentric {3D} hand motion
  recovery}.
\newblock \emph{Preprint}, arXiv:2608.20308.

\bibitem[{Liu et~al.(2024)Liu, Yang, Si, Liu, Li, Zhang, Liu, and
  Yi}]{liu2024taco}
Yun Liu, Haolin Yang, Xu~Si, Ling Liu, Zipeng Li, Yuxiang Zhang, Yebin Liu, and
  Li~Yi. 2024.
\newblock \href {https://arxiv.org/abs/2401.08399} {{TACO}: Benchmarking
  generalizable bimanual {Tool-ACtion-Object} understanding}.
\newblock In \emph{CVPR}.

\bibitem[{Liu et~al.(2022)Liu, Liu, Jiang, Lyu, Wan, Shen, Liang, Fu, Wang, and
  Yi}]{liu2022hoi4d}
Yunze Liu, Yun Liu, Che Jiang, Kangbo Lyu, Weikang Wan, Hao Shen, Boqiang
  Liang, Zhoujie Fu, He~Wang, and Li~Yi. 2022.
\newblock \href {https://arxiv.org/abs/2203.01577} {{HOI4D}: A {4D} egocentric
  dataset for {Category-Level} {Human-Object} interaction}.
\newblock In \emph{CVPR}.

\bibitem[{{Macrodata}(2026)}]{macrohands2026}
{Macrodata}. 2026.
\newblock Macrohands: 3d hands and camera pose from egocentric video.
\newblock
  \url{https://macrodata.co/blog/macrohands-3d-hands-and-camera-pose-from-egocentric-video}.
\newblock Blog post, 10 Nov 2026; accessed 16 Nov 2026.

\bibitem[{Mittal et~al.(2011)Mittal, Zisserman, and
  Torr}]{mittal2011oxfordhand}
Arpit Mittal, Andrew Zisserman, and Philip Torr. 2011.
\newblock \href {https://doi.org/10.5244/c.25.75} {Hand detection using
  multiple proposals}.
\newblock In \emph{BMVC}.

\bibitem[{Moon et~al.(2023)Moon, Saito, Xu, Joshi, Buffalini, Bellan, Rosen,
  Richardson, Mize, de~Bree, Simon, Peng, Garg, McPhail, and
  Shiratori}]{moon2023reinterhand}
Gyeongsik Moon, Shunsuke Saito, Weipeng Xu, Rohan Joshi, Julia Buffalini,
  Harley Bellan, Nicholas Rosen, Jesse Richardson, Mallorie Mize, Philippe
  de~Bree, Tomas Simon, Bo~Peng, Shubham Garg, Kevyn McPhail, and Takaaki
  Shiratori. 2023.
\newblock \href {https://arxiv.org/abs/2310.17768} {A dataset of relighted {3D}
  interacting hands}.
\newblock In \emph{NeurIPS Datasets and Benchmarks}.

\bibitem[{Moon et~al.(2020)Moon, Yu, Wen, Shiratori, and
  Lee}]{moon2020interhand}
Gyeongsik Moon, Shoou-I Yu, He~Wen, Takaaki Shiratori, and Kyoung~Mu Lee. 2020.
\newblock {InterHand2.6M}: A dataset and baseline for 3d interacting hand pose
  estimation from a single rgb image.
\newblock In \emph{ECCV}.

\bibitem[{Mueller et~al.(2018)Mueller, Bernard, Sotnychenko, Mehta, Sridhar,
  Casas, and Theobalt}]{mueller2018ganerated}
Franziska Mueller, Florian Bernard, Oleksandr Sotnychenko, Dushyant Mehta,
  Srinath Sridhar, Dan Casas, and Christian Theobalt. 2018.
\newblock \href {https://arxiv.org/abs/1712.01057} {{GANerated} hands for
  real-time {3D} hand tracking from monocular {RGB}}.
\newblock In \emph{CVPR}.

\bibitem[{Mueller et~al.(2017)Mueller, Mehta, Sotnychenko, Sridhar, Casas, and
  Theobalt}]{mueller2017egodexter}
Franziska Mueller, Dushyant Mehta, Oleksandr Sotnychenko, Srinath Sridhar, Dan
  Casas, and Christian Theobalt. 2017.
\newblock \href {https://arxiv.org/abs/1704.02201} {Real-time hand tracking
  under occlusion from an egocentric {RGB-D} sensor}.
\newblock In \emph{ICCV}.

\bibitem[{Narasimhaswamy et~al.(2020)Narasimhaswamy, Nguyen, and
  Hoai}]{narasimhaswamy2020contacthands}
Supreeth Narasimhaswamy, Trung Nguyen, and Minh Hoai. 2020.
\newblock \href {https://arxiv.org/abs/2010.09676} {Detecting hands and
  recognizing physical contact in the wild}.
\newblock In \emph{NeurIPS}.

\bibitem[{Narasimhaswamy et~al.(2019)Narasimhaswamy, Wei, Wang, Zhang, and
  Hoai}]{narasimhaswamy2019tvhand}
Supreeth Narasimhaswamy, Zhengwei Wei, Yang Wang, Justin Zhang, and Minh Hoai.
  2019.
\newblock \href {https://arxiv.org/abs/1904.04882} {Contextual attention for
  hand detection in the wild}.
\newblock In \emph{ICCV}.

\bibitem[{{Noitom Robotics}(2026)}]{noitom2026hiphihand}
{Noitom Robotics}. 2026.
\newblock {HiPHI-Hand}.
\newblock \url{https://huggingface.co/datasets/noitomrobotics/HiPHI-Hand}.
\newblock Hugging Face dataset card; accessed 14 Nov 2026. The body-motion
  parent set is described in arXiv:2608.16222.

\bibitem[{{NVIDIA}(2026)}]{nvidia2026human1m}
{NVIDIA}. 2026.
\newblock {PhysicalAI-Human-1M-100K}.
\newblock
  \url{https://huggingface.co/datasets/nvidia/PhysicalAI-Human-1M-100K}.
\newblock Hugging Face dataset card; accessed 14 Nov 2026.

\bibitem[{{NVIDIA et al.}(2026)}]{nvidia2026gr00t2}
{NVIDIA et al.} 2026.
\newblock \href
  {https://research.nvidia.com/labs/gear/gr00t-2/assets/gr00t2_whitepaper.pdf}
  {{GR00T 2}: Scaling robot foundation models for generalization, dexterity,
  and adaptation}.
\newblock Whitepaper, NVIDIA.

\bibitem[{Oh et~al.(2023)Oh, Park, Kim, Moon, and Lee}]{oh2023blurhand}
Yeonguk Oh, JoonKyu Park, Jaeha Kim, Gyeongsik Moon, and Kyoung~Mu Lee. 2023.
\newblock Recovering 3d hand mesh sequence from a single blurry image: A new
  dataset and temporal unfolding.
\newblock In \emph{CVPR}.

\bibitem[{Ohkawa et~al.(2023)Ohkawa, He, Sener, Hodan, Tran, and
  Keskin}]{ohkawa2023assemblyhands}
Takehiko Ohkawa, Kun He, Fadime Sener, Tomas Hodan, Luan Tran, and Cem Keskin.
  2023.
\newblock \href {https://arxiv.org/abs/2304.12301} {{AssemblyHands}: Towards
  egocentric activity understanding via {3D} hand pose estimation}.
\newblock In \emph{CVPR}.

\bibitem[{Pal et~al.(2026)Pal, Kugener, Volpi, Schwartz, Idarraga, Rajpurkar,
  and Brat}]{pal2026egosurghands}
Ankit Pal, Guillaume Kugener, Sofia Volpi, Joshua Schwartz, Alex Idarraga,
  Pranav Rajpurkar, and Gabriel~A. Brat. 2026.
\newblock {EgoSurgHands}: An egocentric {3D} hand pose dataset \& benchmark for
  open-surgery training.
\newblock In \emph{NeurIPS Evaluations and Datasets Track}.
\newblock Citation as given in the project repository,
  \url{https://github.com/monk1337/egoSurgHands}.

\bibitem[{Pan et~al.(2023)Pan, Charron, Yang, Peters, Whelan, Kong, Parkhi,
  Newcombe, and Ren}]{pan2023adt}
Xiaqing Pan, Nicholas Charron, Yongqian Yang, Scott Peters, Thomas Whelan, Chen
  Kong, Omkar Parkhi, Richard Newcombe, and Carl~Yuheng Ren. 2023.
\newblock \href {https://arxiv.org/abs/2306.06362} {Aria digital twin: A new
  benchmark dataset for egocentric {3D} machine perception}.
\newblock In \emph{ICCV}.

\bibitem[{Pavlakos et~al.(2024)Pavlakos, Shan, Radosavovic, Kanazawa, Fouhey,
  and Malik}]{pavlakos2024hamer}
Georgios Pavlakos, Dandan Shan, Ilija Radosavovic, Angjoo Kanazawa, David
  Fouhey, and Jitendra Malik. 2024.
\newblock \href {https://arxiv.org/abs/2312.05251} {Reconstructing hands in
  {3D} with transformers}.
\newblock In \emph{CVPR}.
\newblock Introduces HInt.

\bibitem[{{Perceptron}(2026)}]{perceptron2026}
{Perceptron}. 2026.
\newblock Introducing perceptron egocentric 1.0.
\newblock
  \url{https://www.perceptron.inc/blog/introducing-perceptron-egocentric-1-0}.
\newblock Blog post, 4 Nov 2026; accessed 16 Nov 2026.

\bibitem[{Potamias et~al.(2025)Potamias, Zhang, Deng, and
  Zafeiriou}]{potamias2024wilor}
Rolandos~Alexandros Potamias, Jinglei Zhang, Jiankang Deng, and Stefanos
  Zafeiriou. 2025.
\newblock \href {https://arxiv.org/abs/2409.12259} {{WiLoR}: End-to-end {3D}
  hand localization and reconstruction in-the-wild}.
\newblock In \emph{CVPR}.

\bibitem[{Prakash et~al.(2024)Prakash, Tu, Chang, and
  Gupta}]{prakash2024epichandkps}
Aditya Prakash, Ruisen Tu, Matthew Chang, and Saurabh Gupta. 2024.
\newblock \href {https://arxiv.org/abs/2312.06583} {{3D} hand pose estimation
  in everyday egocentric images}.
\newblock In \emph{ECCV}.

\bibitem[{Punamiya et~al.(2026)}]{punamiya2026egoverse}
Ryan Punamiya and 1 others. 2026.
\newblock {EgoVerse}: An egocentric human dataset for robot learning from
  around the world.
\newblock \emph{arXiv preprint arXiv:2604.07607}.

\bibitem[{Ragusa et~al.(2023)Ragusa, Furnari, and
  Farinella}]{ragusa2023meccano}
Francesco Ragusa, Antonino Furnari, and Giovanni~Maria Farinella. 2023.
\newblock \href {https://doi.org/10.1016/j.cviu.2023.103764} {{MECCANO}: A
  multimodal egocentric dataset for humans behavior understanding in the
  industrial-like domain}.
\newblock \emph{Computer Vision and Image Understanding}, 235:103764.

\bibitem[{Ragusa et~al.(2021)Ragusa, Furnari, Livatino, and
  Farinella}]{ragusa2021meccano}
Francesco Ragusa, Antonino Furnari, Salvatore Livatino, and Giovanni~Maria
  Farinella. 2021.
\newblock The {MECCANO} dataset: Understanding human-object interactions from
  egocentric videos in an industrial-like domain.
\newblock In \emph{WACV}.

\bibitem[{Ragusa et~al.(2024)Ragusa, Leonardi, Mazzamuto, Bonanno, Scavo,
  Furnari, and Farinella}]{ragusa2024enigma51}
Francesco Ragusa, Rosario Leonardi, Michele Mazzamuto, Claudia Bonanno, Rosario
  Scavo, Antonino Furnari, and Giovanni~Maria Farinella. 2024.
\newblock {ENIGMA-51}: Towards a fine-grained understanding of human behavior
  in industrial scenarios.
\newblock In \emph{WACV}.

\bibitem[{Rim et~al.(2026)Rim, Harris, Copple, Han, Xie, Shugurov, An, Wen,
  Wong, Hodan, and He}]{rim2026show3d}
Patrick Rim, Kevin Harris, Braden Copple, Shangchen Han, Xu~Xie, Ivan Shugurov,
  Sizhe An, He~Wen, Alex Wong, Tomas Hodan, and Kun He. 2026.
\newblock \href {https://arxiv.org/abs/2603.28760} {{SHOW3D}: Capturing scenes
  of {3D} hands and objects in the wild}.
\newblock In \emph{CVPR}.

\bibitem[{Rim et~al.(2025)Rim, He, Harris, Copple, Han, An, Shugurov, Hodan,
  Wen, and Xie}]{rim2025egoexohands}
Patrick Rim, Kun He, Kevin Harris, Braden Copple, Shangchen Han, Sizhe An, Ivan
  Shugurov, Tomas Hodan, He~Wen, and Xu~Xie. 2025.
\newblock \href {https://arxiv.org/abs/2510.02601} {{Ego-Exo} {3D} hand
  tracking in the wild with a mobile {Multi-Camera} rig}.
\newblock In \emph{ICCV Workshops (HANDS)}.

\bibitem[{{Ropedia}(2026)}]{ropedia2026xperience10m}
{Ropedia}. 2026.
\newblock {Xperience-10M}: A large-scale egocentric multimodal dataset with
  structured {3D/4D} annotations.
\newblock \url{https://huggingface.co/datasets/ropedia-ai/xperience-10m}.
\newblock Hugging Face dataset; title as cited in Xperience 2
  [arXiv:2611.17060].

\bibitem[{Sener et~al.(2022)Sener, Chatterjee, Shelepov, He, Singhania, Wang,
  and Yao}]{sener2022assembly101}
Fadime Sener, Dibyadip Chatterjee, Daniel Shelepov, Kun He, Dipika Singhania,
  Robert Wang, and Angela Yao. 2022.
\newblock \href {https://arxiv.org/abs/2203.14712} {{Assembly101}: A
  {Large-Scale} {Multi-View} video dataset for understanding procedural
  activities}.
\newblock In \emph{CVPR}.

\bibitem[{Shan et~al.(2020)Shan, Geng, Shu, and Fouhey}]{shan2020understanding}
Dandan Shan, Jiaqi Geng, Michelle Shu, and David~F. Fouhey. 2020.
\newblock Understanding human hands in contact at internet scale.
\newblock In \emph{CVPR}.

\bibitem[{Simon et~al.(2017)Simon, Joo, Matthews, and
  Sheikh}]{simon2017handkeypoint}
Tomas Simon, Hanbyul Joo, Iain Matthews, and Yaser Sheikh. 2017.
\newblock \href {https://arxiv.org/abs/1704.07809} {Hand keypoint detection in
  single images using multiview bootstrapping}.
\newblock In \emph{CVPR}.

\bibitem[{Sridhar et~al.(2016)Sridhar, Mueller, Zollhöfer, Casas, Oulasvirta,
  and Theobalt}]{sridhar2016dexterobject}
Srinath Sridhar, Franziska Mueller, Michael Zollhöfer, Dan Casas, Antti
  Oulasvirta, and Christian Theobalt. 2016.
\newblock \href {https://arxiv.org/abs/1610.04889} {Real-time joint tracking of
  a hand manipulating an object from {RGB-D} input}.
\newblock In \emph{ECCV}.

\bibitem[{Sun et~al.(2015)Sun, Wei, Liang, Tang, and Sun}]{sun2015msra}
Xiao Sun, Yichen Wei, Shuang Liang, Xiaoou Tang, and Jian Sun. 2015.
\newblock \href {https://doi.org/10.1109/cvpr.2015.7298683} {Cascaded hand pose
  regression}.
\newblock In \emph{CVPR}.

\bibitem[{Taheri et~al.(2020)Taheri, Ghorbani, Black, and
  Tzionas}]{taheri2020grab}
Omid Taheri, Nima Ghorbani, Michael~J. Black, and Dimitrios Tzionas. 2020.
\newblock \href {https://arxiv.org/abs/2008.11200} {{GRAB}: A dataset of
  {Whole-Body} human grasping of objects}.
\newblock In \emph{ECCV}.

\bibitem[{Tang et~al.(2014)Tang, Chang, Tejani, and Kim}]{tang2014icvl}
Danhang Tang, Hyung~Jin Chang, Alykhan Tejani, and Tae-Kyun Kim. 2014.
\newblock \href {https://doi.org/10.1109/cvpr.2014.490} {Latent regression
  forest: Structured estimation of {3D} articulated hand posture}.
\newblock In \emph{CVPR}.

\bibitem[{Tompson et~al.(2014)Tompson, Stein, Lecun, and
  Perlin}]{tompson2014nyu}
Jonathan Tompson, Murphy Stein, Yann Lecun, and Ken Perlin. 2014.
\newblock \href {https://doi.org/10.1145/2629500} {{Real-Time} continuous pose
  recovery of human hands using convolutional networks}.
\newblock \emph{ACM Transactions on Graphics}, 33.

\bibitem[{Tzionas et~al.(2016)Tzionas, Ballan, Srikantha, Aponte, Pollefeys,
  and Gall}]{tzionas2016hic}
Dimitrios Tzionas, Luca Ballan, Abhilash Srikantha, Pablo Aponte, Marc
  Pollefeys, and Juergen Gall. 2016.
\newblock \href {https://doi.org/10.1007/s11263-016-0895-4} {Capturing hands in
  action using discriminative salient points and physics simulation}.
\newblock \emph{International Journal of Computer Vision}, 118(2):172--193.

\bibitem[{Visée et~al.(2019)Visée, Likitlersuang, and
  Zariffa}]{visee2019scirehab}
Ryan~J. Visée, Jirapat Likitlersuang, and José Zariffa. 2019.
\newblock An effective and efficient method for detecting hands in egocentric
  videos for rehabilitation applications.
\newblock \emph{arXiv preprint arXiv:1908.10406}.

\bibitem[{Wang et~al.(2025{\natexlab{a}})Wang, Zhang, Chao, Wen, Guo, and
  Xiang}]{wang2025hocap}
Jikai Wang, Qifan Zhang, Yu-Wei Chao, Bowen Wen, Xiaohu Guo, and Yu~Xiang.
  2025{\natexlab{a}}.
\newblock \href {https://arxiv.org/abs/2406.06843} {{HO-Cap}: A capture system
  and dataset for {3D} reconstruction and pose tracking of {Hand-Object}
  interaction}.
\newblock In \emph{NeurIPS Datasets and Benchmarks}.

\bibitem[{Wang et~al.(2026{\natexlab{a}})Wang, Shi, Zhai, Yang, and
  Wang}]{wang2026egoevhands}
Luming Wang, Hao Shi, Jiajun Zhai, Kailun Yang, and Kaiwei Wang.
  2026{\natexlab{a}}.
\newblock {EgoEV-HandPose}: Egocentric {3D} hand pose estimation and gesture
  recognition with stereo event cameras.
\newblock \emph{arXiv preprint arXiv:2605.12297}.

\bibitem[{Wang et~al.(2025{\natexlab{b}})Wang, Huang, Zhou, Yin, Bao, Lyu, Liu,
  Zhang, Wu, Fei-Fei, and Li}]{enact2025}
Qineng Wang, Wenlong Huang, Yu~Zhou, Hang Yin, Tianwei Bao, Jianwen Lyu, Weiyu
  Liu, Ruohan Zhang, Jiajun Wu, Li~Fei-Fei, and Manling Li. 2025{\natexlab{b}}.
\newblock {ENACT}: Evaluating embodied cognition with world modeling of
  egocentric interaction.
\newblock \emph{arXiv preprint arXiv:2511.20937}.
\newblock Defines the hand-mixing rate.

\bibitem[{Wang et~al.(2023{\natexlab{a}})Wang, Ktistakis, Zhang, Meboldt, and
  Lohmeyer}]{wang2023povsurgery}
Rui Wang, Sophokles Ktistakis, Siwei Zhang, Mirko Meboldt, and Quentin
  Lohmeyer. 2023{\natexlab{a}}.
\newblock \href {https://arxiv.org/abs/2307.10387} {{POV-Surgery}: A dataset
  for egocentric hand and tool pose estimation during surgical activities}.
\newblock In \emph{MICCAI}.

\bibitem[{Wang et~al.(2023{\natexlab{b}})Wang, Kwon, Rad, Pan
  et~al.}]{wang2023holoassist}
Xin Wang, Taein Kwon, Mahdi Rad, Bowen Pan, and 1 others. 2023{\natexlab{b}}.
\newblock {HoloAssist}: an egocentric human interaction dataset for interactive
  ai assistants in the real world.
\newblock In \emph{ICCV}.

\bibitem[{Wang et~al.(2019)Wang, Peng, and Liu}]{wang2019onehand10k}
Yangang Wang, Cong Peng, and Yebin Liu. 2019.
\newblock \href {https://doi.org/10.1109/tcsvt.2018.2879980} {{Mask-Pose}
  cascaded {CNN} for {2D} hand pose estimation from single color image}.
\newblock \emph{IEEE Transactions on Circuits and Systems for Video
  Technology}, 29:3258--3268.

\bibitem[{Wang et~al.(2026{\natexlab{b}})Wang, Liu, Jin, Chen, Ouyang, Wei,
  Ren, Huang, Shen, Li, and Pan}]{wang2026vidihand2}
Yuxi Wang, Yufei Liu, Chengkai Jin, Qingyue Chen, Wenqi Ouyang, Tianyi Wei,
  Kerui Ren, Siyuan Huang, Zhiqi Shen, Hongsheng Li, and Xingang Pan.
  2026{\natexlab{b}}.
\newblock \href {https://arxiv.org/abs/2611.30597} {{ViDiHand2}: Unifying video
  diffusion priors and hand geometry for {3D} hand motion reconstruction in the
  wild}.
\newblock \emph{Preprint}, arXiv:2611.30597.

\bibitem[{Wen et~al.(2025)Wen, Trepte, Aribido, Kautz, Gallo, and
  Birchfield}]{wen2025foundationstereo}
Bowen Wen, Matthew Trepte, Joseph Aribido, Jan Kautz, Orazio Gallo, and Stan
  Birchfield. 2025.
\newblock {FoundationStereo}: Zero-shot stereo matching.
\newblock In \emph{Proceedings of the IEEE/CVF Conference on Computer Vision
  and Pattern Recognition (CVPR)}.

\bibitem[{Xi et~al.(2026)Xi, Yu, Wang, Duan, Feng, and Zhou}]{xi2026egoemg}
Ziheng Xi, Jiayi Yu, Yitao Wang, Yanbo Duan, Jianjiang Feng, and Jie Zhou.
  2026.
\newblock {EgoEMG}: A multimodal egocentric dataset with bilateral {EMG} and
  vision for hand pose estimation.
\newblock \emph{arXiv preprint arXiv:2605.05712}.

\bibitem[{Xiang et~al.(2019)Xiang, Joo, and Sheikh}]{xiang2019mtc}
Donglai Xiang, Hanbyul Joo, and Yaser Sheikh. 2019.
\newblock \href {https://arxiv.org/abs/1812.01598} {Monocular total capture:
  Posing face, body, and hands in the wild}.
\newblock In \emph{CVPR}.

\bibitem[{Yagi et~al.(2025)Yagi, Ohashi, Huang, Furuta, Adachi, Mitsuyama, and
  Sato}]{yagi2025finebio}
Takuma Yagi, Misaki Ohashi, Yifei Huang, Ryosuke Furuta, Shungo Adachi, Toutai
  Mitsuyama, and Yoichi Sato. 2025.
\newblock \href {https://arxiv.org/abs/2402.00293} {{FineBio}: A {Fine-Grained}
  video dataset of biological experiments with hierarchical annotation}.
\newblock \emph{International Journal of Computer Vision}, 133:7352--7367.

\bibitem[{Yang et~al.(2022)Yang, Li, Zhan, Wu, Xu, Liu, and
  Lu}]{yang2022oakink}
Lixin Yang, Kailin Li, Xinyu Zhan, Fei Wu, Anran Xu, Liu Liu, and Cewu Lu.
  2022.
\newblock \href {https://arxiv.org/abs/2203.15709} {{OakInk}: A large-scale
  knowledge repository for understanding {Hand-Object} interaction}.
\newblock In \emph{CVPR}.

\bibitem[{Ye et~al.(2026)Ye, Fu, Lv, Hou, Cen, Kong, Zheng, Chen, Liu, Cao
  et~al.}]{ye2026data}
Yifan Ye, Yankai Fu, Yaoxu Lv, Bohan Hou, Jun Cen, Lingdong Kong, Duo Zheng,
  Tianxing Chen, Jiaming Liu, Ziang Cao, and 1 others. 2026.
\newblock Data pyramid for embodied manipulation: A survey.
\newblock \emph{arXiv preprint arXiv:2607.24744}.

\bibitem[{Yu et~al.(2025)Yu, Zafeiriou, and Birdal}]{yu2025dynhamr}
Zhengdi Yu, Stefanos Zafeiriou, and Tolga Birdal. 2025.
\newblock \href {https://arxiv.org/abs/2412.12861} {{Dyn-HaMR}: Recovering {4D}
  interacting hand motion from a dynamic camera}.
\newblock In \emph{CVPR}, pages 27716--27726.

\bibitem[{Yuan et~al.(2017{\natexlab{a}})Yuan, Ye, Garcia-Hernando, and
  Kim}]{yuan2017hands2017}
Shanxin Yuan, Qi~Ye, Guillermo Garcia-Hernando, and Tae-Kyun Kim.
  2017{\natexlab{a}}.
\newblock The {2017} hands in the million challenge on {3D} hand pose
  estimation.
\newblock \emph{arXiv preprint arXiv:1707.02237}.

\bibitem[{Yuan et~al.(2017{\natexlab{b}})Yuan, Ye, Stenger, Jain, and
  Kim}]{yuan2017bighand}
Shanxin Yuan, Qi~Ye, Bjorn Stenger, Siddhant Jain, and Tae-Kyun Kim.
  2017{\natexlab{b}}.
\newblock \href {https://arxiv.org/abs/1704.02612} {{BigHand2.2M} benchmark:
  Hand pose dataset and state of the art analysis}.
\newblock In \emph{CVPR}.

\bibitem[{Zhan et~al.(2024)Zhan, Yang, Zhao, Mao, Xu, Lin, Li, and
  Lu}]{zhan2024oakink2}
Xinyu Zhan, Lixin Yang, Yifei Zhao, Kangrui Mao, Hanlin Xu, Zenan Lin, Kailin
  Li, and Cewu Lu. 2024.
\newblock \href {https://arxiv.org/abs/2403.19417} {{OAKINK2}: A dataset of
  bimanual {Hands-Object} manipulation in complex task completion}.
\newblock In \emph{CVPR}.

\bibitem[{Zhang et~al.(2020)Zhang, Bazarevsky, Vakunov, Tkachenka, Sung, Chang,
  and Grundmann}]{zhang2020mediapipe}
Fan Zhang, Valentin Bazarevsky, Andrey Vakunov, Andrei Tkachenka, George Sung,
  Chuo-Ling Chang, and Matthias Grundmann. 2020.
\newblock \href {https://arxiv.org/abs/2006.10214} {{MediaPipe Hands}:
  On-device real-time hand tracking}.
\newblock \emph{Preprint}, arXiv:2006.10214.

\bibitem[{Zhang et~al.(2025)Zhang, Deng, Ma, and Potamias}]{zhang2025hawor}
Jinglei Zhang, Jiankang Deng, Chao Ma, and Rolandos~Alexandros Potamias. 2025.
\newblock \href {https://arxiv.org/abs/2501.02973} {{HaWoR}: {World-Space} hand
  motion reconstruction from egocentric videos}.
\newblock In \emph{CVPR}, pages 1805--1815.

\bibitem[{Zhang et~al.(2022{\natexlab{a}})Zhang, Zhou, Stent, and
  Shi}]{zhang2022egohos}
Lingzhi Zhang, Shenghao Zhou, Simon Stent, and Jianbo Shi. 2022{\natexlab{a}}.
\newblock Fine-grained egocentric hand-object segmentation: Dataset, model, and
  applications.
\newblock In \emph{ECCV}.

\bibitem[{Zhang et~al.(2022{\natexlab{b}})Zhang, Ma, Zhang, Qian, Kwon,
  Pollefeys, Bogo, and Tang}]{zhang2022egobody}
Siwei Zhang, Qianli Ma, Yan Zhang, Zhiyin Qian, Taein Kwon, Marc Pollefeys,
  Federica Bogo, and Siyu Tang. 2022{\natexlab{b}}.
\newblock \href {https://arxiv.org/abs/2112.07642} {{EgoBody}: Human body shape
  and motion of interacting people from {Head-Mounted} devices}.
\newblock In \emph{ECCV}.

\bibitem[{Zhang et~al.(2022{\natexlab{c}})Zhang, Sun, Jiang, Yu, Weng, Yuan,
  Luo, Liu, and Wang}]{zhang2022bytetrack}
Yifu Zhang, Peize Sun, Yi~Jiang, Dongdong Yu, Fucheng Weng, Zehuan Yuan, Ping
  Luo, Wenyu Liu, and Xinggang Wang. 2022{\natexlab{c}}.
\newblock \href {https://arxiv.org/abs/2110.06864} {{ByteTrack}: Multi-object
  tracking by associating every detection box}.
\newblock In \emph{ECCV}.

\bibitem[{Zhao et~al.(2024)Zhao, Lv, Xu, Wei, Wang, Dang, Liu, and
  Chen}]{zhao2024detrs}
Yian Zhao, Wenyu Lv, Shangliang Xu, Jinman Wei, Guanzhong Wang, Qingqing Dang,
  Yi~Liu, and Jie Chen. 2024.
\newblock {DETRs} beat {YOLOs} on real-time object detection.
\newblock In \emph{CVPR}, pages 16965--16974.

\bibitem[{Zhao et~al.(2025)Zhao, Kwon, Streli, Pollefeys, and
  Holz}]{zhao2025egopressure}
Yiming Zhao, Taein Kwon, Paul Streli, Marc Pollefeys, and Christian Holz. 2025.
\newblock \href {https://arxiv.org/abs/2409.02224} {{EgoPressure}: A dataset
  for hand pressure and pose estimation in egocentric vision}.
\newblock In \emph{CVPR}.

\bibitem[{Zheng et~al.(2026)Zheng, Niu, Xie, Wang, Xu, Jiang, Casta{\~n}eda,
  Hu, Tan, Fu et~al.}]{zheng2026egoscale}
Ruijie Zheng, Dantong Niu, Yuqi Xie, Jing Wang, Mengda Xu, Yunfan Jiang,
  Fernando Casta{\~n}eda, Fengyuan Hu, You~Liang Tan, Letian Fu, and 1 others.
  2026.
\newblock {Egoscale}: Scaling dexterous manipulation with diverse egocentric
  human data.
\newblock \emph{arXiv preprint arXiv:2602.16710}.

\bibitem[{Zhu et~al.(2026)Zhu, Cai, Wang, Yang, Liu, Chen, and
  He}]{zhu2026mint}
Zijie Zhu, Weiren Cai, Yizhou Wang, Zhenjie Yang, Yide Liu, Jiahao Chen, and
  Guanqi He. 2026.
\newblock \href {https://arxiv.org/abs/2609.04958} {{MINT}: A unified model for
  world-space camera and hand motion estimation from scalable egocentric
  pipeline supervision}.
\newblock \emph{Preprint}, arXiv:2609.04958.

\bibitem[{Zimmermann et~al.(2021)Zimmermann, Argus, and
  Brox}]{zimmermann2021hanco}
Christian Zimmermann, Max Argus, and Thomas Brox. 2021.
\newblock \href {https://arxiv.org/abs/2106.04324} {Contrastive representation
  learning for hand shape estimation}.
\newblock In \emph{GCPR}.

\bibitem[{Zimmermann and Brox(2017)}]{zimmermann2017rhd}
Christian Zimmermann and Thomas Brox. 2017.
\newblock \href {https://arxiv.org/abs/1705.01389} {Learning to estimate {3D}
  hand pose from single {RGB} images}.
\newblock In \emph{ICCV}.

\bibitem[{Zimmermann et~al.(2019)Zimmermann, Ceylan, Yang, Russell, Argus, and
  Brox}]{zimmermann2019freihand}
Christian Zimmermann, Duygu Ceylan, Jimei Yang, Bryan Russell, Max Argus, and
  Thomas Brox. 2019.
\newblock {FreiHAND}: A dataset for markerless capture of hand pose and shape
  from single rgb images.
\newblock In \emph{ICCV}.

\end{thebibliography}
}

\newpage
\appendix
\startcontents[appendix]
\printcontents[appendix]{l}{1}{%
  \section*{Appendix Contents}%
  \vspace{-0.5em}%
}

\section{Contributors}
\label{app:contributors}
\noindent\textbf{Contributors:} Hui En Pang, Fangzhou Hong, Hanfei Zhao, Xinhao Ji, Tianqi Liu, Kairui Hu, Zhaoxi Chen\\
\textbf{QC and Annotation Team:} Bo Zhou, Rui Qian\\
\textbf{Advisor:} Ziwei Liu

\section{Dataset and Benchmark Review}
\label{app:comparison}
Table~\ref{tab:atlas} catalogues 108 existing hand datasets and benchmarks, grouped by viewpoint, with \benchmark{} included for comparison. The census includes released hand boxes, masks, keypoints, poses, meshes or contact labels with a documented capture or rendering setup. Gesture-class-only, hand-free, object-only and body-only datasets are excluded. The broader catalogue provides context for the egocentric comparisons in Table~\ref{tab:bench_compare}.

Table~\ref{tab:bench_compare} distinguishes released hand annotations from an evaluation protocol that scores them. Detection, ownership, side and empty-frame columns indicate evaluated tasks; visibility and difficult-condition columns describe the available reference labels and subsets. Comparisons use the releases examined in November 2026.

Reference construction also differs. HOT3D and UmeTrack use physical measurements but evaluate pose with supplied boxes or crops~\cite{banerjee2024hot3d,han2022umetrack}. Manual-label quality evidence includes VISOR's mean pairwise mask IoU of 90.3 and HInt's finding that 94.6\,\% of visible keypoints agree within 0.25 palm lengths on 90 doubly annotated images~\cite{darkhalil2022visor,pavlakos2024hamer}. These measurements describe different annotation tasks and are not a common quality ranking.

The checked releases of Xperience-10M, EgoDex, Gen-HumanEgo and EgoStandard provide model- or tracker-generated annotations without a held-out hand test set labelled independently of those annotations~\cite{ropedia2026xperience10m,egodex2025,genrobot2026humanego,lightwheel2026egosuite}. The comparison in Section~\ref{sec:related} is scoped to these releases and the benchmarks in Table~\ref{tab:bench_compare}.

The reference-label audit covers 28 datasets. Its tiers describe label construction and documented quality checks; they do not rank measured annotation accuracy.

{\scriptsize
\setlength{\tabcolsep}{2pt}
\renewcommand{\arraystretch}{1.08}
\begin{longtable}{@{}p{2.1cm}c p{1.5cm} p{2.2cm} p{1.9cm} p{2.6cm} cc p{1.7cm} c@{}}
\caption{\textbf{Full comparison of public hand datasets and benchmarks (108 entries).} Rows are grouped by viewpoint: egocentric = a head- or body-worn camera sees the wearer's hands; mixed = ego is one of several views. Eval = public held-out split or challenge scoring hand labels; LB = leaderboard. Tier (the 28 audited sets: egocentric sets with a formal evaluation, plus EgoDexter, EGTEA Gaze+, HoloAssist, EgoSurgHands and the mixed-view HInt): A physical GT with a test protocol, B manual labels with documented QA, C manual/fitted labels without QA numbers or tracker labels with a validation pass, D tracker/model pseudo-labels with no independent check. $^\ast$ Not yet verified against a primary source. $^\dagger$ Tier claimed under the same audit rules; label quality is reported in Section~\ref{sec:quality}. Each row cites the paper that introduced the labels; vendor corpora without a paper cite their dataset card.}\label{tab:atlas}\\
\toprule
\rowcolor{oursbg}\textbf{Dataset} & \textbf{Year} & \textbf{Camera} & \textbf{Labels} & \textbf{GT source} & \textbf{Scale} & \textbf{Eval} & \textbf{LB} & \textbf{Hard cond.} & \textbf{Tier} \\
\midrule
\endfirsthead
\toprule
\rowcolor{oursbg}\textbf{Dataset} & \textbf{Year} & \textbf{Camera} & \textbf{Labels} & \textbf{GT source} & \textbf{Scale} & \textbf{Eval} & \textbf{LB} & \textbf{Hard cond.} & \textbf{Tier} \\
\midrule
\endhead
\midrule\multicolumn{10}{r}{\emph{continued on next page}}\\
\endfoot
\bottomrule
\endlastfoot
\multicolumn{10}{l}{\blocktitle{Egocentric, 3D (14)}} \\
EgoDexter~\cite{mueller2017egodexter} & 2017 & mono & 3D kp & manual & 3190 frames; 4 sequences; 1485 fingertip-labelled & -- & -- & obj-occlusion; clutter & C \\

FPHA (F-PHAB)~\cite{garciahernando2018fpha} & 2018 & mono & 3D kp & magnetic & 105459 frames; 1175 videos; 45 actions & \checkmark & \checkmark & obj-occlusion; sensors visible & A \\
HOI4D~\cite{liu2022hoi4d} & 2022 & mono & 3D kp; obj pose; mask & manual & 2.4M frames; $>$4000 sequences; 800 objects & \checkmark & ? & obj-occlusion & C \\

UmeTrack~\cite{han2022umetrack} & 2022 & multi-view & 3D kp & markers & 1397 real sequences; synthetic set & \checkmark & \checkmark & two-hand; wide-FOV & A \\
Aria Digital Twin~\cite{pan2023adt} & 2023 & multi-view & obj pose; 3D kp; mask & markers & 200 sequences; 398 objects & -- & -- & obj-occlusion & -- \\
HOT3D~\cite{banerjee2024hot3d} & 2024 & multi-view & 3D kp; MANO; obj pose & markers & 833 min; 3.7M images; 33 objects & \checkmark & \checkmark & obj-occlusion; two-hand & A \\
ThermoHands~\cite{ding2025thermohands} & 2024 & multi-view & 3D kp; MANO & multi-view fit & 84352 main frames (95924 total) & ? & -- & low-light; obj-occlusion & C \\

EgoBlur (blurry XR)~\cite{lee2025egoblur} & 2025 & -- & 3D kp & -- & $\sim$100k images & ? & ? & blur & -- \\
EgoDex~\cite{egodex2025} & 2025 & mono & 3D kp & device tracker & 829 h; 338k episodes; 194 tasks & -- & -- & obj-occlusion & -- \\

EgoEMG~\cite{xi2026egoemg} & 2026 & mono & 3D kp & markers & $>$10 h; 60 gestures & ? & ? & low-light (motivation) & A \\
EgoEVHands~\cite{wang2026egoevhands} & 2026 & stereo & 3D kp; 2D kp & -- & 2498 annotated stereo sequence pairs (5419 per earlier notes); 38 gestures & ? & ? & low-light & C \\

EPIC-Contact~\cite{bansal2026epiccontact} & 2026 & mono & mesh; contact; obj pose & pseudo-label; manual & 2272 videos; $\sim$62.3K frames; 99 object classes & \checkmark & -- & obj-occlusion; in-contact & C \\

EventEgoHands~\cite{kota2026eventegohands} & 2026 & mono & box & pseudo-label & 48 clips; 129.6K frames; 393561 boxes & \checkmark & -- & low-light; bystander & D \\

EventEgoHands++ / EEH-R~\cite{hara2026eventegohandspp} & 2026 & mono & MANO; mesh & markers & $\sim$1M frames; 2.36 h; 85 sequences & ? & -- & low-light; gloves & C \\

\multicolumn{10}{l}{\blocktitle{Egocentric, 2D (12)}} \\
GTEA~\cite{fathi2011gtea} & 2011 & mono & mask & manual & 663 images; 1{,}231 hands & \checkmark & -- & none stated & B \\
EgoHands~\cite{bambach2015egohands} & 2015 & mono & mask & manual & 48 videos; 4{,}800 frames; 15{,}053 hands (5{,}976 own; 9{,}077 other) & \checkmark & -- & two-hand; truncation; bystander & C \\
Ego2Hands~\cite{lin2020ego2hands} & 2020 & mono & mask & pseudo-label (green-screen) + manual eval & 188{,}362 train frames (right hand; composited); 2{,}000 manual eval frames; 8 eval seqs & \checkmark & -- & two-hand & C \\
MECCANO~\cite{ragusa2021meccano} & 2021 & mono & box & manual & WACV: 8{,}857 segments; 64{,}349 active-object boxes; ext 2022: 89{,}628 frames; 169{,}625... & \checkmark & -- & obj-occlusion; two-hand & C \\

EgoHOS~\cite{zhang2022egohos} & 2022 & mono & mask & manual & $\sim$11.2K images (11{,}743 vs 11{,}243 conflict); in-domain + OOD test & \checkmark & -- & obj-occlusion; two-hand & C \\

VISOR~\cite{darkhalil2022visor} & 2022 & mono & mask; side; contact & tracker+manual & 272K manual masks; 9.9M interpolated; 67K hand-object relations; 36 h; 179 videos & \checkmark & \checkmark & obj-occlusion; blur & B \\
FineBio~\cite{yagi2025finebio} & 2023 & mono & box; contact & manual & 14.5 h; multi-view videos & \checkmark & -- & obj-occlusion; gloves & B \\
ENIGMA-51~\cite{ragusa2024enigma51} & 2024 & mono & box; 2D kp; mask & manual & 51 videos; $\sim$22 h; HOI + hand kp; subset pixel masks & \checkmark & -- & obj-occlusion; two-hand & C \\

Epic-HandKps~\cite{prakash2024epichandkps} & 2024 & mono & 2D kp & manual & 5K images; 21 kp (a 2026 paper says 4K) & \checkmark & -- & obj-occlusion; self-occlusion & C \\

Ego-HOIBench~\cite{deng2025egohoibench} & 2025 & mono & box & manual & $>$27K images; 123 categories & \checkmark & -- & two-hand; obj-occlusion & B \\

EgoSurgery-HTS~\cite{darjana2025egosurgeryhts} & 2025 & mono & mask & manual & 14 tools; hand + hand-tool masks; size not read & \checkmark & -- & obj-occlusion; gloves & C \\

HD-EPIC-HOI~\cite{hoidetr2026} & 2026 & mono & box & manual & 768 verified 1-s clips (41.9K vs 35.3K images conflict) & \checkmark & -- & obj-occlusion & B \\

\multicolumn{10}{l}{\blocktitle{Egocentric corpora (training labels) (19)}} \\
EGTEA Gaze+~\cite{li2018egtea} & 2018 & mono & mask & manual & 86 sessions; 28 h; 15{,}176 hand masks on 13{,}847 frames & -- & -- & obj-occlusion & B \\

ANS SCI rehab~\cite{visee2019scirehab} & 2019 & mono & box & -- & 167{,}622 frames & -- & -- & obj-occlusion & -- \\

EgoDaily~\cite{cruz2019egodaily} & 2019 & mono & box & manual & 50 videos; 50{,}000 images; $>$95{,}000 hands & -- & -- & bystander; blur; outdoor; low-light & -- \\

Ego4D FHO~\cite{grauman2022ego4d} & 2022 & mono & box & manual & 3{,}670 h total; FHO boxes at 3 frames per interaction & -- & \checkmark & obj-occlusion; bystander; outdoor & -- \\
EgoPAT3D~\cite{li2022egopat3d} & 2022 & mono & 3D kp & pseudo-label & 150 recordings; $\sim$600 min; $\sim$1.08M frames; 15{,}000 actions & -- & -- & none stated & -- \\
HoloAssist~\cite{wang2023holoassist} & 2023 & mono & 3D kp & device tracker & 169 h; hand pose 1 of 7 streams & \checkmark & -- & obj-occlusion & D \\
Aria Gen2 Pilot~\cite{kong2025ariagen2pilot} & 2025 & multi-view & 3D kp; mask & device tracker & hours not stated & -- & -- & bystander; walking; outdoor & -- \\
EgoMimic~\cite{kareer2025egomimic} & 2025 & mono & 3D kp & device tracker & hours not stated & -- & -- & none stated & -- \\
EgoZero~\cite{liu2025egozero} & 2025 & mono & 3D kp & pseudo-label (HaMeR-derived) & $\sim$20 min per task; 7 tasks & -- & -- & none stated & -- \\
EgoLive~\cite{li2026egolive} & 2026 & stereo & MANO & pseudo-label & 1{,}680 h; 65{,}866 episodes; 346 tasks & -- & -- & none stated & -- \\
EgoSurgHands~\cite{pal2026egosurghands} & 2026 & mono & 3D kp & device tracker (human-validated) & 41{,}909 train + 9{,}476 eval hand instances; 55 + 13 recordings & \checkmark & -- & gloves; obj-occlusion & C \\
EgoVerse~\cite{punamiya2026egoverse} & 2026 & mono & 3D kp & -- & 1{,}362 h; 79{,}692 episodes; 1{,}965 tasks & -- & -- & none stated & -- \\
Gen-HumanEgo~\cite{genrobot2026humanego} & 2026 & multi-view & MANO; 3D kp & pseudo-label & 1{,}847.7 h; 44{,}632 episodes; 10{,}257 tasks; 62 TB & -- & -- & none stated & -- \\
Gen-HumanWholeBody$^\ast$~\cite{genrobot2026humanwholebody} & 2026 & multi-view & 3D kp & -- & 600 h; 1{,}281 skills; $\sim$3 cm MPJPE (vendor claim); 8.79 TB & -- & -- & walking & -- \\

HiPHI-Hand$^\ast$~\cite{noitom2026hiphihand} & 2026 & stereo & 3D kp & mocap & $\sim$11 h & -- & -- & none stated & -- \\
Human-1M-100K~\cite{nvidia2026human1m} & 2026 & mono & 3D kp & -- & 100K h subset of 1M h & -- & -- & none stated & -- \\

Lightwheel EgoSuite (EgoStandard/EgoPro/EgoDemo)~\cite{lightwheel2026egosuite} & 2026 & mono & 3D kp & -- & 100K h planned (EgoStandard 90K; EgoPro 10K; EgoDemo 50 h); only $\sim$10K h available & -- & -- & none stated & -- \\
OpenAoE-2000h~\cite{li2026openaoe} & 2026 & mono & MANO & pseudo-label & $\sim$2{,}000 h; 23 TB; nano $\sim$3 h and tiny $\sim$100 h tiers & -- & -- & none stated & -- \\
Xperience-10M~\cite{ropedia2026xperience10m} & 2026 & stereo & MANO & device tracker & $\sim$10{,}000 h; 10M experiences; 2.88B frames (EgoLive lists 1{,}059 h; conflict) & -- & -- & none stated & -- \\
\multicolumn{10}{l}{\blocktitle{Mixed ego/exo, 3D (14)}} \\
HANDS2017 (HIM2017)~\cite{yuan2017hands2017} & 2017 & mono & 3D kp & magnetic & built on BigHand2.2M + FHAD; 3 tasks & \checkmark & ? & obj-occlusion & -- \\
HANDS2019~\cite{armagan2020hands2019} & 2019 & mono & 3D kp & magnetic; multi-view fit & T1 BigHand2.2M; T2 F-PHAB; T3 HO-3D; 17/10/9 teams & \checkmark & \checkmark & obj-occlusion & -- \\

H2O~\cite{kwon2021h2o} & 2021 & ego+exo multi-view & 3D kp; obj pose & multi-view fit & 571645 frames; 36 actions & \checkmark & -- & two-hand; obj-occlusion & -- \\
Assembly101~\cite{sener2022assembly101} & 2022 & ego+exo multi-view & 3D kp & multi-view fit & 4321 videos; 101 toys; 18M 3D poses & -- & \checkmark & two-hand; obj-occlusion & -- \\
EgoBody~\cite{zhang2022egobody} & 2022 & ego+exo multi-view & 3D kp; mesh & multi-view fit; device tracker & 125 sequences; 199K ego frames & \checkmark & \checkmark & bystander; truncation; self-occlusion & -- \\
ARCTIC~\cite{fan2023arctic} & 2023 & ego+exo multi-view & MANO; mesh; obj pose; contact & markers & 2.1M frames; 339 sequences; 11 objects & \checkmark & \checkmark & two-hand; obj-occlusion & -- \\

AssemblyHands~\cite{ohkawa2023assemblyhands} & 2023 & ego+exo multi-view & 3D kp & multi-view fit & 3.0M images; 490K ego & \checkmark & \checkmark & two-hand; obj-occlusion & -- \\

Ego-Exo4D hand pose~\cite{grauman2024egoexo4d} & 2024 & ego+exo multi-view & 3D kp; 2D kp & manual; multi-view fit & 68K manual 3D + 340K manual 2D; auto 4.3M 3D & \checkmark & \checkmark & obj-occlusion; truncation & -- \\
HO-Cap~\cite{wang2025hocap} & 2024 & ego+exo multi-view & 3D kp; MANO; obj pose; mask & multi-view fit; pseudo-label & 64 videos; $\sim$656K RGB-D frames; 64 objects & \checkmark & -- & obj-occlusion & -- \\
OakInk2~\cite{zhan2024oakink2} & 2024 & ego+exo multi-view & 3D kp; MANO; obj pose & markers & 627 sequences; 75 objects; frame counts conflict & \checkmark & -- & two-hand; obj-occlusion & -- \\

TACO~\cite{liu2024taco} & 2024 & ego+exo multi-view & 3D kp; obj pose & markers; multi-view fit & 2.5K motion sequences & \checkmark & -- & two-hand; obj-occlusion & -- \\

EgoExo-Hands~\cite{rim2025egoexohands} & 2025 & ego+exo multi-view & 3D kp & multi-view fit & $\sim$30k annotated eval frames & \checkmark & -- & obj-occlusion & -- \\
EgoPressure~\cite{zhao2025egopressure} & 2025 & ego+exo multi-view & MANO; mesh; contact & multi-view fit & 4.3M frames; 5.0 h; 64 sequences & ? & -- & obj-occlusion & -- \\

SHOW3D~\cite{rim2026show3d} & 2026 & ego+exo multi-view & 3D kp; MANO; obj pose & multi-view fit & 4.3M frames; $\sim$20 h; 2137 recordings; 21 objects & \checkmark & \checkmark & outdoor; walking; obj-occlusion & -- \\
\multicolumn{10}{l}{\blocktitle{Mixed ego/exo, 2D (5)}} \\
EgoYouTubeHands~\cite{khan2018handsegwild} & 2018 & mono & mask & manual & $\sim$1{,}290 frames; $\sim$2{,}600 hands ($\sim$1{,}800 ego; $\sim$800 third-person) & \checkmark & -- & none stated & -- \\

100DOH~\cite{shan2020understanding} & 2020 & mono & box; side; contact & manual & 100K frames; 189.6K hands; 27.3K videos & \checkmark & -- & obj-occlusion; two-hand & -- \\
hands23~\cite{cheng2023hands23} & 2023 & mono & box; mask; side; contact & manual & 257K images; 401K hands; 288K objects & \checkmark & -- & obj-occlusion; two-hand & -- \\
Ego+exo interactive-scene hands (Data in Brief 2024)~\cite{cui2024egoexohandsdib} & 2024 & multi-view & none (raw frames) & n/a & 47{,}166 frames & -- & -- & low-light; blur; bystander & -- \\

HInt~\cite{pavlakos2024hamer} & 2024 & mono & 2D kp & manual & 40.4K hands (New Days 12.0K; VISOR 5.3K; Ego4D 23.2K) & \checkmark & -- & self-occlusion; obj-occlusion; truncation & B \\

\multicolumn{10}{l}{\blocktitle{Synthetic egocentric (4)}} \\
SynthHands~\cite{mueller2017egodexter} & 2017 & mono & 3D kp & synthetic & -- & -- & -- & obj-occlusion & -- \\

UnrealEgo~\cite{akada2022unrealego} & 2022 & stereo & 3D kp & synthetic & 450K stereo images & \checkmark & \checkmark & self-occlusion; walking & -- \\
POV-Surgery~\cite{wang2023povsurgery} & 2023 & mono & 3D kp; MANO; obj pose; mask & synthetic & 53 sequences; 88329 frames; 3 instruments & -- & -- & gloves; obj-occlusion & -- \\
UnrealEgo2 / UnrealEgo-RW~\cite{akada2024unrealego2} & 2024 & stereo & 3D kp & synthetic; markers & UE2 $>$1.25M stereo images; RW $\sim$130K & \checkmark & -- & self-occlusion; walking & -- \\

\multicolumn{10}{l}{\blocktitle{Third-person, 3D (21)}} \\
ICVL~\cite{tang2014icvl} & 2014 & mono & 3D kp & manual & $\sim$22K train / 1.6K test frames & \checkmark & -- & none stated & -- \\
NYU Hand Pose~\cite{tompson2014nyu} & 2014 & multi-view & 3D kp & manual & 72757 train / 8252 test frames & \checkmark & -- & none stated & -- \\

MSRA15~\cite{sun2015msra} & 2015 & mono & 3D kp & manual & $\sim$76.4K frames; 17 gestures & -- & -- & none stated & -- \\

Dexter+Object~\cite{sridhar2016dexterobject} & 2016 & mono & 3D kp & manual & 6 sequences; 2 actors & -- & -- & obj-occlusion & -- \\

HIC~\cite{tzionas2016hic} & 2016 & RGB-D; multi-view & joints; model fits & annotations; model fit & 29 sequences across capture setups & ? & ? & crossing; two-hand; hand--object interaction & -- \\
BigHand2.2M~\cite{yuan2017bighand} & 2017 & mono & 3D kp & magnetic & 2.2M frames; 290K ego-view frames & \checkmark & ? & self-occlusion (K); ego-view subset & -- \\

CMU Panoptic hands~\cite{simon2017handkeypoint} & 2017 & multi-view & 2D kp; 3D kp & multi-view fit & -- & -- & -- & self-occlusion & -- \\

FreiHAND~\cite{zimmermann2019freihand} & 2019 & mono & 3D kp; MANO; mesh & multi-view fit & 130240 train images (K) & \checkmark & \checkmark & obj-occlusion; green-screen limits & -- \\

MTC hands (Panoptic)~\cite{xiang2019mtc} & 2019 & multi-view & 3D kp & multi-view fit & $\sim$111K hand images with 3D pose & -- & -- & none stated & -- \\
ContactPose~\cite{brahmbhatt2020contactpose} & 2020 & multi-view & 3D kp; obj pose; contact & multi-view fit & 2306 grasps; 25 objects; $>$2.9M RGB-D images & -- & -- & obj-occlusion; contact & -- \\
HO-3D (v2/v3)~\cite{hampali2020ho3d} & 2020 & multi-view & 3D kp; MANO; obj pose & multi-view fit & v2 77558 frames; v3 103462; 68 seqs & \checkmark & \checkmark & obj-occlusion & -- \\
InterHand2.6M~\cite{moon2020interhand} & 2020 & multi-view & 3D kp & multi-view fit & 2.6M frames; 1.36M train / 849K test & \checkmark & -- & two-hand; self-occlusion & -- \\
YouTube3DHands~\cite{kulon2020youtube3dhands} & 2020 & mono & mesh; 3D kp & pseudo-label & -- & -- & -- & in-the-wild appearance & -- \\
DexYCB~\cite{chao2021dexycb} & 2021 & multi-view & 3D kp; MANO; obj pose & manual & 582K frames; 20 YCB objects & \checkmark & -- & obj-occlusion; handover & -- \\

HanCo$^\ast$~\cite{zimmermann2021hanco} & 2021 & multi-view & 3D kp; MANO & multi-view fit & 1517 videos (per HaMuCo); 860k frames K & -- & -- & none stated & -- \\

MOW~\cite{cao2021mow} & 2021 & mono & mesh; obj pose & manual & $\sim$500 images; 121 categories & \checkmark & -- & in-the-wild; obj-occlusion & -- \\

OakInk~\cite{yang2022oakink} & 2022 & multi-view & 3D kp; MANO; obj pose; contact & markers & $\sim$230K frames; 1800 objects (K) & \checkmark & -- & obj-occlusion & -- \\

BlurHand~\cite{oh2023blurhand} & 2023 & mono & 3D kp; mesh & multi-view fit & -- & \checkmark & -- & blur; two-hand & -- \\
Re:InterHand~\cite{moon2023reinterhand} & 2023 & multi-view & 3D kp; MANO & multi-view fit & 493K images (3rd-person 5 fps); 2144 env maps & ? & -- & two-hand; lighting & -- \\

HOGraspNet$^\ast$~\cite{cho2024hograspnet} & 2024 & multi-view & MANO; mesh; obj pose & multi-view fit & 1.5M frames; 30 objects & ? & ? & obj-occlusion & -- \\

GigaHands~\cite{fu2025gigahands} & 2025 & multi-view & 3D kp; MANO & pseudo-label & 34 h; 14k clips; 183M frames; 417 objects; 84k text & ? & ? & two-hand; obj-occlusion & -- \\
\multicolumn{10}{l}{\blocktitle{Third-person, 2D (11)}} \\
Oxford Hand~\cite{mittal2011oxfordhand} & 2011 & mono & box & manual & 5{,}628 images; 13{,}050 hands & \checkmark & -- & none stated & -- \\
VIVA~\cite{das2015viva} & 2015 & mono & box & manual & 5{,}500 train + 5{,}500 test images; 54 videos & \checkmark & -- & none stated & -- \\
MPII+NZSL~\cite{simon2017handkeypoint} & 2017 & mono & 2D kp & manual & 2{,}800 hands (2{,}000 train / 800 test) & \checkmark & -- & none stated & -- \\

HandOverFace~\cite{khan2018handsegwild} & 2019 & mono & mask & manual & 300 images; 507 hands & \checkmark & -- & obj-occlusion & -- \\

OneHand10K~\cite{wang2019onehand10k} & 2019 & mono & 2D kp; mask & manual & 10{,}000 train + 1{,}703 test & \checkmark & -- & none stated & -- \\
TV-Hand~\cite{narasimhaswamy2019tvhand} & 2019 & mono & box & manual & 9{,}498 frames & \checkmark & -- & none stated & -- \\

COCO-WholeBody~\cite{jin2020cocowholebody} & 2020 & mono & 2D kp; box & manual & 133 kp; $\sim$130K face/hand boxes; $>$800K hand kp & \checkmark & \checkmark & truncation; self-occlusion & -- \\

ContactHands~\cite{narasimhaswamy2020contacthands} & 2020 & mono & box; contact & manual & 20{,}516 images (18{,}877 / 1{,}629) & \checkmark & -- & obj-occlusion & -- \\

Halpe-FullBody~\cite{fang2023alphapose} & 2020 & mono & 2D kp & manual & 136 kp; 50K images (41K train per another paper) & -- & -- & none stated & -- \\
HaGRID~\cite{kapitanov2024hagrid} & 2022 & mono & box & manual & v1 552{,}992 images; v2-1M 1{,}086{,}158 images; 33 classes & \checkmark & -- & none stated & -- \\

Person-centric bimanual benchmark~\cite{kim2026bimanualhoi} & 2026 & mono & box; ownership; contact & manual & 2{,}000 manually annotated COCO val images & \checkmark & -- & bystander; two-hand & -- \\
\multicolumn{10}{l}{\blocktitle{Synthetic third-person / no image (8)}} \\
RHD (Rendered Hand Pose)~\cite{zimmermann2017rhd} & 2017 & mono & 2D kp; 3D kp & synthetic & $\sim$41K train (K) & \checkmark & -- & none stated & -- \\
GANerated Hands~\cite{mueller2018ganerated} & 2018 & mono & 2D kp; 3D kp & synthetic & $\sim$330K (K) & -- & -- & obj-occlusion & -- \\
ObMan~\cite{hasson2019obman} & 2019 & mono & MANO; mesh; obj pose & synthetic & $\sim$150K (K) & \checkmark & -- & obj-occlusion & -- \\
GRAB~\cite{taheri2020grab} & 2020 & n/a & MANO; mesh; obj pose; contact & markers & 51 objects; 120 fps & -- & -- & none stated & -- \\
DART (DARTset)~\cite{gao2022dart} & 2022 & mono & MANO; mesh & synthetic & $\sim$800K images; 25\% with accessories & \checkmark & -- & gloves; accessories & -- \\
MC-hands-1M~\cite{boutis2022mchands} & 2022 & rendered views & 2D/3D pose & synthetic & $\sim$750K images (large release; the $\sim$250K small release has known label errors) & ? & ? & gloves; varied lighting & -- \\
AffordPose~\cite{jian2023affordpose} & 2023 & n/a & MANO; mesh & manual & 26.7K interactions & -- & -- & none stated & -- \\
RenderIH~\cite{li2023renderih} & 2023 & mono & 3D kp; MANO & synthetic & 1M images; 100K poses & \checkmark & -- & two-hand & -- \\
\midrule
\rowcolor{oursbg}\textbf{\method} & 2026 & stereo & vis.\ + amodal box, owner, side, 21 2D kp & model proposals reviewed by 2 annotators + adjudication + keypoint rounds & 3{,}600 clips; 363{,}600 reviewed images per view; 538{,}042 wearer boxes (left); 13 conditions + 2 reference sets & \checkmark & public release & all 13 conditions & B$^\dagger$ \\

\end{longtable}
}

\section{Sampling and Clip Construction}
\label{app:sampling}
\runin{Sources and frames.} Xperience-10M clips use HOMIE Gen1 and native 512$\times$512 stereo at 20\,fps. Ropedia recordings predominantly use HOMIE Gen2 and rectified 1920$\times$1088 stereo at 30\,fps. Of the 200 glove clips, 132 use these headsets and 68 use industrial rigs: 40 at 1600$\times$1300 and 28 at 1920$\times$1200. Each clip has 101 reviewed frames per view; intervening Ropedia frames are interpolated and excluded from detection and hand-label scoring. Systems receive only the released five-second clips.

\runin{Sampling.} Candidate events use hand detections, ownership and side predictions, faces, head motion and image brightness. Candidates are drawn at random without score ranking, with at most one clip per episode. Per-condition session caps are three in Xperience-10M (five for crossing) and one in Ropedia recordings (four for low image quality). Rejected clips are replaced under the same rules. Reviewers verify proposed events; they do not exhaustively search for events the miners missed. All accepted clips form one test set, and their recordings and recording sessions are excluded from our models' training data.

Random reference clips are drawn uniformly over time from Xperience-10M, capped at one per episode and three per session. Their results describe this capped sample. Clean-clip selection follows Section~\ref{sec:categories}.

\runin{Conditions and windows.} Xperience-10M mining windows span 0.15--5\,s; Ropedia windows span 2.5\,s. Condition results use reviewer-confirmed tags, which can overlap. A third reviewer resolves disagreements on the sampled condition; other disputed tags are excluded. No-hands eligibility additionally includes 80 clips with one reviewer's tag and a label-confirmed hand-free window of at least 1\,s; distractor eligibility includes 22 clips with reviewer-drawn not-a-hand boxes. Table~\ref{tab:sublabels_prop} gives sublabel coverage. The one-wearer-hand tag concerns visibility; the unmatched-output metric instead requires exactly one annotated wearer hand in an image.

\runin{Inventory.} Environment types and registered sites are different units (Table~\ref{tab:scale}); 12 Xperience-10M clips lack an environment label and 27 glove clips lack a site record. Ignore regions and duplicate boxes are excluded from counts. Glove clips lack partly-hidden flags and are excluded from hidden-hand proportions. Ropedia clips are released after face blurring; Xperience-10M clips retain the source dataset's licence.

\begin{table}[!htbp]
\centering
\caption{\textbf{Sublabel coverage.} Accepted clips whose final sublabel is yes, with the number of sessions they come from in parentheses. A clip can carry both sublabels of a condition.}
\label{tab:sublabels_prop}
\small
\begin{tabular}{@{}llrrr@{}}
\toprule
\textbf{Condition} & \textbf{Sublabel} & \textbf{Xperience-10M} & \textbf{Ropedia's recordings} & \textbf{Total} \\
\midrule
Frame boundary & cut by the border & 160 (59) & 315 (275) & 475 \\
 & enters or leaves & 469 (75) & 608 (437) & 1{,}077 \\
Low image quality & low light & 33 (19) & 151 (92) & 184 \\
 & overexposed & 0 (0) & 147 (125) & 147 \\
 & low resolution & 19 (16) & 11 (11) & 30 \\
Fast head motion / blur & fast head motion & 124 (58) & 74 (73) & 198 \\
 & motion blur & 16 (15) & 2 (2) & 18 \\
\bottomrule
\end{tabular}
\end{table}

\section{Annotation and Reference Quality}
\label{app:guide}
\begingroup
\small
\setlength{\tabcolsep}{4pt}
\begin{longtable}{@{}>{\raggedright\arraybackslash}p{0.23\linewidth}>{\raggedright\arraybackslash}p{0.73\linewidth}@{}}
\caption{\textbf{Condition inclusion criteria.} Additional criteria for Table~\ref{tab:categories}; all apply to event windows except the per-box small-hand subset.}\label{tab:condition_guide}\\
\toprule
\textbf{Condition} & \textbf{Inclusion criteria} \\
\midrule
\endfirsthead
\toprule
\textbf{Condition} & \textbf{Inclusion criteria} \\
\midrule
\endhead
\bottomrule
\endfoot
\multicolumn{2}{@{}l}{\textbf{Presence and ownership}} \\
No hands & No real hand of anyone is visible in the event window. \\
One wearer hand & Exactly one wearer hand is visible; the other is outside the image or fully hidden. \\
Bystander & A real hand belonging to someone other than the wearer is visible, at any distance. \\
Hand-like distractors & Feet, reflected hands, hands on screens or posters, mannequins, or empty gloves are visible. A proposed box on such an object is labelled not a hand; real hands may also be present. \\
\midrule
\multicolumn{2}{@{}l}{\textbf{Interaction and visibility}} \\
Crossing & The wearer's hands swap left--right order in the image. Excludes arms crossed throughout the window and hands stacked while remaining on their respective sides. \\
Hand--hand overlap & Another hand, the wearer's or someone else's, hides part or all of a wearer hand. Overlapping boxes without actual hand occlusion do not qualify. \\
Hand--object occlusion & An object hides part or all of a wearer hand. Holding an object without occluding the hand does not qualify. \\
Frame boundary & \emph{Cut by the border}: part of a wearer hand lies outside the image. \emph{Enters or leaves}: a wearer hand enters or leaves the image. \\
Small hands & A per-box size bin on Xperience-10M, rather than a clip label: visible-box short side 4.5--8\,\% of image height (approximately 23--41\,px at 512\,px), at least 2\,\% inside the image, and neither marked partly hidden nor ignored. \\
\midrule
\multicolumn{2}{@{}l}{\textbf{Appearance and motion}} \\*
Gloves & A wearer hand wears a glove of any kind. Gloved hands are labelled as hands. \\
Low image quality & \emph{Low light}: hand outlines are difficult to see. \emph{Overexposed}: hand detail is washed out. \emph{Low resolution}: fingers cannot be distinguished. Judged on the hand rather than the whole scene. \\
Walking & The wearer is walking; hands may be anywhere, including outside the image. Standing, turning on the spot and reaching do not qualify. \\
Fast head motion / blur & \emph{Fast head motion}: the view jumps within a few frames. \emph{Motion blur}: a hand or the whole image is smeared. Either qualifies. \\
\end{longtable}
\endgroup

\subsection{Review and adjudication}
\label{app:review_detail}\label{app:reviewer_training}
Reviewers received instruction, examples and trial clips before each round. Uncertain cases were escalated to group leads and the authors, with decisions shared across the team. Both views are checked. Left-view disagreements are resolved by fixed rules or a third reviewer; unresolved stretches are excluded from scoring. Right-view boxes retain the first available review.

Wearer boxes include occluded parts and are clipped to the image; fully hidden hands may retain inferred boxes, while out-of-image hands have none. Corrections use an edge tolerance of 10\,\% of box width or height, clamped to 3--10 review pixels. Matching proposed tracks uses mean left-view IoU of at least 0.3. Compatible box edits are averaged; duplicate same-side tracks are merged. A wearer hand kept by only one reviewer for at most three consecutive frames is retained but excluded from scoring. A third reviewer selects between the two reviews or marks uncertainty.

\subsection{Keypoint annotation and eligibility}
\label{app:keypoint_procedure}
All keypoints are individually inspected. Additional annotation targets changed boxes, missing predictions and flagged keypoint errors. The hand model is rerun on these hand-frames; labellers accept its suggestions, select another estimator's suggestions or move joints manually. Occluded joints are inferred from visible structure; unjudgeable poses are marked for exclusion. A second person checks the annotations, and returned errors undergo another correction and check.

Intermediate keypoints are filled only between usable annotations. Model-guided interpolation applies when the required predictions exist and endpoint corrections are at most 10\,\% of box size; otherwise joints are interpolated in box coordinates. Right-view locations come from human annotation or dense matching at the final left-view keypoints. Inspection-only hand-frames retain accepted proposals and remain outside the keypoint evaluation pool. The eligible pool and the reviewer-edited sensitivity comparison are specified in Appendix~\ref{app:comparison_details}.

\subsection{Quality diagnostics}
\label{app:annotation_quality}
Track-label agreement uses 12{,}038 proposed tracks, excluding rejected clips and tracks split by either reviewer. Ownership agreement uses the 11{,}532 tracks both reviewers judged real hands; anatomical-side agreement uses the 7{,}635 tracks both judged wearer hands. Reviewers share the same initial proposals, so the agreement values in Section~\ref{sec:quality} measure consistency, not independent final-label accuracy.

\runin{Unmatched-detection audit.}\label{app:unmatched_audit}
Among 40 randomly sampled unmatched-detection crops, about 18 contained real hands. Among 40 crops supported by at least two detectors, about 30--33 did, nearly all bystanders. Unmatched predictions therefore cannot all be interpreted as false hands; these small audits do not establish exhaustive bystander coverage.

\subsection{Stereo reference}
\label{app:stereo_reference_details}
Camera-space references triangulate the final eligible left-view keypoints with right-view locations obtained through human annotation or dense stereo matching, using each clip's calibration. Right-view locations are reviewer-confirmed for 34{,}779 hand-frames, manually placed for 628 and obtained by dense matching for 30{,}310. Fully hidden hands, non-positive disparities and hands with any joint outside 0.1--1.5\,m are excluded, leaving 65{,}717 hand-frames in 1{,}865 clips. Dense matching also supplies right-view locations on interpolated frames without confirmed annotations.

The reference marks the visible hand surface. Median within-track bone-length variation is 22\,\%, so it supports hand-level placement; joint-level 3D accuracy is evaluated on public benchmarks. The reported hand-depth noise diagnostic is at most 3.4\,mm (0.9\,\%). Table~\ref{tab:bench3d} separately reports the reviewer-confirmed right-view subset; Appendix~\ref{app:comparison_details} specifies the surface correction and scoring.

\section{Experimental Details}
\label{app:experimental}

\subsection{Scoring and Reporting}
\label{app:metrics}\label{app:moved_metrics}
\runin{Frames and coordinates.} Each frame--view pair is an image. Scoring uses 101 reviewed frames per clip and excludes intervening interpolated frames. Ropedia frame $i$ corresponds to released frame $\lfloor1.5i+0.5\rfloor$. Native coordinates are mapped into the 512-pixel-wide review panel: for headset recordings, $X=(x-234)512/1452$ and $Y=(y-132)291/824+110$. This displays the central 1452$\times$824 region; industrial-rig glove clips use the full image. Predictions are clipped to this region; boxes smaller than 3 pixels in either dimension are discarded. Xperience-10M uses its native 512$\times$512 image. Missing files and unprocessed frames count as empty outputs.

\runin{Matching and detection.} Let $W_i$, $O_i$ and $U_i$ be wearer boxes, other-person boxes and ignore regions. Ignored and duplicate reference boxes are excluded from targets. At each system's operating point, Hungarian matching at IoU $\geq0.5$ assigns predictions to $W_i\cup O_i$. Let $M_i$ be the matches and $F_i$ the remaining predictions outside ignore regions. Then
\[
\mathrm{Recall}_W=\frac{\sum_i |\{g\in W_i:g\text{ is matched}\}|}{\sum_i|W_i|},\qquad
\mathrm{Precision}=\frac{\sum_i|M_i|}{\sum_i(|M_i|+|F_i|)}.
\]
Every retained output is a hand prediction, regardless of its owner label. AP50 uses confidence-ranked greedy matching and 101-point interpolation; wearer AP ignores other-person reference boxes. Tied scores are evaluated together. Sensitivity checks replace IoU~0.5 by IoU~0.3 or centre-in-box matching, applying the same criterion to ignore regions.

\runin{Unmatched outputs and empty images.} The unmatched-output rate is the fraction of images with exactly one wearer box that have at least one output in $F_i$. It includes duplicates, loose localization and real unlabelled hands (Appendix~\ref{app:unmatched_audit}). False positives per image are reported separately on 43{,}040 images without wearer, other-person or ignore boxes, and on 12{,}686 confirmed no-hands-window images per view from 221 clips. Distractor errors count predictions with IoU below 0.2 against every labelled hand in the distractor clips.

\runin{Ownership and side.} Owner accuracy is the fraction of matched hands assigned to the correct owner. Wearer-only pipelines claim wearer ownership for every output; methods without ownership claims are not scored. Table~\ref{tab:owner} also reports outputs on labelled other-person hands. Side error is the fraction of matched wearer hands with an incorrect anatomical side, among outputs that provide side labels; other-person hands have no side target.

\runin{Continuity and cross-view scoring.} Successive matched observations of the same reference track form pairs, including pairs separated by missed frames. Side flips are side changes per 100 eligible pairs with unchanged reference side. Identity switches use the predicted track identity instead. A dropout is a maximal unmatched run between two matches; dropouts are averaged over tracks with at least one match. Entirely missed tracks and leading or trailing misses are outside this measure. Cross-view correctness requires the correct anatomical side in both images of a jointly matched hand; agreement only requires the two predictions to agree.

\runin{Camera-space placement.} Hand-centre error is the distance between the means of the 21 predicted and reference joints. The reference correction increases each joint's camera-space depth by 12\,mm while preserving its viewing ray. Common-match medians measure placement conditional on detection. With $e_{\mathrm{ctr}}$ denoting this error and $\mathcal G$ the fixed eligible reference pool,
\[
\mathrm{SRR@50}=\frac{1}{|\mathcal G|}\sum_{g\in\mathcal G}
\mathbf1[\,g\text{ is matched and }e_{\mathrm{ctr}}(g)\leq50\,\mathrm{mm}\,].
\]
Unmatched hands and missing prediction files count as failures. Keypoint and public 3D protocols are specified in Appendix~\ref{app:comparison_details}.

\runin{Uncertainty and rankings.} Unless otherwise specified, 95\,\% intervals use 1{,}000 recording-session bootstrap resamples. A session is a device--day within a source; each resample draws the original number of sessions with replacement and recomputes the metric. AP bootstraps use 1{,}000 confidence bins (seed 0). Undefined point estimates are n/a; undefined bootstrap estimates are excluded. Bold and underline mark the best and second-best distinct displayed estimates, separately for detectors and pipelines. Ties share marks. Groups with fewer than 30 sessions are not ranked.

\subsection{Configuration record}
\label{app:config}
All runs use fixed settings and the inputs listed in Table~\ref{tab:config_records}. The table records the 2D benchmark comparisons; public-benchmark inputs and scoring are specified below.
\begingroup
\scriptsize
\setlength{\tabcolsep}{3pt}
\begin{longtable}{@{}p{0.15\linewidth}p{0.23\linewidth}p{0.16\linewidth}p{0.22\linewidth}p{0.18\linewidth}@{}}
\caption{\textbf{Configurations for EHLE 2D evaluation.} Temporal pipelines receive only the five-second clip. PJ: box around projected joints; percentages indicate padding per side. All settings are fixed before scoring. Public-benchmark inputs and sampling are specified separately.}\label{tab:config_records}\\
\toprule
System & Release / checkpoint & Input & Operating point & Scored box \\
\midrule
\endfirsthead
\toprule
System & Release / checkpoint & Input & Operating point & Scored box \\
\midrule
\endhead
\bottomrule
\endfoot
\multicolumn{5}{l}{\textit{Full pipelines}}\\
RopediaXHand-Stereo & 2026.11; frozen 29 Nov & Stereo clip & Fixed benchmark configuration; no confidence output & Pipeline box; fallback keypoint extent +10\,\% \\
RopediaXHand-Mono & 2026.11; frozen 29 Nov & Left clip & Fixed benchmark configuration; no confidence output & Pipeline box; fallback keypoint extent +10\,\% \\
EgoHand-v1 + RT-DETR & IsaacCapture a74babb; EgoHand s060000; NVIDIA hand detector & Left clip; calibrated intrinsics & Released tracked RT-DETR configuration; bfloat16 inference & SOMA-to-MANO joints, PJ +15\,\% \\
HaWoR & 66c7d41; hawor.ckpt; WiLoR detector & Left clip; calibrated focal length & Detector 0.2; ByteTrack~\cite{zhang2022bytetrack}; demo defaults & PJ +15\,\% \\
WiLoR & fcb9113; wilor\_final.ckpt + detector.pt & Left frame & Detector 0.3 & Detector box \\
HaMeR & df533a2; hamer.ckpt; ViTDet-H and ViTPose+-H & Left frame & Person score $>0.5$; more than 3 hand joints above 0.5 & PJ +15\,\% \\
ACE-Ego-Hand & 59da83b; K-given checkpoint & Left clip; calibrated intrinsics & Presence 0.5; tiled mode & PJ +15\,\% \\
MINT & 1bd21e4; mint\_v1 & Left clip; predicted camera & Presence 0.5; default hard hand-window mode & PJ +15\,\% \\
ViDiHand2 & 23cf80c; vidihand\_v2 & Left clip; calibrated intrinsics & Presence 0.05; autoregressive mode & PJ +15\,\% \\
\midrule
\multicolumn{5}{l}{\textit{Detectors}}\\
RopediaXHand-Detector & 2026.11; frozen 29 Nov & Each view independently & Score 0.4 & Detector box \\
Hands23 & 1bc0f91; model\_hands23.pth & Left frame & Hand score 0.7 & Detector box \\
RTMW whole-body & MMPose 1.3.2; RTMW-X 384$\times$288; RTMDet-M & Left frame & Mean hand-joint score /10 $\geq0.3$; person score $\geq0.3$, plus whole-frame instance & Keypoint extent +15\,\% of longer side \\
WiLoR detector & detector.pt; Ultralytics 8.4.37 & Each view independently & Score 0.3; 640-pixel detector evaluation & Detector box \\
NVIDIA RT-DETR, raw & RT-DETR-Hand-Detector-v1; ONNX & Each view independently & Score 0.5; all queries retained for AP; side from class argmax & Detector box \\
NVIDIA RT-DETR, per-frame & Same checkpoint & Each view independently & Score $>0.5$; top box per side; release per-frame mode & Unpadded detector box \\
MediaPipe Hands & 0.10.21 HandLandmarker & Each view independently & IMAGE mode; confidence 0.5; at most 4 hands & Landmark extent +8\,\% of longer side \\
InterFormer (EgoHOS) & 127fb37; released EgoHOS checkpoint, iteration 93{,}900 & Left frame & All left/right mask components & Component extent, including forearm \\
\end{longtable}
ViDiHand2 also runs independently on the right view for cross-view evaluation. The WiLoR full pipeline uses its released 512-pixel detector input; the separate detector comparison uses 640. EgoHand's six no-detection clips are processed empty outputs; HaWoR's failed clip is scored as empty.
\endgroup

\subsection{Keypoint, 3D and qualitative evaluation}\label{app:comparison_details}

\runin{Details for Table~\ref{tab:pck_bench}.} \textbf{2D keypoint accuracy on \benchmark{}, left view.} Reference: keypoints set by reviewers in round~2 or the final check, on 77{,}391 wearer hand-frames in 2{,}080 of the 3{,}600 clips, including 7{,}553 in 167 of the 200 glove clips. Matching: the pipeline's hand of the same side whose box overlaps the reference box with IoU $\geq$ 0.3, at the operating points of Table~\ref{tab:detroster}. PCK@0.1: share of the 21 joints within 0.1 times the hand size of the reference joint; hand size is the longer side of the reference keypoint box (at least 8 pixels). Common set: the 17{,}858 hand-frames matched by all nine pipelines. Keypoint recall@0.1 uses all 77{,}391 eligible hand-frames, with the same matching and joint-distance threshold; unmatched hands and missing prediction files contribute zero for all 21 joints. Its 95\,\% intervals use 1{,}000 recording-session bootstrap resamples. Edited: the 6{,}719 common-set hand-frames whose keypoints a reviewer moved by hand or filled from other frames; the other reference keypoints were accepted from model suggestions (48.3\,\% of reference hand-frames from \baseline{} suggestions and 7.2\,\% from another estimator's).  In the non-glove pool, 424{,}791 inspection-only hand-frames and 10{,}563 unjudgeable hand-frames are excluded; all inspection-only keypoints were reviewed, but did not undergo the additional annotation rounds.

\runin{Details for Table~\ref{tab:pck_samebox}.} \textbf{Hand models given the same reference boxes, left view.} Each model receives the reference box and the anatomical side and outputs projected 3D joints. \baseline{}, HaMeR and WiLoR use the same crop (twice the box, as in the pipelines) on single frames; Dyn-HaMR, EgoHand-v1 and HaWoR use their own crop rules from the box and receive the reference track over the clip, with the clip's intrinsics. A hand-frame without output, or with a joint less than 1\,cm in front of the camera, counts as wrong (1.5\,\% of hand-frames for Dyn-HaMR, 0.2\,\% for HaWoR). All eligible: the 69{,}838 reference wearer hand-frames of the non-glove clips in Table~\ref{tab:pck_bench}, in 1{,}913 clips. Edited: the 31{,}061 hand-frames whose keypoints a reviewer moved by hand (22{,}566) or filled from other frames (8{,}495). PCK@0.1 as in Table~\ref{tab:pck_bench}.

\runin{Details for Table~\ref{tab:hint_givenbox}.} \textbf{HInt test keypoints with given boxes.} Each system receives HInt's reference box and hand side and the same image region, HaMeR's released evaluation crop (a square of twice the box's longer side); left hands are mirrored. Dyn-HaMR, EgoHand-v1 and HaWoR take this region through their own warps, see a single image, and use their default intrinsics. PCK@$t$: share of joints inside the image within $t$ times the longer side of the HInt box, computed per joint and averaged over the 21 joints. EPIC-VISOR: 1{,}906 hands; Ego4D: 1{,}714 hands. All systems are run by us with released weights; our run of HaMeR with its released evaluation code is 0.4 to 1.5 points above the values published for the released model.

\runin{Details for Table~\ref{tab:public3d}.} \textbf{3D hand accuracy on SHOW3D test scenes.} Full frames and calibrated intrinsics, no reference boxes; 72 test scenes, 116{,}740 scored hands. Cam-MPJPE: camera-space joint error without alignment, over reference hands that receive an output of the same side; recall: reference hands found with the correct side and a projected-joint box with IoU above 0.5; PA-MPJPE: joint error after similarity alignment. Brackets: 95\,\% bootstrap intervals over scenes. \baseline{} also receives the released headset trajectory; the reported settings are fixed before scoring. MINT predicts its own camera; its hand translation is re-solved under the calibrated intrinsics, keeping its own 2D projection. WiLoR and HaMeR are scored on every 2nd and every 24th frame.

The 20 labelled SHOW3D landmarks are mapped to 20 model joints, omitting the unlabelled thumb-base joint. Scoring requires valid, unsynthesized and unfrozen headset poses; joint confidence above 0.5 and depth at least 5\,cm; and at least 12 of 20 joints inside the image. When several predictions share a side, the largest box is retained. Cam-MPJPE pools valid joints; PA-MPJPE uses per-hand similarity alignment with at least four valid joints. Intervals resample scenes 2{,}000 times.

\runin{Details for Table~\ref{tab:egohand_protocol}.} \textbf{3D hand accuracy with reference boxes (EgoHand protocol).} Each system receives the tight box of the projected ground-truth MANO mesh and applies its own crop rule; single frames. MPJPE: wrist-relative joint error over 21 joints; PA-MPJPE: joint error after similarity alignment; RTE: wrist position error in camera coordinates. Mean (90th percentile), mm. \textbf{H2O}: official test split (subject~4), 61{,}172 hand-frames; every system is run by us with released weights, EgoHand-v1's SOMA mesh mapped to MANO-topology joints. \textbf{ARCTIC}: validation split, egocentric camera, 34 sequences, 25{,}203 frames, 38{,}921 hand-frames, on the released 840$\times$600 frames after undistortion. EgoHand-v1 (without smoothing), HaMeR and Dyn-HaMR rows on ARCTIC are published results~\cite{egohand2026}; our runs of HaMeR reproduce its published results within 1.2\,mm MPJPE on ARCTIC (25.25 vs.\ 26.44\,mm) and on all H2O subjects (19.97 vs.\ 19.35\,mm). $^\dagger$Training data include ARCTIC.

\runin{Details for Table~\ref{tab:bench3d}.} \textbf{Camera-space hand placement on \benchmark{}.} Reference: reviewed left-view keypoints with right-view keypoints confirmed by a reviewer or located by dense stereo matching, triangulated with each clip's calibration. All: 65{,}717 wearer hand-frames in 1{,}865 clips; confirmed: the 34{,}779 hand-frames whose right-view keypoints a reviewer confirmed. Errors are medians over the hand-frames that all nine pipelines match (15{,}531 and 5{,}702): same side, projected-joint box padded by 15\,\%, IoU $\geq$ 0.3. Hand centre: mean of the 21 joints; the reference marks the visible hand surface, so each reference joint's camera-space depth is increased by 12\,mm while preserving its viewing ray. Scaled: after one depth scale per system. Depth spread: inter-quartile range of the per-hand log depth ratio. SRR@50: share of all eligible reference hand-frames whose matched hand centre lies within 50\,mm, with unmatched hands and missing prediction files counted as failures.

\runin{Details for Table~\ref{tab:eventwin}.} Each Xperience-10M clip has its own mined event window; Ropedia clips use a fixed 2.5\,s window and are not included in this comparison. Event-window and whole-clip scores use identical predictions and each system's own boxes, matched at IoU~0.5 in the left view. Side error is the fraction of matched wearer outputs with the wrong side. Unmatched outputs are those that match no labelled hand, counted per 100 frames.

\subsubsection{Reference sensitivity}
Tables~\ref{tab:placement_offsets} and~\ref{tab:placement_conditions} support the reference-offset and condition checks in Section~\ref{sec:bench3d}. They use the same common matches as the placement comparison; neither changes the SRR denominator.
\begin{table}[!htbp]
\centering
\small
\caption{\textbf{Hand-centre error under reference depth offsets (mm).} Median error on 15{,}531 common matches. Each offset increases reference depth along the viewing ray; 12\,mm is the reported setting.}
\label{tab:placement_offsets}
\begin{tabular}{lrrrrr}
\toprule
System & 0\,mm & 8\,mm & 12\,mm & 16\,mm & 20\,mm \\
\midrule
\baselinestereo{} & 23.8 & 16.8 & 14.6 & 13.4 & 13.6 \\
\baselinemono{} & 35.9 & 34.8 & 34.4 & 34.6 & 35.5 \\
EgoHand-v1 & 36.9 & 33.0 & 31.9 & 31.5 & 31.4 \\
HaWoR & 72.0 & 63.9 & 59.9 & 56.4 & 52.9 \\
HaMeR & 48.0 & 45.3 & 44.4 & 43.5 & 43.1 \\
WiLoR & 44.4 & 41.7 & 40.5 & 39.8 & 39.6 \\
ViDiHand2 & 46.4 & 39.6 & 36.7 & 34.4 & 32.1 \\
MINT & 67.5 & 60.1 & 57.0 & 54.0 & 51.5 \\
ACE-Ego-Hand & 211.9 & 202.9 & 198.3 & 193.8 & 189.4 \\
\bottomrule
\end{tabular}
\end{table}
\begin{table}[!htbp]
\centering
\scriptsize
\caption{\textbf{Hand placement by condition (mm).} Nine-pipeline common matches, 12\,mm depth offset. Other: lowest-error alternative pipeline, which can be Mono. $\Delta$: Stereo minus that pipeline, with a 95\,\% session-bootstrap interval. Conditions with fewer than 200 common matches or 30 sessions are omitted.}
\label{tab:placement_conditions}
\begin{adjustbox}{max width=\linewidth}
\begin{tabular}{lrrrlr}
\toprule
Condition & Hands & Sessions & Stereo & Other (error) & $\Delta$ [95\,\% CI] \\
\midrule
Bystander & 2{,}763 & 75 & 13.3 & ViDiHand2 (29.2) & $-15.9$ [$-22.4$, $-11.0$] \\
Crossing & 2{,}451 & 112 & 12.4 & EgoHand-v1 (27.1) & $-14.7$ [$-18.6$, $-11.5$] \\
Fast head motion / blur & 775 & 50 & 14.3 & WiLoR (29.2) & $-14.9$ [$-25.7$, $-9.0$] \\
Frame boundary & 4{,}735 & 221 & 15.4 & \baselinemono{} (36.1) & $-20.7$ [$-26.5$, $-16.0$] \\
Hand--hand overlap & 5{,}249 & 113 & 15.2 & EgoHand-v1 (27.5) & $-12.3$ [$-15.3$, $-9.8$] \\
Hand-like distractors & 504 & 43 & 15.4 & \baselinemono{} (33.8) & $-18.4$ [$-31.4$, $-6.6$] \\
Hand--object occlusion & 3{,}560 & 179 & 15.5 & \baselinemono{} (33.0) & $-17.5$ [$-22.8$, $-13.9$] \\
Low image quality & 831 & 62 & 16.4 & \baselinemono{} (36.6) & $-20.2$ [$-29.6$, $-12.5$] \\
One wearer hand & 1{,}865 & 63 & 13.8 & ViDiHand2 (23.9) & $-10.1$ [$-18.2$, $-5.2$] \\
Walking & 1{,}083 & 59 & 13.2 & EgoHand-v1 (31.0) & $-17.8$ [$-42.5$, $-6.6$] \\
\bottomrule
\end{tabular}
\end{adjustbox}
\end{table}

\subsubsection{Qualitative examples}\label{app:qualitative}
Figure~\ref{fig:qual_hard} shows the same left-view crop for all nine pipelines in each row, using their five-second-input predictions. Outputs are matched with the centre-in-box rule (Table~\ref{tab:matchrule}). A matched, correctly sided wearer hand is flagged for keypoint offset if at least six of its 21 joints deviate from the reference by more than 20\,\% of the reference hand box's longer side. This display rule is identical for every method and does not change the quantitative PCK evaluation. Other colours distinguish wrong-side assignments, outputs on bystanders, and outputs on no hand or a look-alike. Dotted white boxes mark missed wearer hands; thin grey boxes mark reference bystander hands. Frames illustrate selected failures; Tables~\ref{tab:conditions_heat} and~\ref{tab:cond_det} report aggregate frequencies. Row links show the full clips with the same display rule; faces of other people are pixelated.

Figure~\ref{fig:qual_blind} illustrates clips where graders preferred Stereo; the aggregate comparison uses all 600 clips.

\subsection{Detailed condition tables}
\label{app:main_tables}
\begin{table*}[!htbp]
\centering
\caption{\textbf{Detection by condition.} Left view, IoU 0.5; recall, unmatched-output rates and AP50 in \%. No-hands and distractor columns are predictions per image; part.: partly hidden hands. $\dagger$: fewer than 30 sessions, not ranked. Intervals: Tables~\ref{tab:cond_full}--\ref{tab:cond_sub_ci}. Bold/underline: best/second within detectors and pipelines.}
\label{tab:cond_det}
\scriptsize
\setlength{\tabcolsep}{2.2pt}
\begin{adjustbox}{max width=\textwidth}
\begin{tabular}{lcccccccccccccccccccc}
\toprule
\textbf{System} & \multicolumn{6}{c}{\textbf{Presence and ownership}} & \multicolumn{7}{c}{\textbf{Interaction and visibility}} & \multicolumn{7}{c}{\textbf{Appearance and motion}} \\
\cmidrule(lr){2-7} \cmidrule(lr){8-14} \cmidrule(lr){15-21}
 & \multicolumn{1}{c}{\makecell{No hands}} & \multicolumn{2}{c}{\makecell{One wearer\\hand}} & \multicolumn{2}{c}{\makecell{Bystander}} & \multicolumn{1}{c}{\makecell{Hand-like\\distractors}} & \multicolumn{1}{c}{\makecell{Hand--hand\\overlap}} & \multicolumn{2}{c}{\makecell{Hand--object\\occlusion}} & \multicolumn{1}{c}{\makecell{Cut by\\the border}} & \multicolumn{1}{c}{\makecell{Enters\\or leaves}} & \multicolumn{2}{c}{\makecell{Small hands}} & \multicolumn{1}{c}{\makecell{Gloves}} & \multicolumn{1}{c}{\makecell{Low\\light}} & \multicolumn{1}{c}{\makecell{Over-\\exposed}} & \multicolumn{1}{c}{\makecell{Low\\resolution$^\dagger$}} & \multicolumn{1}{c}{\makecell{Walking}} & \multicolumn{1}{c}{\makecell{Fast head\\motion}} & \multicolumn{1}{c}{\makecell{Motion\\blur$^\dagger$}} \\
\cmidrule(lr){2-2} \cmidrule(lr){3-4} \cmidrule(lr){5-6} \cmidrule(lr){7-7} \cmidrule(lr){8-8} \cmidrule(lr){9-10} \cmidrule(lr){11-11} \cmidrule(lr){12-12} \cmidrule(lr){13-14} \cmidrule(lr){15-15} \cmidrule(lr){16-16} \cmidrule(lr){17-17} \cmidrule(lr){18-18} \cmidrule(lr){19-19} \cmidrule(lr){20-20} \cmidrule(lr){21-21}
 & \makecell{FP/img} & \makecell{Rec.} & \makecell{Unm.} & \makecell{AP50} & \makecell{Rec.} & \makecell{False/img} & \makecell{Rec.} & \makecell{Rec.} & \makecell{Rec.\\part.} & \makecell{Rec.} & \makecell{Rec.} & \makecell{AP50} & \makecell{Rec.} & \makecell{Rec.} & \makecell{Rec.} & \makecell{Rec.} & \makecell{Rec.} & \makecell{Rec.} & \makecell{Rec.} & \makecell{Rec.} \\
\midrule
\multicolumn{21}{l}{\textit{Detectors}} \\
RopediaXHand-Detector & \underline{0.02} & \textbf{93.3} & \underline{7.8} & \textbf{82.7} & \textbf{81.5} & \underline{0.06} & \textbf{94.8} & \textbf{94.4} & \textbf{94.4} & \textbf{93.2} & \textbf{91.4} & \textbf{86.8} & \textbf{85.1} & \textbf{93.0} & \textbf{92.4} & \textbf{99.3} & 77.1 & \textbf{92.4} & \textbf{91.7} & 87.3 \\
Hands23 & 0.04 & \underline{88.7} & 23.1 & \underline{65.3} & \underline{78.2} & 0.21 & 84.6 & \underline{87.1} & \underline{85.0} & \underline{89.7} & \underline{84.5} & \underline{55.6} & 68.8 & 83.5 & 81.9 & \underline{97.7} & 66.3 & \underline{84.4} & \underline{85.4} & 78.2 \\
RTMW whole-body & 0.47 & 86.9 & 57.1 & 29.7 & 74.9 & 0.79 & \underline{86.4} & 85.8 & 83.2 & 87.3 & 84.3 & 36.1 & \underline{74.2} & \underline{86.1} & \underline{83.9} & 97.4 & 66.0 & 84.2 & 84.1 & 78.6 \\
WiLoR detector & 0.08 & 75.9 & 31.4 & 49.8 & 67.0 & 0.20 & 79.8 & 82.0 & 78.7 & 83.7 & 78.0 & 31.2 & 54.7 & 59.9 & 72.0 & 95.7 & 52.6 & 80.7 & 75.9 & 56.2 \\
NVIDIA RT-DETR, raw & 0.17 & 70.2 & 29.5 & 56.3 & 60.6 & 0.22 & 70.7 & 75.1 & 70.9 & 76.5 & 68.5 & 19.4 & 30.4 & 55.9 & 65.8 & 92.6 & 48.8 & 68.8 & 69.9 & 51.2 \\
NVIDIA RT-DETR, per-frame mode & 0.17 & 69.4 & 41.1 & 51.4 & 59.0 & 0.21 & 69.7 & 74.1 & 69.9 & 75.4 & 67.4 & 17.2 & 29.3 & 54.6 & 64.7 & 91.7 & 47.3 & 68.0 & 68.7 & 48.8 \\
MediaPipe Hands & \textbf{0.00} & 45.7 & \textbf{2.7} & -- & 37.0 & \textbf{0.02} & 54.1 & 46.6 & 40.5 & 47.2 & 41.2 & -- & 20.7 & 13.8 & 37.8 & 59.9 & 23.8 & 39.3 & 43.4 & 33.0 \\
InterFormer (EgoHOS) & 0.24 & 18.7 & 88.0 & 4.2 & 19.2 & 1.04 & 10.2 & 12.1 & 12.8 & 29.1 & 23.2 & 1.0 & 1.8 & 17.1 & 9.6 & 13.1 & 10.3 & 26.5 & 17.7 & 21.5 \\
\midrule
\multicolumn{21}{l}{\textit{Full pipelines}} \\
RopediaXHand-Stereo & \textbf{0.00} & \underline{89.6} & \textbf{3.4} & -- & \underline{78.5} & \textbf{0.01} & \textbf{93.5} & \textbf{94.6} & \textbf{95.3} & \textbf{91.5} & \textbf{89.5} & -- & \textbf{82.4} & \underline{92.6} & \textbf{92.1} & \textbf{99.4} & 74.7 & \textbf{90.3} & \textbf{90.6} & 83.5 \\
RopediaXHand-Mono & \underline{0.01} & 88.7 & \underline{5.3} & -- & 76.8 & \underline{0.04} & \underline{91.4} & \underline{92.5} & \underline{92.7} & \underline{90.1} & \underline{86.9} & -- & \underline{80.7} & \textbf{92.7} & \underline{91.0} & \underline{98.2} & 74.4 & \underline{89.4} & \underline{88.0} & 80.8 \\
EgoHand-v1 + RT-DETR & 1.83 & 76.3 & 91.3 & -- & 62.7 & 0.82 & 79.8 & 80.4 & 77.4 & 79.2 & 73.3 & -- & 42.9 & 68.0 & 73.7 & 95.3 & 55.2 & 75.2 & 73.5 & 59.5 \\
HaWoR & 0.16 & 76.9 & 18.0 & -- & 53.8 & 0.12 & 76.8 & 79.4 & 77.1 & 78.4 & 72.6 & -- & 51.3 & 57.3 & 68.5 & 93.8 & 49.7 & 77.9 & 71.3 & 55.8 \\
WiLoR & 0.08 & 75.9 & 31.5 & 48.8 & 67.0 & 0.20 & 79.8 & 82.1 & 78.9 & 83.8 & 78.1 & 29.5 & 54.7 & 59.2 & 72.1 & 95.7 & 52.7 & 80.8 & 75.9 & 56.2 \\
HaMeR & 0.11 & 83.1 & 54.0 & 37.2 & 78.0 & 0.39 & 87.6 & 85.6 & 82.9 & 85.7 & 82.6 & \underline{45.8} & 79.4 & 82.0 & 82.1 & 96.2 & 66.0 & 81.9 & 85.2 & 80.7 \\
ACE-Ego-Hand & 0.03 & 60.4 & 39.5 & 22.4 & 44.9 & 0.11 & 56.6 & 65.9 & 62.1 & 70.7 & 66.3 & 24.1 & 49.3 & 62.8 & 62.0 & 84.7 & 41.9 & 71.9 & 62.5 & 62.5 \\
MINT & 0.09 & 76.6 & 30.9 & \underline{56.1} & 63.4 & 0.24 & 82.1 & 75.7 & 75.1 & 75.5 & 66.4 & 43.1 & 54.4 & 66.5 & 70.0 & 83.9 & 59.7 & 65.8 & 67.6 & 58.9 \\
ViDiHand2 & 0.12 & \textbf{90.1} & 21.4 & \textbf{73.3} & \textbf{79.5} & 0.15 & 90.3 & 88.8 & 87.0 & 89.4 & 86.4 & \textbf{71.1} & 77.3 & 75.7 & 88.6 & 97.4 & 70.1 & 86.3 & 87.6 & 84.0 \\
\bottomrule
\end{tabular}
\end{adjustbox}
\end{table*}

\begin{table*}[!htbp]
\centering
\caption{\textbf{Side, temporal and cross-view consistency by condition.} (a) Side error; (b) flips per 100 matched pairs; (c) internal dropouts per matched track; (d) cross-view side agreement; (e) correct side in both views. Left view, IoU 0.5; cross-view columns use jointly matched hands. $\dagger$: fewer than 30 sessions, not ranked. --: unsupported. Bold/underline: best/second within detectors and pipelines.}
\label{tab:cond_cons}
\scriptsize
\setlength{\tabcolsep}{2.2pt}
\begin{adjustbox}{max width=\textwidth}
\begin{tabular}{lcccccccccccccccc}
\toprule
\textbf{System} &  & \multicolumn{3}{c}{\textbf{Presence}} & \multicolumn{5}{c}{\textbf{Interaction and visibility}} & \multicolumn{7}{c}{\textbf{Appearance and motion}} \\
\cmidrule(lr){3-5} \cmidrule(lr){6-10} \cmidrule(lr){11-17}
 & \makecell{All} & \makecell{One wearer\\hand} & \makecell{Bystander} & \makecell{Hand-like\\distractors} & \makecell{Crossing} & \makecell{Hand--hand\\overlap} & \makecell{Hand--object\\occlusion} & \makecell{Cut by\\the border} & \makecell{Enters\\or leaves} & \makecell{Gloves} & \makecell{Low\\light} & \makecell{Over-\\exposed} & \makecell{Low\\resolution$^\dagger$} & \makecell{Walking} & \makecell{Fast head\\motion} & \makecell{Motion\\blur$^\dagger$} \\
\midrule
\multicolumn{17}{l}{\textbf{(a) Side error on matched wearer hands (\%) $\downarrow$}} \\
\midrule
\multicolumn{17}{l}{\textit{Detectors}} \\
RopediaXHand-Detector & \textbf{1.7} & \textbf{4.5} & 7.8 & \textbf{1.4} & \textbf{1.7} & \textbf{1.8} & \textbf{0.6} & \textbf{1.8} & \textbf{2.4} & \textbf{0.4} & \textbf{0.5} & \textbf{0.0} & 4.6 & \textbf{0.9} & \underline{3.9} & 6.1 \\
Hands23 & 7.4 & 10.2 & 15.6 & 6.0 & 11.6 & 9.5 & 4.6 & 6.4 & 6.8 & 7.7 & 6.5 & 4.4 & 11.5 & 4.1 & 8.8 & 8.9 \\
RTMW whole-body & \underline{2.4} & 6.4 & \textbf{5.4} & \underline{3.1} & \underline{1.8} & \underline{2.1} & \underline{1.5} & \underline{2.2} & \underline{2.7} & 3.3 & 2.1 & 0.8 & 5.7 & 2.7 & \textbf{3.8} & 5.3 \\
WiLoR detector & 5.1 & \underline{6.3} & \underline{6.7} & 7.2 & 5.7 & 4.4 & 4.0 & 4.3 & 4.9 & 11.3 & 9.6 & 2.4 & 13.9 & 4.0 & 4.7 & 6.8 \\
NVIDIA RT-DETR, raw & 22.4 & 31.5 & 22.9 & 19.4 & 23.4 & 19.8 & 20.6 & 23.7 & 24.6 & 21.5 & 31.4 & 23.2 & 16.7 & 18.7 & 22.5 & 26.7 \\
NVIDIA RT-DETR, per-frame mode & 22.1 & 31.4 & 22.5 & 19.2 & 23.1 & 19.5 & 20.3 & 23.4 & 24.3 & 21.3 & 31.3 & 23.1 & 16.4 & 18.5 & 22.3 & 25.5 \\
MediaPipe Hands & 14.4 & 12.9 & 16.8 & 14.2 & 12.3 & 19.6 & 16.1 & 12.4 & 13.3 & 18.1 & 10.3 & 11.1 & 21.6 & 16.7 & 16.6 & 18.4 \\
InterFormer (EgoHOS) & 3.3 & 9.2 & 8.4 & 3.7 & 9.1 & 4.5 & 1.6 & 3.7 & 2.9 & \underline{0.8} & \underline{1.8} & \underline{0.1} & 27.3 & \underline{2.4} & 4.0 & 3.3 \\
\midrule
\multicolumn{17}{l}{\textit{Full pipelines}} \\
RopediaXHand-Stereo & \textbf{0.3} & 1.1 & 1.1 & \underline{0.2} & \textbf{0.3} & \textbf{0.4} & \textbf{0.1} & \textbf{0.3} & \underline{0.3} & \textbf{0.1} & 0.2 & \textbf{0.0} & 0.9 & \textbf{0.1} & 0.7 & 1.5 \\
RopediaXHand-Mono & \underline{0.4} & 0.8 & 1.5 & 0.3 & 0.7 & \underline{0.8} & \textbf{0.1} & \underline{0.5} & 0.4 & \underline{0.2} & 0.2 & \textbf{0.0} & 1.5 & 0.4 & 0.7 & 2.3 \\
EgoHand-v1 + RT-DETR & 8.8 & 24.5 & 17.1 & 5.5 & 19.8 & 8.5 & 5.4 & 9.0 & 8.5 & 3.5 & 4.1 & 1.0 & 9.3 & 4.8 & 10.0 & 24.5 \\
HaWoR & 2.3 & 3.1 & 3.2 & 4.7 & 2.8 & 3.7 & 1.5 & 1.1 & 2.0 & 7.4 & 3.6 & \underline{0.7} & 8.1 & 2.4 & 2.4 & 2.4 \\
WiLoR & 5.0 & 6.3 & 6.7 & 7.2 & 5.7 & 4.4 & 4.0 & 4.3 & 5.0 & 10.9 & 9.5 & 2.3 & 13.7 & 4.0 & 4.6 & 6.7 \\
HaMeR & 3.3 & 12.1 & 6.1 & 3.4 & 2.8 & 3.6 & 1.8 & 3.3 & 4.3 & 2.1 & 2.6 & 3.6 & 2.8 & 2.6 & 3.7 & 4.5 \\
ACE-Ego-Hand & 0.6 & \textbf{0.2} & \underline{0.8} & \underline{0.2} & 1.1 & 4.2 & \underline{0.3} & \textbf{0.3} & \underline{0.3} & 0.3 & \underline{0.1} & \textbf{0.0} & 1.5 & 0.4 & \textbf{0.1} & 0.0 \\
MINT & 0.5 & \underline{0.6} & 1.1 & \underline{0.2} & 0.9 & 1.8 & \textbf{0.1} & \textbf{0.3} & 0.4 & 0.9 & 0.3 & \textbf{0.0} & 0.7 & 0.7 & \underline{0.2} & 0.0 \\
ViDiHand2 & \textbf{0.3} & 0.7 & \textbf{0.6} & \textbf{0.1} & \underline{0.6} & 1.6 & \textbf{0.1} & \textbf{0.3} & \textbf{0.2} & \textbf{0.1} & \textbf{0.0} & \textbf{0.0} & 0.1 & \underline{0.2} & \underline{0.2} & 0.1 \\
\midrule
\multicolumn{17}{l}{\textbf{(b) Side flips per 100 successive matched observations $\downarrow$}} \\
\midrule
\multicolumn{17}{l}{\textit{Detectors}} \\
RopediaXHand-Detector & \underline{1.00} & \underline{2.36} & 4.09 & \textbf{0.95} & \textbf{1.34} & \underline{1.63} & \textbf{0.37} & \underline{0.88} & \underline{1.27} & \underline{0.34} & \underline{0.42} & \textbf{0.06} & 1.79 & \textbf{0.67} & \underline{1.90} & 2.19 \\
Hands23 & 3.61 & 4.43 & 6.76 & 3.38 & 4.96 & 4.89 & 2.63 & 3.11 & 3.98 & 3.90 & 3.70 & 2.84 & 5.67 & 2.61 & 4.53 & 5.92 \\
RTMW whole-body & 1.78 & 3.94 & \underline{3.13} & 2.00 & \underline{1.48} & 1.87 & 1.25 & 1.60 & 2.25 & 2.69 & 1.96 & \underline{0.81} & 4.08 & 2.22 & 2.55 & 2.97 \\
WiLoR detector & 3.16 & 3.76 & 3.91 & 4.11 & 3.46 & 3.46 & 2.40 & 2.91 & 3.34 & 5.82 & 5.77 & 1.86 & 5.79 & 2.76 & 3.46 & 3.12 \\
NVIDIA RT-DETR, raw & 8.84 & 9.96 & 9.06 & 8.76 & 9.04 & 9.16 & 8.08 & 8.79 & 10.00 & 10.56 & 13.91 & 8.44 & 7.43 & 8.57 & 10.16 & 14.23 \\
NVIDIA RT-DETR, per-frame mode & 8.63 & 9.96 & 8.77 & 8.60 & 8.78 & 9.02 & 7.83 & 8.56 & 9.80 & 10.21 & 13.55 & 8.52 & 7.04 & 8.30 & 10.13 & 14.56 \\
MediaPipe Hands & 8.40 & 8.06 & 9.27 & 8.93 & 7.40 & 10.07 & 9.00 & 8.17 & 8.80 & 13.14 & 7.22 & 7.63 & 12.99 & 9.55 & 9.55 & 11.69 \\
InterFormer (EgoHOS) & \textbf{0.75} & \textbf{1.55} & \textbf{1.75} & \underline{1.23} & 1.97 & \textbf{1.36} & \underline{0.43} & \textbf{0.58} & \textbf{0.81} & \textbf{0.23} & \textbf{0.21} & \textbf{0.06} & 3.11 & \underline{0.74} & \textbf{1.16} & 1.05 \\
\midrule
\multicolumn{17}{l}{\textit{Full pipelines}} \\
RopediaXHand-Stereo & \textbf{0.07} & 0.17 & \underline{0.21} & \textbf{0.02} & \textbf{0.16} & \textbf{0.26} & \textbf{0.02} & \textbf{0.04} & \textbf{0.06} & \underline{0.08} & \underline{0.03} & \textbf{0.00} & 0.06 & \textbf{0.02} & 0.16 & 0.00 \\
RopediaXHand-Mono & \underline{0.18} & 0.17 & 0.47 & 0.18 & 0.43 & \underline{0.60} & 0.09 & 0.10 & 0.16 & 0.15 & 0.09 & \underline{0.01} & 0.17 & 0.15 & 0.21 & 0.26 \\
EgoHand-v1 + RT-DETR & 1.76 & 4.54 & 2.50 & 1.67 & 3.60 & 2.33 & 1.11 & 1.39 & 2.00 & 1.34 & 1.51 & 0.32 & 3.00 & 1.56 & 2.20 & 4.85 \\
HaWoR & 0.54 & 0.73 & 0.60 & 0.85 & 0.65 & 1.07 & 0.36 & 0.34 & 0.66 & 1.30 & 0.92 & 0.18 & 1.27 & 0.74 & 0.67 & 0.84 \\
WiLoR & 3.09 & 3.61 & 3.90 & 4.23 & 3.42 & 3.40 & 2.34 & 2.83 & 3.30 & 5.73 & 5.44 & 1.77 & 5.14 & 2.75 & 3.29 & 2.96 \\
HaMeR & 2.91 & 9.25 & 4.82 & 2.94 & 2.68 & 3.17 & 1.71 & 3.04 & 4.05 & 2.22 & 2.65 & 2.51 & 3.13 & 2.43 & 3.68 & 4.53 \\
ACE-Ego-Hand & 0.28 & \textbf{0.04} & 0.28 & \underline{0.16} & 0.54 & 1.89 & 0.19 & 0.10 & 0.16 & 0.18 & 0.09 & \textbf{0.00} & 0.45 & 0.27 & \textbf{0.06} & 0.00 \\
MINT & 0.29 & 0.14 & 0.46 & 0.18 & 0.67 & 1.31 & 0.09 & 0.14 & 0.20 & 0.57 & 0.13 & \textbf{0.00} & 0.49 & 0.20 & 0.17 & 0.00 \\
ViDiHand2 & \underline{0.18} & \underline{0.06} & \textbf{0.20} & \textbf{0.02} & \underline{0.40} & 1.08 & \underline{0.06} & \underline{0.06} & \underline{0.12} & \textbf{0.06} & \textbf{0.02} & \textbf{0.00} & 0.18 & \underline{0.08} & \underline{0.10} & 0.10 \\
\bottomrule
\end{tabular}
\end{adjustbox}
\end{table*}
\begin{table*}[!htbp]
\ContinuedFloat
\centering
\caption{\textbf{Side, temporal and view consistency by hard condition (continued).} Columns and conventions as in part one.}
\scriptsize
\setlength{\tabcolsep}{2.2pt}
\begin{adjustbox}{max width=\textwidth}
\begin{tabular}{lcccccccccccccccc}
\toprule
\textbf{System} &  & \multicolumn{3}{c}{\textbf{Presence}} & \multicolumn{5}{c}{\textbf{Interaction and visibility}} & \multicolumn{7}{c}{\textbf{Appearance and motion}} \\
\cmidrule(lr){3-5} \cmidrule(lr){6-10} \cmidrule(lr){11-17}
 & \makecell{All} & \makecell{One wearer\\hand} & \makecell{Bystander} & \makecell{Hand-like\\distractors} & \makecell{Crossing} & \makecell{Hand--hand\\overlap} & \makecell{Hand--object\\occlusion} & \makecell{Cut by\\the border} & \makecell{Enters\\or leaves} & \makecell{Gloves} & \makecell{Low\\light} & \makecell{Over-\\exposed} & \makecell{Low\\resolution$^\dagger$} & \makecell{Walking} & \makecell{Fast head\\motion} & \makecell{Motion\\blur$^\dagger$} \\
\midrule
\multicolumn{17}{l}{\textbf{(c) Dropouts per track $\downarrow$}} \\
\midrule
\multicolumn{17}{l}{\textit{Detectors}} \\
RopediaXHand-Detector & \textbf{0.48} & \textbf{0.34} & \textbf{0.75} & \textbf{0.43} & \textbf{0.66} & \textbf{0.68} & \textbf{0.52} & \textbf{0.39} & \textbf{0.47} & \textbf{0.63} & \textbf{0.58} & \textbf{0.15} & 0.83 & \textbf{0.32} & \textbf{0.51} & 0.36 \\
Hands23 & 1.25 & \underline{0.90} & 1.33 & 1.29 & 1.72 & 2.30 & \underline{1.34} & \underline{0.96} & \underline{1.10} & 1.75 & 1.65 & \underline{0.46} & 1.35 & \underline{0.99} & 1.29 & 1.23 \\
RTMW whole-body & 1.77 & 1.23 & 1.79 & 1.41 & 2.33 & 2.54 & 2.41 & 1.46 & 1.42 & 2.38 & 2.11 & 0.91 & 2.10 & 1.27 & 1.63 & 1.00 \\
WiLoR detector & 2.05 & 2.39 & 2.40 & 1.60 & 2.48 & 3.16 & 1.98 & 1.56 & 1.70 & 3.46 & 2.04 & 0.80 & 2.14 & 1.38 & 2.23 & 2.22 \\
NVIDIA RT-DETR, raw & 2.37 & 2.27 & 2.22 & 2.10 & 2.91 & 3.47 & 2.47 & 2.02 & 2.07 & 3.93 & 2.38 & 1.58 & 2.39 & 1.88 & 2.16 & 2.52 \\
NVIDIA RT-DETR, per-frame mode & 2.65 & 2.42 & 2.47 & 2.30 & 3.23 & 3.87 & 2.80 & 2.38 & 2.28 & 4.27 & 2.84 & 1.96 & 2.71 & 2.00 & 2.39 & 2.68 \\
MediaPipe Hands & 3.71 & 3.09 & 2.90 & 3.34 & 4.05 & 4.51 & 4.41 & 3.66 & 3.01 & 4.32 & 3.66 & 5.04 & 3.45 & 3.10 & 3.46 & 2.09 \\
InterFormer (EgoHOS) & \underline{1.24} & 1.12 & \underline{1.20} & \underline{1.06} & \underline{1.68} & \underline{1.62} & 1.44 & 1.44 & 1.17 & \underline{1.66} & \underline{1.11} & 1.16 & 1.08 & 1.00 & \underline{1.16} & 1.24 \\
\midrule
\multicolumn{17}{l}{\textit{Full pipelines}} \\
RopediaXHand-Stereo & \textbf{0.37} & \textbf{0.43} & \textbf{0.62} & \textbf{0.34} & \textbf{0.43} & \textbf{0.54} & \textbf{0.36} & \textbf{0.35} & \textbf{0.41} & \textbf{0.43} & \textbf{0.38} & \textbf{0.10} & 0.81 & \textbf{0.32} & \textbf{0.48} & 0.43 \\
RopediaXHand-Mono & \underline{0.67} & 0.66 & 0.89 & \underline{0.66} & \underline{0.88} & \underline{0.85} & \underline{0.78} & \underline{0.58} & \underline{0.71} & \underline{0.57} & \underline{0.76} & \underline{0.25} & 1.00 & \underline{0.55} & \underline{0.73} & 0.68 \\
EgoHand-v1 + RT-DETR & 1.62 & 1.51 & 1.54 & 1.32 & 2.88 & 2.19 & 1.75 & 1.53 & 1.44 & 1.92 & 1.47 & 0.67 & 1.70 & 1.18 & 1.59 & 1.46 \\
HaWoR & 1.77 & 1.25 & 1.27 & 1.61 & 2.12 & 2.40 & 1.92 & 1.58 & 1.50 & 3.71 & 2.48 & 1.18 & 2.10 & 1.26 & 1.58 & 1.60 \\
WiLoR & 2.04 & 2.36 & 2.39 & 1.54 & 2.46 & 3.14 & 1.96 & 1.53 & 1.68 & 3.55 & 2.01 & 0.76 & 2.14 & 1.39 & 2.21 & 2.22 \\
HaMeR & 1.73 & 1.22 & 1.59 & 1.42 & 2.07 & 2.24 & 2.20 & 1.57 & 1.52 & 2.63 & 2.21 & 1.04 & 2.05 & 1.34 & 1.53 & 0.82 \\
ACE-Ego-Hand & 3.07 & 2.32 & 2.30 & 2.79 & 4.06 & 3.87 & 3.60 & 2.87 & 2.49 & 3.99 & 3.40 & 3.23 & 2.77 & 2.18 & 2.63 & 2.24 \\
MINT & 1.77 & 1.39 & 1.57 & 1.81 & 2.16 & 2.00 & 1.97 & 1.65 & 1.76 & 2.19 & 1.86 & 1.60 & 1.54 & 1.71 & 1.81 & 1.74 \\
ViDiHand2 & 0.93 & \underline{0.46} & \underline{0.84} & 0.85 & 1.18 & 1.16 & 1.30 & 0.82 & 0.89 & 1.58 & 1.01 & 0.51 & 1.39 & 0.83 & 0.83 & 0.58 \\
\midrule
\multicolumn{17}{l}{\textbf{(d) Predicted sides agree across the two views (\%) $\uparrow$}} \\
\midrule
\multicolumn{17}{l}{\textit{Detectors}} \\
RopediaXHand-Detector & \textbf{98.0} & \textbf{93.8} & 91.7 & \textbf{98.3} & \underline{97.6} & \underline{97.1} & \textbf{99.2} & \textbf{97.9} & \textbf{97.4} & \textbf{99.4} & \textbf{99.2} & \textbf{99.9} & 96.2 & \textbf{98.7} & \underline{96.1} & 96.1 \\
Hands23 & 93.6 & 90.9 & 87.2 & 95.0 & 91.0 & 91.2 & 95.6 & 94.4 & 93.7 & 94.1 & 94.3 & 95.1 & 90.6 & 96.3 & 92.3 & 90.7 \\
RTMW whole-body & \underline{97.3} & 93.3 & \textbf{95.2} & \underline{97.6} & \textbf{97.9} & \textbf{97.5} & \underline{98.3} & \textbf{97.9} & \underline{97.0} & \underline{94.5} & \underline{97.6} & \underline{99.0} & 95.9 & \underline{97.5} & \textbf{96.3} & 96.8 \\
WiLoR detector & 95.5 & \underline{93.7} & \underline{94.4} & 94.5 & 94.8 & 95.2 & 96.5 & \underline{95.9} & 95.7 & 92.6 & 91.4 & 97.4 & 90.7 & 96.6 & 95.8 & 94.1 \\
NVIDIA RT-DETR, raw & 42.9 & 57.9 & 42.5 & 41.9 & 44.9 & 38.2 & 39.8 & 45.9 & 44.7 & 42.8 & 52.7 & 43.7 & 35.5 & 39.0 & 40.5 & 40.9 \\
NVIDIA RT-DETR, per-frame mode & 42.8 & 57.9 & 42.1 & 41.8 & 44.8 & 38.0 & 39.7 & 45.9 & 44.5 & 42.5 & 52.8 & 43.5 & 35.1 & 38.8 & 40.1 & 40.7 \\
MediaPipe Hands & 87.3 & 86.3 & 84.8 & 87.7 & 88.7 & 84.1 & 86.2 & 88.0 & 88.1 & 83.9 & 89.8 & 89.7 & 85.6 & 86.2 & 86.3 & 81.3 \\
\multicolumn{17}{l}{\textit{Full pipelines}} \\
RopediaXHand-Stereo & \textbf{99.9} & \textbf{100.0} & \textbf{99.8} & \textbf{100.0} & \textbf{99.7} & \textbf{99.1} & \textbf{99.9} & \textbf{99.9} & \textbf{99.9} & \textbf{99.9} & \textbf{100.0} & \textbf{100.0} & 99.9 & \textbf{99.9} & \textbf{99.9} & 99.9 \\
RopediaXHand-Mono & 99.4 & 99.0 & 98.3 & 99.6 & 98.9 & \underline{98.2} & \underline{99.8} & 99.4 & 99.4 & 99.6 & 99.8 & \textbf{100.0} & 98.9 & 99.7 & 99.0 & 98.5 \\
EgoHand-v1 + RT-DETR & 93.2 & 73.4 & 87.0 & 94.6 & 89.1 & 93.0 & 96.3 & 94.0 & 92.2 & 95.7 & 94.8 & 98.2 & 90.5 & 95.5 & 91.5 & 80.1 \\
HaWoR & 98.2 & 96.8 & 97.7 & 97.5 & 96.9 & 96.3 & 98.9 & 98.8 & 98.5 & 95.8 & 97.6 & \underline{99.4} & 93.1 & 98.9 & 97.8 & 97.1 \\
WiLoR & 95.6 & 93.8 & 94.4 & 94.5 & 94.8 & 95.2 & 96.6 & 95.9 & 95.7 & 92.8 & 91.5 & 97.5 & 90.6 & 96.5 & 96.0 & 94.2 \\
HaMeR & 95.5 & 84.6 & 92.3 & 95.9 & 96.3 & 95.2 & 97.3 & 95.2 & 94.2 & 96.8 & 95.9 & 95.0 & 95.7 & 96.6 & 94.6 & 93.2 \\
ACE-Ego-Hand & 99.4 & \underline{99.3} & \underline{99.2} & 99.7 & \underline{99.3} & 96.3 & 99.7 & \underline{99.8} & \underline{99.6} & \underline{99.8} & \underline{99.9} & \textbf{100.0} & 99.4 & 99.7 & \textbf{99.9} & 100.0 \\
MINT & 99.4 & 98.8 & 98.9 & 99.8 & 98.8 & 97.8 & \underline{99.8} & 99.4 & 99.4 & 99.1 & 99.5 & \textbf{100.0} & 97.5 & 99.6 & 99.7 & 100.0 \\
ViDiHand2 & \underline{99.6} & 99.2 & \underline{99.2} & \underline{99.9} & 99.2 & 98.1 & \underline{99.8} & 99.7 & \underline{99.6} & \textbf{99.9} & \textbf{100.0} & \textbf{100.0} & 99.7 & \underline{99.8} & \underline{99.8} & 99.9 \\
\midrule
\multicolumn{17}{l}{\textbf{(e) Side correct in both views (\%) $\uparrow$}} \\
\midrule
\multicolumn{17}{l}{\textit{Detectors}} \\
RopediaXHand-Detector & \textbf{97.5} & \textbf{92.5} & 89.3 & \textbf{97.8} & \underline{97.2} & \underline{96.7} & \textbf{99.1} & \textbf{97.6} & \textbf{96.8} & \textbf{99.4} & \textbf{99.0} & \textbf{99.9} & 94.5 & \textbf{98.6} & \underline{95.0} & 95.4 \\
Hands23 & 90.4 & 86.1 & 79.7 & 92.4 & 85.4 & 87.2 & 93.8 & 91.6 & 91.2 & 90.5 & 92.0 & 93.8 & 85.7 & 95.0 & 88.7 & 87.0 \\
RTMW whole-body & \underline{96.7} & 91.0 & \textbf{93.4} & \underline{96.4} & \textbf{97.5} & \textbf{97.0} & \underline{98.0} & \underline{97.3} & \underline{96.4} & \underline{93.6} & \underline{97.1} & \underline{98.8} & 95.1 & \underline{96.9} & \textbf{95.2} & 93.8 \\
WiLoR detector & 94.0 & \underline{92.0} & \underline{92.6} & 92.0 & 93.0 & 94.2 & 95.1 & 94.6 & 94.1 & 88.9 & 88.3 & 96.7 & 85.2 & 95.5 & 94.5 & 92.6 \\
NVIDIA RT-DETR, raw & 23.6 & 30.9 & 25.0 & 25.3 & 25.9 & 21.9 & 21.3 & 26.7 & 24.3 & 23.1 & 29.4 & 21.2 & 24.5 & 22.5 & 21.6 & 20.2 \\
NVIDIA RT-DETR, per-frame mode & 23.5 & 30.9 & 24.9 & 25.2 & 25.8 & 21.8 & 21.1 & 26.7 & 24.2 & 22.9 & 29.4 & 21.0 & 24.8 & 22.5 & 21.2 & 20.6 \\
MediaPipe Hands & 81.5 & 82.5 & 78.9 & 82.3 & 83.7 & 75.9 & 79.8 & 83.8 & 82.8 & 77.2 & 85.6 & 85.1 & 77.5 & 77.9 & 78.7 & 76.4 \\
\multicolumn{17}{l}{\textit{Full pipelines}} \\
RopediaXHand-Stereo & \textbf{99.7} & \textbf{99.5} & \textbf{99.3} & \textbf{99.9} & \textbf{99.6} & \textbf{99.0} & \textbf{99.9} & \textbf{99.8} & \textbf{99.8} & \underline{99.8} & \textbf{100.0} & \textbf{100.0} & 99.9 & \textbf{99.9} & \underline{99.7} & 99.9 \\
RopediaXHand-Mono & 99.4 & 99.0 & 98.2 & 99.6 & 98.9 & \underline{98.1} & \underline{99.8} & 99.4 & 99.4 & 99.6 & 99.8 & \textbf{100.0} & 98.8 & 99.7 & 99.0 & 98.5 \\
EgoHand-v1 + RT-DETR & 88.9 & 59.4 & 78.4 & 92.3 & 79.3 & 89.5 & 93.7 & 89.4 & 88.5 & 95.0 & 93.4 & 97.5 & 89.3 & 93.7 & 86.4 & 66.2 \\
HaWoR & 97.7 & 96.0 & 96.8 & 96.0 & 96.4 & 95.4 & 98.6 & 98.7 & 98.0 & 94.5 & 97.2 & \underline{99.3} & 92.5 & 98.4 & 97.4 & 95.5 \\
WiLoR & 94.1 & 92.0 & 92.6 & 92.0 & 93.0 & 94.2 & 95.2 & 94.6 & 94.1 & 89.3 & 88.5 & 96.7 & 85.5 & 95.4 & 94.7 & 92.7 \\
HaMeR & 94.5 & 80.1 & 90.3 & 94.9 & 95.3 & 94.1 & 96.8 & 94.4 & 93.0 & 96.1 & 95.3 & 94.1 & 95.1 & 95.9 & 93.6 & 92.0 \\
ACE-Ego-Hand & 99.3 & \underline{99.2} & 98.9 & 99.6 & 99.0 & 95.2 & 99.6 & \underline{99.7} & 99.5 & 99.6 & \underline{99.9} & \textbf{100.0} & 99.1 & 99.6 & \textbf{99.8} & 100.0 \\
MINT & 99.3 & 98.8 & 98.7 & \underline{99.8} & 98.7 & 97.3 & 99.7 & 99.4 & 99.3 & 99.0 & 99.5 & \textbf{100.0} & 97.5 & 99.6 & \underline{99.7} & 100.0 \\
ViDiHand2 & \underline{99.5} & \underline{99.2} & \underline{99.0} & \textbf{99.9} & \underline{99.1} & 97.5 & \underline{99.8} & \underline{99.7} & \underline{99.6} & \textbf{99.9} & \textbf{100.0} & \textbf{100.0} & 99.7 & \underline{99.8} & \underline{99.7} & 99.9 \\
\bottomrule
\end{tabular}
\end{adjustbox}
\end{table*}

\subsection{Public 2D benchmark details}
\label{app:public2d_details}

\runin{Test populations.} The Hands23-EPIC~\cite{cheng2023hands23} and HInt~\cite{pavlakos2024hamer} comparisons use images from videos held out from our training: 5{,}332 Hands23-EPIC images, 1{,}387 HInt-EPIC items and 1{,}056 HInt-Ego4D items. Every detector is scored on the same items. HInt has one annotated target hand per item; other hands are not exhaustively labelled, so we report only target-hand recall. EgoDaily~\cite{cruz2019egodaily} uses the released test split of 9{,}969 images from ten videos and two subjects. All reported EgoDaily test videos are held out from our training.

\runin{Scoring.} AP50 uses confidence-ordered greedy matching and 101-point interpolation. Operating-point recall and precision use one-to-one Hungarian matching at IoU~0.5, with recorded default or adapter-fixed thresholds. EgoHandBench~\cite{wang2026vidihand2} results use the unweighted mean of its six datasets with training splits. Its official detection rule requires nonzero overlap with a dilated projected-joint reference box and matching handedness, and counts false positives as well as misses. The alternative IoU~0.5 rule uses tight projected-joint boxes and matches independently of side; side error is assessed separately.

\subsubsection{EgoDaily activities}
The release's activity names refer to what the camera wearer is doing: cycling, eating, preparing food, interacting with office objects, or running. Office-object interactions include typing on a keyboard, writing in a notebook and using a stapler; running recordings are captured while the wearer runs along outdoor routes. Table~\ref{tab:egodaily_activities} reports every activity. Each activity contains two source videos.

\begin{table*}[!htbp]
\centering
\caption{\textbf{EgoDaily detection by the camera wearer's activity (AP50).} Released test split, IoU~0.5, with two videos per activity. The columns correspond to the release labels biking, eating, kitchen, office and running. --: no confidence output. Bold and underline mark the best and second-best values per column.}
\label{tab:egodaily_activities}
\scriptsize
\setlength{\tabcolsep}{3pt}
\begin{adjustbox}{max width=\textwidth}
\begin{tabular}{lccccc}
\toprule
\textbf{System} & Cycling & Eating & \makecell{Preparing\\food} & \makecell{Typing, writing and\\other office-object tasks} & Running \\
\midrule
RopediaXHand-Detector & \textbf{98.8} & 94.5 & \textbf{98.9} & \textbf{98.9} & \textbf{83.5} \\
Hands23 & 89.3 & \textbf{97.8} & \underline{98.8} & \textbf{98.9} & 31.2 \\
WiLoR detector & \underline{91.6} & \underline{96.8} & 98.7 & \textbf{98.9} & \underline{56.6} \\
RTMW whole-body & 82.2 & 94.1 & 84.9 & \underline{98.8} & 51.3 \\
NVIDIA RT-DETR, raw & 24.5 & 91.9 & 91.6 & 98.1 & 11.1 \\
MediaPipe Hands & -- & -- & -- & -- & -- \\
\bottomrule
\end{tabular}
\end{adjustbox}
\end{table*}

\subsection{Full results}
\label{app:percat}

\begin{table*}[!htbp]
\centering
\caption{\textbf{Wearer recall by condition (\%).} Left view, IoU 0.5; brackets: 95\,\% session-bootstrap intervals. Conditions overlap. Small hands uses the per-box Xperience-10M subset. Bold/underline: best/second within detectors and pipelines.}
\label{tab:cond_full}
\tiny
\setlength{\tabcolsep}{1.5pt}
\resizebox{\textwidth}{!}{%
\begin{tabular}{lcccccccccccccc}
\toprule
\textbf{System} & \makecell{All} & \makecell{No\\hands} & \makecell{One wearer\\hand} & \makecell{Bystander} & \makecell{Hand-like\\distractors} & \makecell{Crossing} & \makecell{Hand-hand\\overlap} & \makecell{Hand-object\\occlusion} & \makecell{Frame\\boundary} & \makecell{Small\\hands} & \makecell{Gloves} & \makecell{Low image\\quality} & \makecell{Walking} & \makecell{Fast head/\\blur} \\
\textit{clips / sessions} & 3600 / 1078 & 221 / 117 & 347 / 173 & 751 / 164 & 210 / 168 & 295 / 236 & 333 / 173 & 782 / 558 & 1328 / 625 & 1507 / 79 & 200 / 100 & 346 / 229 & 404 / 276 & 203 / 131 \\
\midrule
RopediaXHand-Detector & \textbf{93.4}\,{\tiny[93,94]} & -- & \textbf{93.3}\,{\tiny[91,95]} & \textbf{81.5}\,{\tiny[79,84]} & \textbf{91.3}\,{\tiny[89,94]} & \textbf{95.2}\,{\tiny[94,96]} & \textbf{94.8}\,{\tiny[93,96]} & \textbf{94.4}\,{\tiny[93,95]} & \textbf{92.5}\,{\tiny[91,94]} & \textbf{85.1}\,{\tiny[82,88]} & \textbf{93.0}\,{\tiny[90,95]} & \textbf{94.8}\,{\tiny[93,96]} & \textbf{92.4}\,{\tiny[90,95]} & \textbf{91.4}\,{\tiny[89,94]} \\
Hands23 & \underline{86.8}\,{\tiny[86,88]} & -- & \underline{88.7}\,{\tiny[86,91]} & \underline{78.2}\,{\tiny[75,81]} & 82.0\,{\tiny[79,85]} & 85.6\,{\tiny[84,88]} & 84.6\,{\tiny[83,86]} & \underline{87.1}\,{\tiny[86,88]} & \underline{86.8}\,{\tiny[85,88]} & 68.8\,{\tiny[65,72]} & 83.5\,{\tiny[79,87]} & 88.6\,{\tiny[86,91]} & \underline{84.4}\,{\tiny[81,87]} & \underline{85.0}\,{\tiny[82,88]} \\
RTMW whole-body & 86.6\,{\tiny[86,88]} & -- & 86.9\,{\tiny[85,89]} & 74.9\,{\tiny[72,77]} & \underline{85.6}\,{\tiny[83,88]} & \underline{87.4}\,{\tiny[86,89]} & \underline{86.4}\,{\tiny[85,88]} & 85.8\,{\tiny[85,87]} & 85.8\,{\tiny[84,87]} & \underline{74.2}\,{\tiny[72,77]} & \underline{86.1}\,{\tiny[84,89]} & \underline{89.3}\,{\tiny[87,92]} & 84.2\,{\tiny[81,87]} & 83.7\,{\tiny[81,86]} \\
WiLoR detector & 79.3\,{\tiny[78,81]} & -- & 75.9\,{\tiny[72,79]} & 67.0\,{\tiny[64,70]} & 78.9\,{\tiny[75,83]} & 81.3\,{\tiny[79,84]} & 79.8\,{\tiny[77,83]} & 82.0\,{\tiny[80,84]} & 80.6\,{\tiny[78,83]} & 54.7\,{\tiny[51,59]} & 59.9\,{\tiny[53,67]} & 82.2\,{\tiny[78,86]} & 80.7\,{\tiny[77,85]} & 75.1\,{\tiny[71,79]} \\
NVIDIA RT-DETR, raw & 72.0\,{\tiny[70,74]} & -- & 70.2\,{\tiny[67,74]} & 60.6\,{\tiny[56,64]} & 68.2\,{\tiny[64,73]} & 72.4\,{\tiny[70,75]} & 70.7\,{\tiny[68,74]} & 75.1\,{\tiny[73,77]} & 72.0\,{\tiny[70,74]} & 30.4\,{\tiny[27,34]} & 55.9\,{\tiny[49,63]} & 77.4\,{\tiny[74,81]} & 68.8\,{\tiny[65,73]} & 69.3\,{\tiny[65,73]} \\
NVIDIA RT-DETR, per-frame mode & 71.0\,{\tiny[69,73]} & -- & 69.4\,{\tiny[66,73]} & 59.0\,{\tiny[55,63]} & 67.3\,{\tiny[63,72]} & 71.5\,{\tiny[69,75]} & 69.7\,{\tiny[67,73]} & 74.1\,{\tiny[72,76]} & 70.9\,{\tiny[69,73]} & 29.3\,{\tiny[26,33]} & 54.6\,{\tiny[48,61]} & 76.4\,{\tiny[73,80]} & 68.0\,{\tiny[64,72]} & 68.0\,{\tiny[64,72]} \\
MediaPipe Hands & 45.7\,{\tiny[44,47]} & -- & 45.7\,{\tiny[42,49]} & 37.0\,{\tiny[34,40]} & 42.2\,{\tiny[38,47]} & 53.6\,{\tiny[51,56]} & 54.1\,{\tiny[51,57]} & 46.6\,{\tiny[44,49]} & 44.0\,{\tiny[42,46]} & 20.7\,{\tiny[18,24]} & 13.8\,{\tiny[10,19]} & 47.2\,{\tiny[44,51]} & 39.3\,{\tiny[35,43]} & 43.0\,{\tiny[39,47]} \\
InterFormer (EgoHOS) & 15.2\,{\tiny[14,16]} & -- & 18.7\,{\tiny[16,22]} & 19.2\,{\tiny[17,21]} & 13.5\,{\tiny[11,16]} & 9.4\,{\tiny[8,11]} & 10.2\,{\tiny[8,12]} & 12.1\,{\tiny[11,14]} & 24.4\,{\tiny[23,26]} & 1.8\,{\tiny[1,2]} & 17.1\,{\tiny[12,22]} & 11.4\,{\tiny[10,13]} & 26.5\,{\tiny[23,30]} & 17.7\,{\tiny[15,20]} \\
RopediaXHand-Stereo & \textbf{92.5}\,{\tiny[91,94]} & -- & \underline{89.6}\,{\tiny[87,92]} & \underline{78.5}\,{\tiny[76,81]} & \textbf{89.3}\,{\tiny[86,92]} & \textbf{94.4}\,{\tiny[93,96]} & \textbf{93.5}\,{\tiny[92,95]} & \textbf{94.6}\,{\tiny[94,96]} & \textbf{90.7}\,{\tiny[89,92]} & \textbf{82.4}\,{\tiny[79,85]} & \underline{92.6}\,{\tiny[90,95]} & \textbf{94.6}\,{\tiny[93,96]} & \textbf{90.3}\,{\tiny[87,93]} & \textbf{90.2}\,{\tiny[87,93]} \\
RopediaXHand-Mono & \underline{90.4}\,{\tiny[89,91]} & -- & 88.7\,{\tiny[86,91]} & 76.8\,{\tiny[75,79]} & \underline{87.1}\,{\tiny[84,90]} & \underline{91.4}\,{\tiny[89,93]} & \underline{91.4}\,{\tiny[90,93]} & \underline{92.5}\,{\tiny[91,94]} & \underline{88.6}\,{\tiny[87,90]} & \underline{80.7}\,{\tiny[78,83]} & \textbf{92.7}\,{\tiny[90,95]} & \underline{93.5}\,{\tiny[92,95]} & \underline{89.4}\,{\tiny[87,92]} & \underline{87.7}\,{\tiny[85,90]} \\
EgoHand-v1 + RT-DETR & 77.5\,{\tiny[76,79]} & -- & 76.3\,{\tiny[73,80]} & 62.7\,{\tiny[59,66]} & 73.5\,{\tiny[69,78]} & 75.9\,{\tiny[74,78]} & 79.8\,{\tiny[78,82]} & 80.4\,{\tiny[79,82]} & 76.1\,{\tiny[74,78]} & 42.9\,{\tiny[38,47]} & 68.0\,{\tiny[61,74]} & 82.8\,{\tiny[79,86]} & 75.2\,{\tiny[71,79]} & 72.9\,{\tiny[69,77]} \\
HaWoR & 75.5\,{\tiny[74,77]} & -- & 76.9\,{\tiny[74,80]} & 53.8\,{\tiny[50,57]} & 74.3\,{\tiny[70,79]} & 77.8\,{\tiny[75,80]} & 76.8\,{\tiny[74,79]} & 79.4\,{\tiny[77,81]} & 75.3\,{\tiny[73,78]} & 51.3\,{\tiny[47,56]} & 57.3\,{\tiny[51,64]} & 79.4\,{\tiny[76,83]} & 77.9\,{\tiny[74,82]} & 70.6\,{\tiny[67,75]} \\
WiLoR & 79.4\,{\tiny[78,81]} & -- & 75.9\,{\tiny[72,79]} & 67.0\,{\tiny[64,70]} & 79.1\,{\tiny[75,83]} & 81.4\,{\tiny[79,84]} & 79.8\,{\tiny[77,83]} & 82.1\,{\tiny[80,84]} & 80.7\,{\tiny[78,83]} & 54.7\,{\tiny[51,59]} & 59.2\,{\tiny[52,66]} & 82.3\,{\tiny[78,86]} & 80.8\,{\tiny[77,85]} & 75.1\,{\tiny[71,79]} \\
HaMeR & 86.1\,{\tiny[85,87]} & -- & 83.1\,{\tiny[80,86]} & 78.0\,{\tiny[76,80]} & 84.9\,{\tiny[82,88]} & 88.6\,{\tiny[87,90]} & 87.6\,{\tiny[86,89]} & 85.6\,{\tiny[84,87]} & 84.2\,{\tiny[83,86]} & 79.4\,{\tiny[77,81]} & 82.0\,{\tiny[79,85]} & 87.8\,{\tiny[85,90]} & 81.9\,{\tiny[78,85]} & 84.9\,{\tiny[82,87]} \\
ACE-Ego-Hand & 64.2\,{\tiny[62,66]} & -- & 60.4\,{\tiny[56,65]} & 44.9\,{\tiny[42,48]} & 67.6\,{\tiny[63,72]} & 65.9\,{\tiny[62,70]} & 56.6\,{\tiny[53,61]} & 65.9\,{\tiny[64,68]} & 68.5\,{\tiny[66,71]} & 49.3\,{\tiny[45,53]} & 62.8\,{\tiny[58,68]} & 71.3\,{\tiny[67,75]} & 71.9\,{\tiny[68,75]} & 62.7\,{\tiny[58,67]} \\
MINT & 74.4\,{\tiny[73,76]} & -- & 76.6\,{\tiny[73,80]} & 63.4\,{\tiny[60,67]} & 66.2\,{\tiny[62,70]} & 78.3\,{\tiny[76,81]} & 82.1\,{\tiny[80,84]} & 75.7\,{\tiny[74,77]} & 70.0\,{\tiny[68,72]} & 54.4\,{\tiny[50,58]} & 66.5\,{\tiny[61,72]} & 76.0\,{\tiny[73,79]} & 65.8\,{\tiny[62,69]} & 67.1\,{\tiny[63,71]} \\
ViDiHand2 & 88.2\,{\tiny[87,89]} & -- & \textbf{90.1}\,{\tiny[87,92]} & \textbf{79.5}\,{\tiny[77,82]} & 86.2\,{\tiny[83,89]} & 90.7\,{\tiny[89,93]} & 90.3\,{\tiny[88,92]} & 88.8\,{\tiny[88,90]} & 87.9\,{\tiny[87,89]} & 77.3\,{\tiny[74,80]} & 75.7\,{\tiny[70,81]} & 91.8\,{\tiny[90,94]} & 86.3\,{\tiny[83,89]} & 87.4\,{\tiny[85,90]} \\
\bottomrule
\end{tabular}}
\end{table*}

\begin{table*}[!htbp]
\centering
\caption{\textbf{Recall on sublabels and partly hidden hands (\%).} Left view, IoU 0.5; brackets: 95\,\% session-bootstrap intervals. Headers give clips and sessions. $\dagger$: fewer than 30 sessions, not ranked. Other rankings separate detectors and pipelines.}
\label{tab:cond_sub_ci}
\tiny
\setlength{\tabcolsep}{2pt}
\resizebox{\textwidth}{!}{%
\begin{tabular}{lcccccccc}
\toprule
\textbf{System} & \makecell{Partly hidden\\(hand--object)} & \makecell{Cut by\\the border} & \makecell{Enters\\or leaves} & \makecell{Low\\light} & \makecell{Over-\\exposed} & \makecell{Low\\resolution$^\dagger$} & \makecell{Fast head\\motion} & \makecell{Motion\\blur$^\dagger$} \\
\textit{clips / sessions} & 782 / 558 & 475 / 334 & 1077 / 512 & 184 / 111 & 147 / 125 & 30 / 27 & 198 / 131 & 18 / 17 \\
\midrule
RopediaXHand-Detector & \textbf{94.4}\,{\tiny[93,95]} & \textbf{93.2}\,{\tiny[91,95]} & \textbf{91.4}\,{\tiny[90,93]} & \textbf{92.4}\,{\tiny[89,95]} & \textbf{99.3}\,{\tiny[99,100]} & 77.1\,{\tiny[69,85]} & \textbf{91.7}\,{\tiny[89,94]} & 87.3\,{\tiny[77,95]} \\
Hands23 & \underline{85.0}\,{\tiny[83,87]} & \underline{89.7}\,{\tiny[88,92]} & \underline{84.5}\,{\tiny[83,86]} & 81.9\,{\tiny[77,87]} & \underline{97.7}\,{\tiny[97,99]} & 66.3\,{\tiny[57,76]} & \underline{85.4}\,{\tiny[83,88]} & 78.2\,{\tiny[68,86]} \\
RTMW whole-body & 83.2\,{\tiny[82,85]} & 87.3\,{\tiny[85,89]} & 84.3\,{\tiny[83,86]} & \underline{83.9}\,{\tiny[80,88]} & 97.4\,{\tiny[96,98]} & 66.0\,{\tiny[58,75]} & 84.1\,{\tiny[81,87]} & 78.6\,{\tiny[66,87]} \\
WiLoR detector & 78.7\,{\tiny[76,81]} & 83.7\,{\tiny[81,87]} & 78.0\,{\tiny[76,80]} & 72.0\,{\tiny[65,79]} & 95.7\,{\tiny[94,97]} & 52.6\,{\tiny[41,65]} & 75.9\,{\tiny[72,80]} & 56.2\,{\tiny[44,67]} \\
NVIDIA RT-DETR, raw & 70.9\,{\tiny[69,73]} & 76.5\,{\tiny[74,79]} & 68.5\,{\tiny[66,71]} & 65.8\,{\tiny[60,72]} & 92.6\,{\tiny[91,94]} & 48.8\,{\tiny[38,61]} & 69.9\,{\tiny[66,74]} & 51.2\,{\tiny[41,61]} \\
NVIDIA RT-DETR, per-frame mode & 69.9\,{\tiny[68,72]} & 75.4\,{\tiny[72,78]} & 67.4\,{\tiny[65,70]} & 64.7\,{\tiny[59,71]} & 91.7\,{\tiny[90,94]} & 47.3\,{\tiny[36,60]} & 68.7\,{\tiny[65,73]} & 48.8\,{\tiny[39,59]} \\
MediaPipe Hands & 40.5\,{\tiny[38,43]} & 47.2\,{\tiny[44,50]} & 41.2\,{\tiny[39,43]} & 37.8\,{\tiny[32,44]} & 59.9\,{\tiny[56,64]} & 23.8\,{\tiny[13,36]} & 43.4\,{\tiny[40,47]} & 33.0\,{\tiny[22,43]} \\
InterFormer (EgoHOS) & 12.8\,{\tiny[11,15]} & 29.1\,{\tiny[26,32]} & 23.2\,{\tiny[22,25]} & 9.6\,{\tiny[7,12]} & 13.1\,{\tiny[10,16]} & 10.3\,{\tiny[6,16]} & 17.7\,{\tiny[15,20]} & 21.5\,{\tiny[15,31]} \\
\midrule
RopediaXHand-Stereo & \textbf{95.3}\,{\tiny[94,96]} & \textbf{91.5}\,{\tiny[89,93]} & \textbf{89.5}\,{\tiny[88,91]} & \textbf{92.1}\,{\tiny[89,95]} & \textbf{99.4}\,{\tiny[99,100]} & 74.7\,{\tiny[65,84]} & \textbf{90.6}\,{\tiny[88,93]} & 83.5\,{\tiny[73,91]} \\
RopediaXHand-Mono & \underline{92.7}\,{\tiny[91,94]} & \underline{90.1}\,{\tiny[88,92]} & \underline{86.9}\,{\tiny[85,89]} & \underline{91.0}\,{\tiny[88,94]} & \underline{98.2}\,{\tiny[97,99]} & 74.4\,{\tiny[65,83]} & \underline{88.0}\,{\tiny[85,91]} & 80.8\,{\tiny[71,88]} \\
EgoHand-v1 + RT-DETR & 77.4\,{\tiny[76,79]} & 79.2\,{\tiny[76,82]} & 73.3\,{\tiny[71,76]} & 73.7\,{\tiny[68,79]} & 95.3\,{\tiny[94,97]} & 55.2\,{\tiny[43,68]} & 73.5\,{\tiny[69,78]} & 59.5\,{\tiny[47,70]} \\
HaWoR & 77.1\,{\tiny[75,79]} & 78.4\,{\tiny[75,82]} & 72.6\,{\tiny[70,75]} & 68.5\,{\tiny[62,75]} & 93.8\,{\tiny[92,96]} & 49.7\,{\tiny[38,62]} & 71.3\,{\tiny[67,75]} & 55.8\,{\tiny[43,67]} \\
WiLoR & 78.9\,{\tiny[77,81]} & 83.8\,{\tiny[81,87]} & 78.1\,{\tiny[76,81]} & 72.1\,{\tiny[66,79]} & 95.7\,{\tiny[94,97]} & 52.7\,{\tiny[41,65]} & 75.9\,{\tiny[72,80]} & 56.2\,{\tiny[44,67]} \\
HaMeR & 82.9\,{\tiny[81,84]} & 85.7\,{\tiny[84,88]} & 82.6\,{\tiny[81,84]} & 82.1\,{\tiny[78,86]} & 96.2\,{\tiny[95,97]} & 66.0\,{\tiny[58,74]} & 85.2\,{\tiny[83,88]} & 80.7\,{\tiny[69,89]} \\
ACE-Ego-Hand & 62.1\,{\tiny[60,65]} & 70.7\,{\tiny[68,73]} & 66.3\,{\tiny[64,69]} & 62.0\,{\tiny[56,68]} & 84.7\,{\tiny[82,87]} & 41.9\,{\tiny[31,53]} & 62.5\,{\tiny[58,67]} & 62.5\,{\tiny[49,74]} \\
MINT & 75.1\,{\tiny[73,77]} & 75.5\,{\tiny[73,78]} & 66.4\,{\tiny[65,68]} & 70.0\,{\tiny[65,74]} & 83.9\,{\tiny[80,88]} & 59.7\,{\tiny[49,70]} & 67.6\,{\tiny[63,71]} & 58.9\,{\tiny[44,72]} \\
ViDiHand2 & 87.0\,{\tiny[86,88]} & 89.4\,{\tiny[87,91]} & 86.4\,{\tiny[85,88]} & 88.6\,{\tiny[85,92]} & 97.4\,{\tiny[96,99]} & 70.1\,{\tiny[60,80]} & 87.6\,{\tiny[85,90]} & 84.0\,{\tiny[74,91]} \\
\bottomrule
\end{tabular}}
\end{table*}

\subsubsection{Detection diagnostics}
\label{app:detdiagnostics}
\begin{table}[!htbp]
\centering
\caption{\textbf{Additional whole-benchmark results.} AP50 all includes labelled other-person hands. Source recalls use 1{,}507 Xperience-10M and 2{,}093 Ropedia clips. Identity switches are per 100 successive matched observations with track identities. Bold/underline: best/second within detectors and pipelines.}
\label{tab:detroster_more}
\scriptsize
\setlength{\tabcolsep}{3pt}
\begin{tabular}{lcccc}
\toprule
\textbf{System} & \makecell{AP50\\all} & \makecell{Recall\\Xperience-10M} & \makecell{Recall\\Ropedia} & \makecell{ID switches\\/100} \\
\midrule
\multicolumn{5}{l}{\textit{Full pipelines}} \\
RopediaXHand-Stereo & n/a & \textbf{83.4} & \textbf{97.3} & \textbf{0.07} \\
RopediaXHand-Mono & n/a & 80.3 & \underline{95.8} & \underline{0.18} \\
EgoHand-v1 + RT-DETR & n/a & 65.4 & 84.1 & 1.76 \\
HaWoR & n/a & 60.9 & 83.4 & 0.55 \\
WiLoR & \underline{75.5} & 66.2 & 86.4 & n/a \\
HaMeR & 73.8 & 79.9 & 89.5 & n/a \\
ACE-Ego-Hand & 40.1 & 44.6 & 74.8 & 0.28 \\
MINT & 60.2 & 68.6 & 77.5 & 0.29 \\
ViDiHand2 & \textbf{75.8} & \underline{82.8} & 91.1 & \underline{0.18} \\
\midrule
\multicolumn{5}{l}{\textit{Detectors}} \\
RopediaXHand-Detector & \textbf{95.0} & \textbf{86.2} & \textbf{97.3} & n/a \\
Hands23 & \underline{87.2} & 78.2 & \underline{91.3} & n/a \\
RTMW whole-body & 73.9 & \underline{78.7} & 90.8 & n/a \\
WiLoR detector & 77.1 & 66.2 & 86.3 & n/a \\
NVIDIA RT-DETR, raw & 65.5 & 59.4 & 78.7 & n/a \\
NVIDIA RT-DETR, per-frame mode & 60.6 & 58.1 & 77.9 & n/a \\
MediaPipe Hands & n/a & 42.4 & 47.5 & n/a \\
InterFormer (EgoHOS) & 2.8 & 14.7 & 15.5 & n/a \\
\bottomrule
\end{tabular}
\end{table}

\subsection{Matching, Output and Ownership Checks}
\label{app:morediag}
Looser matching separates missed hands from disagreement about box extent (Table~\ref{tab:matchrule}). At IoU~0.3, Stereo and ViDiHand2 reach 93.4\,\% and 94.5\,\% wearer recall, while their unmatched-output rates remain 2.9\,\% and 27.1\,\%. With common projected-joint boxes padded by 15\,\%, unmatched rates are 6.4\,\% for Stereo, 9.6\,\% for Mono and 32.7\,\% for ViDiHand2 (Table~\ref{tab:boxconv}). These are agreement measures against the available labels; Appendix~\ref{app:unmatched_audit} documents unlabelled bystander hands.

Table~\ref{tab:owner} separates owner accuracy from the rate at which a system outputs labelled other-person hands. Methods without ownership labels are not ranked on owner accuracy.
\begin{table*}[!htbp]
\centering
\caption{\textbf{Matching-rule sensitivity.} Same outputs and operating points, left view. Matching and ignore regions use the listed criterion. Unmatched-output rate and dropouts follow Appendix~\ref{app:metrics}. Bold/underline: best/second within detectors and pipelines.}
\label{tab:matchrule}
\scriptsize
\setlength{\tabcolsep}{3pt}
\begin{adjustbox}{max width=\textwidth}
\begin{tabular}{lcccccccccccc}
\toprule
& \multicolumn{3}{c}{Wearer recall (\%) $\uparrow$} & \multicolumn{3}{c}{Precision (\%) $\uparrow$} & \multicolumn{3}{c}{Unmatched-output rate (\%) $\downarrow$} & \multicolumn{3}{c}{Dropouts per track $\downarrow$} \\
\cmidrule(lr){2-4}\cmidrule(lr){5-7}\cmidrule(lr){8-10}\cmidrule(lr){11-13}
\textbf{System} & IoU 0.5 & IoU 0.3 & Centre & IoU 0.5 & IoU 0.3 & Centre & IoU 0.5 & IoU 0.3 & Centre & IoU 0.5 & IoU 0.3 & Centre \\
\midrule
\multicolumn{13}{l}{\textit{Full pipelines}} \\
\baselinestereo{} & \textbf{92.5} & \underline{93.4} & \underline{93.6} & \textbf{97.9} & \textbf{99.1} & \textbf{99.2} & \textbf{5.2} & \textbf{2.9} & \textbf{2.7} & \textbf{0.37} & \textbf{0.28} & \textbf{0.26} \\
\baselinemono{} & \underline{90.4} & 92.3 & 92.5 & \underline{96.2} & \underline{98.3} & \underline{98.5} & \underline{8.3} & \underline{4.9} & \underline{4.6} & \underline{0.67} & 0.42 & 0.39 \\
EgoHand-v1 + RT-DETR & 77.5 & 84.3 & 84.8 & 59.1 & 64.5 & 65.0 & 92.8 & 91.2 & 91.0 & 1.62 & 1.03 & 1.01 \\
HaWoR & 75.5 & 77.2 & 77.3 & 87.4 & 90.3 & 90.6 & 23.1 & 18.6 & 18.1 & 1.77 & 1.62 & 1.63 \\
WiLoR & 79.4 & 83.8 & 83.9 & 75.2 & 80.5 & 80.6 & 34.8 & 27.3 & 26.9 & 2.04 & 1.44 & 1.44 \\
HaMeR & 86.1 & 89.9 & 90.6 & 64.1 & 66.8 & 67.4 & 56.9 & 55.3 & 54.9 & 1.73 & 1.21 & 1.11 \\
ACE-Ego-Hand & 64.2 & 88.1 & 90.1 & 64.4 & 88.7 & 90.8 & 45.2 & 23.8 & 20.7 & 3.07 & 0.80 & 0.61 \\
MINT & 74.4 & 87.1 & 88.1 & 72.3 & 85.2 & 86.5 & 44.9 & 33.0 & 31.6 & 1.77 & 0.66 & 0.60 \\
ViDiHand2 & 88.2 & \textbf{94.5} & \textbf{95.0} & 84.5 & 90.9 & 91.4 & 32.7 & 27.1 & 26.1 & 0.93 & \underline{0.30} & \underline{0.29} \\
\midrule
\multicolumn{13}{l}{\textit{Detectors}} \\
RopediaXHand-Detector & \textbf{93.4} & \textbf{94.2} & \textbf{94.4} & \underline{95.3} & \underline{95.9} & \underline{96.1} & \underline{11.8} & \underline{10.7} & \underline{10.4} & \textbf{0.48} & \textbf{0.39} & \textbf{0.38} \\
Hands23 & \underline{86.8} & 88.1 & 88.4 & 80.3 & 81.7 & 81.9 & 29.2 & 27.8 & 27.7 & 1.25 & 1.12 & 1.11 \\
RTMW whole-body & 86.6 & \underline{91.2} & \underline{91.4} & 57.0 & 59.9 & 60.1 & 62.6 & 60.9 & 60.7 & 1.77 & \underline{1.03} & \underline{1.05} \\
WiLoR detector & 79.3 & 83.7 & 83.9 & 75.2 & 80.5 & 80.7 & 34.7 & 27.2 & 26.8 & 2.05 & 1.45 & 1.45 \\
NVIDIA RT-DETR, raw & 72.0 & 79.5 & 80.2 & 77.1 & 85.5 & 86.3 & 37.2 & 27.4 & 26.4 & 2.37 & 1.68 & 1.70 \\
NVIDIA RT-DETR, per-frame mode & 71.0 & 78.5 & 79.2 & 74.7 & 82.9 & 83.7 & 46.5 & 37.9 & 36.9 & 2.65 & 2.03 & 2.05 \\
MediaPipe Hands & 45.7 & 46.4 & 46.4 & \textbf{96.3} & \textbf{97.8} & \textbf{97.9} & \textbf{3.0} & \textbf{2.1} & \textbf{2.0} & 3.71 & 3.68 & 3.68 \\
InterFormer (EgoHOS) & 15.2 & 26.4 & 26.4 & 13.4 & 23.3 & 23.4 & 84.9 & 77.0 & 79.8 & \underline{1.24} & 1.23 & 1.69 \\
\bottomrule
\end{tabular}
\end{adjustbox}
\end{table*}

\begin{table}[!htbp]
\centering
\caption{\textbf{Box-convention sensitivity.} Same predictions, left view; $^\dagger$: box used in the main results. Projected-joint boxes use the indicated padding per side. Bold/underline rank the common projected-joints +15\,\% rows.}
\label{tab:boxconv}
\scriptsize
\setlength{\tabcolsep}{3pt}
\begin{tabular}{llcccc}
\toprule
\textbf{System} & \textbf{Box around the output} & \makecell{Wearer recall\\IoU 0.5 (\%)} & \makecell{Wearer recall\\IoU 0.3 (\%)} & \makecell{Precision\\IoU 0.5 (\%)} & \makecell{Unmatched-output\\rate (\%)} \\
\midrule
\baselinestereo{} & pipeline box$^\dagger$ & 92.5 & 93.4 & 97.9 & 5.2 \\
 & projected joints + 15\,\% & \textbf{90.5} & \underline{93.3} & \textbf{95.8} & \textbf{6.4} \\
\addlinespace[2pt]
\baselinemono{} & pipeline box$^\dagger$ & 90.4 & 92.3 & 96.2 & 8.3 \\
 & projected joints + 15\,\% & \underline{88.8} & 92.2 & \underline{94.4} & \underline{9.6} \\
\addlinespace[2pt]
WiLoR & detector box$^\dagger$ & 79.4 & 83.8 & 75.2 & 34.8 \\
 & projected joints + 15\,\% & 81.5 & 83.8 & 78.4 & 28.7 \\
\addlinespace[2pt]
HaMeR & box of its 2D keypoint detections & 57.1 & 85.5 & 42.5 & 70.4 \\
 & projected joints + 15\,\%$^\dagger$ & 86.1 & 89.9 & 64.1 & 56.9 \\
\addlinespace[2pt]
ACE-Ego-Hand & projected joints, tight & 20.7 & 73.9 & 21.1 & 72.0 \\
 & projected joints + 15\,\%$^\dagger$ & 64.2 & 88.1 & 64.4 & 45.2 \\
 & + 30\,\% & 72.3 & 88.7 & 72.6 & 38.8 \\
 & + 50\,\% & 50.6 & 84.9 & 50.7 & 56.7 \\
\addlinespace[2pt]
MINT & projected joints, tight & 66.5 & 84.8 & 65.5 & 47.6 \\
 & projected joints + 15\,\%$^\dagger$ & 74.4 & 87.1 & 72.3 & 44.9 \\
 & + 30\,\% & 51.5 & 85.6 & 49.9 & 62.2 \\
 & + 50\,\% & 5.6 & 67.0 & 5.4 & 91.0 \\
\addlinespace[2pt]
ViDiHand2 & projected joints, tight & 81.3 & 92.7 & 80.2 & 29.4 \\
 & projected joints + 15\,\%$^\dagger$ & 88.2 & \textbf{94.5} & 84.5 & 32.7 \\
 & + 30\,\% & 71.7 & 92.9 & 68.7 & 47.5 \\
 & + 50\,\% & 8.6 & 81.6 & 8.3 & 92.9 \\
\bottomrule
\end{tabular}
\end{table}

\begin{table*}[!htbp]
\centering
\caption{\textbf{Ownership and outputs on labelled other-person hands.} Left view, IoU 0.5. Output: explicit owner label; implied: wearer-only pipeline; none: no owner assignment. $\dagger$: outputs on other-person hands, without an ownership claim; not ranked. Brackets: 95\,\% session-bootstrap intervals. Bold/underline: best/second within detectors and pipelines.}
\label{tab:owner}
\scriptsize
\setlength{\tabcolsep}{3pt}
\begin{adjustbox}{max width=\textwidth}
\begin{tabular}{llcccc}
\toprule
& & \multicolumn{2}{c}{Whole benchmark} & \multicolumn{2}{c}{Bystander clips} \\
\cmidrule(lr){3-4}\cmidrule(lr){5-6}
\textbf{System} & \textbf{Owner label} & \makecell{Owner\\accuracy (\%) $\uparrow$} & \makecell{Other-person hands\\output as wearer (\%) $\downarrow$} & \makecell{Owner\\accuracy (\%) $\uparrow$} & \makecell{Other-person hands\\output as wearer (\%) $\downarrow$} \\
\midrule
\multicolumn{6}{l}{\textit{Full pipelines}} \\
\baselinestereo{} & implied & 98.9\,{\tiny[98.6, 99.2]} & 9.0\,{\tiny[7.3, 10.9]} & 93.7\,{\tiny[92.4, 95.0]} & 8.7\,{\tiny[7.1, 10.4]} \\
\baselinemono{} & implied & 98.8\,{\tiny[98.4, 99.2]} & 9.5\,{\tiny[7.5, 11.8]} & 93.3\,{\tiny[91.6, 94.9]} & 9.2\,{\tiny[7.2, 11.3]} \\
EgoHand-v1 + RT-DETR & implied & 99.0\,{\tiny[98.5, 99.4]} & 7.0\,{\tiny[4.6, 9.7]} & 94.2\,{\tiny[91.7, 96.5]} & 6.4\,{\tiny[4.0, 9.3]} \\
HaWoR & implied & 93.5\,{\tiny[91.9, 94.9]} & 47.4\,{\tiny[42.9, 53.2]} & 65.3\,{\tiny[61.6, 68.7]} & 47.3\,{\tiny[42.4, 53.7]} \\
WiLoR & none & n/a & 74.9\,{\tiny[71.8, 78.2]}$^\dagger$ & n/a & 75.3\,{\tiny[71.9, 78.4]}$^\dagger$ \\
HaMeR & none & n/a & 93.6\,{\tiny[92.3, 94.7]}$^\dagger$ & n/a & 93.9\,{\tiny[92.7, 94.9]}$^\dagger$ \\
ACE-Ego-Hand & implied & \textbf{99.7}\,{\tiny[99.6, 99.8]} & \textbf{1.6}\,{\tiny[1.1, 2.0]} & \textbf{97.9}\,{\tiny[97.0, 98.7]} & \textbf{1.6}\,{\tiny[1.1, 2.1]} \\
MINT & implied & 99.4\,{\tiny[99.1, 99.6]} & 4.2\,{\tiny[2.8, 5.9]} & 95.9\,{\tiny[94.3, 97.3]} & 4.5\,{\tiny[2.9, 6.2]} \\
ViDiHand2 & implied & \underline{99.6}\,{\tiny[99.3, 99.8]} & \underline{3.4}\,{\tiny[2.1, 4.9]} & \underline{97.4}\,{\tiny[96.2, 98.5]} & \underline{3.5}\,{\tiny[2.1, 4.9]} \\
\midrule
\multicolumn{6}{l}{\textit{Detectors}} \\
RopediaXHand-Detector & output & 96.8\,{\tiny[96.1, 97.6]} & 27.9\,{\tiny[23.9, 32.9]} & 88.1\,{\tiny[86.1, 89.8]} & 26.6\,{\tiny[22.7, 31.0]} \\
Hands23 & none & n/a & 88.8\,{\tiny[87.3, 90.2]}$^\dagger$ & n/a & 88.9\,{\tiny[87.4, 90.4]}$^\dagger$ \\
RTMW whole-body & none & n/a & 94.0\,{\tiny[92.9, 94.9]}$^\dagger$ & n/a & 94.0\,{\tiny[93.0, 95.1]}$^\dagger$ \\
WiLoR detector & none & n/a & 74.9\,{\tiny[71.8, 78.2]}$^\dagger$ & n/a & 75.3\,{\tiny[71.9, 78.4]}$^\dagger$ \\
NVIDIA RT-DETR, raw & none & n/a & 6.0\,{\tiny[3.7, 8.7]}$^\dagger$ & n/a & 5.4\,{\tiny[3.0, 8.1]}$^\dagger$ \\
NVIDIA RT-DETR, per-frame mode & none & n/a & 5.0\,{\tiny[3.2, 7.3]}$^\dagger$ & n/a & 4.5\,{\tiny[2.5, 6.7]}$^\dagger$ \\
MediaPipe Hands & none & n/a & 15.7\,{\tiny[13.1, 18.8]}$^\dagger$ & n/a & 15.8\,{\tiny[13.0, 19.1]}$^\dagger$ \\
InterFormer (EgoHOS) & none & n/a & 2.1\,{\tiny[1.3, 3.2]}$^\dagger$ & n/a & 1.9\,{\tiny[1.1, 2.9]}$^\dagger$ \\
\bottomrule
\end{tabular}
\end{adjustbox}
\end{table*}

\runin{Presence-threshold sensitivity.}\label{app:operating}
Raising ViDiHand2's presence threshold from 0.05 to 0.9 reduces its unmatched-output rate from 32.7\,\% to 19.3\,\%, at wearer recall of 87.6\,\%. Mono has an unmatched-output rate of 8.3\,\% at 90.4\,\% recall. The difference therefore persists at the stricter external operating point.

\subsection{2D keypoint accuracy on the benchmark}
\label{app:pck}

The non-glove analysis uses 69{,}838 eligible hand-frames in 1{,}913 clips. Table~\ref{tab:pck_full} reports common-match PCK at three thresholds, with PCK@0.1 breakdowns by source and visibility. Table~\ref{tab:pck_cond} gives common-set PCK@0.1 on the non-glove clips by hard condition for the conditions with at least 200 hand-frames matched by all nine pipelines. On reviewer-edited keypoints alone, Stereo's differences from the best external pipeline under walking, low light, hands cut by the border, hand--object occlusion and bystander clips have 95\,\% intervals that include zero; under fast head motion HaMeR leads by 8.4 points [3.7, 13.6].

\begin{table*}[!htbp]
\centering
\caption{\textbf{Non-glove PCK by threshold, source and visibility.} Eligible pool: 69{,}838 hand-frames in 1{,}913 clips; 31{,}061 edited. Each column uses its nine-pipeline common matches: all 16{,}250; edited 6{,}226; Xperience-10M 9{,}917; Ropedia 6{,}333; visible 9{,}964; partly hidden 6{,}285. Brackets: 95\,\% session-bootstrap intervals. Bold/underline: best/second.}
\label{tab:pck_full}
\scriptsize
\setlength{\tabcolsep}{3pt}
\begin{adjustbox}{max width=\textwidth}
\begin{tabular}{lcccccccccc}
\toprule
 & \multicolumn{3}{c}{\textbf{All eligible references}} & \multicolumn{3}{c}{\textbf{Edited}} & \multicolumn{4}{c}{\textbf{PCK@0.1 by subset (all eligible references)}} \\
\cmidrule(lr){2-4}\cmidrule(lr){5-7}\cmidrule(lr){8-11}
\textbf{System} & \makecell{PCK\\@0.05 $\uparrow$} & \makecell{PCK\\@0.1 $\uparrow$} & \makecell{PCK\\@0.15 $\uparrow$} & \makecell{PCK\\@0.05 $\uparrow$} & \makecell{PCK\\@0.1 $\uparrow$} & \makecell{PCK\\@0.15 $\uparrow$} & \makecell{Xperience-\\10M $\uparrow$} & \makecell{Ropedia\\$\uparrow$} & \makecell{Visible\\$\uparrow$} & \makecell{Partly\\hidden $\uparrow$} \\
\midrule
RopediaXHand-Stereo & \textbf{56.0} & \textbf{79.1}\,{\tiny[77, 81]} & \textbf{88.6} & \textbf{38.3} & \textbf{65.2}\,{\tiny[62, 68]} & \textbf{80.1} & \underline{79.0} & \textbf{79.3} & \textbf{82.7} & \textbf{73.4} \\
RopediaXHand-Mono & \underline{51.8} & 76.0\,{\tiny[74, 78]} & 86.9 & \underline{35.2} & 62.6\,{\tiny[59, 66]} & 78.2 & 75.2 & \underline{77.3} & 79.0 & \underline{71.3} \\
EgoHand-v1 + RT-DETR & 24.9 & 55.1\,{\tiny[53, 58]} & 73.0 & 19.8 & 46.9\,{\tiny[44, 50]} & 66.1 & 52.3 & 59.4 & 57.2 & 51.7 \\
HaWoR & 16.6 & 47.2\,{\tiny[45, 50]} & 69.6 & 14.4 & 41.7\,{\tiny[39, 45]} & 63.1 & 49.1 & 44.1 & 50.0 & 42.6 \\
WiLoR & 43.7 & 75.2\,{\tiny[73, 77]} & 87.4 & 31.8 & 62.2\,{\tiny[59, 65]} & 78.0 & 76.6 & 73.1 & 79.0 & 69.3 \\
HaMeR & 46.8 & \underline{77.0}\,{\tiny[75, 79]} & \underline{88.2} & 34.7 & \underline{64.6}\,{\tiny[62, 68]} & \underline{79.5} & \textbf{79.2} & 73.6 & \underline{80.6} & 71.2 \\
ACE-Ego-Hand & 7.3 & 26.3\,{\tiny[25, 28]} & 48.9 & 6.6 & 23.7\,{\tiny[22, 26]} & 44.2 & 24.8 & 28.6 & 26.2 & 26.5 \\
MINT & 9.0 & 29.5\,{\tiny[28, 31]} & 49.6 & 7.2 & 25.1\,{\tiny[23, 27]} & 43.9 & 33.1 & 23.9 & 31.7 & 26.0 \\
ViDiHand2 & 27.6 & 60.9\,{\tiny[58, 64]} & 78.8 & 21.8 & 52.0\,{\tiny[48, 55]} & 71.4 & 61.6 & 59.8 & 63.7 & 56.6 \\
\bottomrule
\end{tabular}
\end{adjustbox}
\end{table*}

\begin{table*}[!htbp]
\centering
\caption{\textbf{Non-glove common-match PCK@0.1 by condition.} Hands: matches shared by all nine pipelines. Conditions with fewer than 200 common matches are omitted. $\Delta$: Stereo minus HaMeR, the strongest external pipeline in each row; brackets: 95\,\% session-bootstrap intervals. Conditions overlap; bold/underline: best/second.}
\label{tab:pck_cond}
\scriptsize
\setlength{\tabcolsep}{3pt}
\begin{adjustbox}{max width=\textwidth}
\begin{tabular}{lrcccccccccc}
\toprule
\textbf{Condition} & \textbf{Hands} & \textbf{Stereo} & \textbf{Mono} & \makecell{\textbf{EgoHand-v1}\\\textbf{+ RT-DETR}} & \textbf{HaWoR} & \textbf{WiLoR} & \textbf{HaMeR} & \textbf{ACE-Ego-Hand} & \textbf{MINT} & \textbf{ViDiHand2} & \makecell{$\Delta$ Stereo $-$ HaMeR\\{[95\,\% CI]}} \\
\midrule
All eligible references & 16{,}250 & \textbf{79.1} & 76.0 & 55.1 & 47.2 & 75.2 & \underline{77.0} & 26.3 & 29.5 & 60.9 & $+$2.1 [$+$0.9, $+$3.3] \\
Walking & 1{,}107 & \textbf{83.7} & \underline{81.5} & 61.6 & 33.9 & 74.5 & 75.9 & 28.5 & 17.0 & 59.5 & $+$7.8 [$+$2.2, $+$13.1] \\
Low light & 529 & \textbf{80.8} & \underline{78.0} & 59.1 & 44.2 & 73.9 & 75.3 & 20.4 & 26.9 & 55.5 & $+$5.5 [$+$0.1, $+$9.8] \\
Cut by the border & 2{,}293 & \textbf{80.5} & \underline{78.4} & 55.7 & 44.7 & 75.0 & 76.2 & 31.4 & 25.0 & 63.5 & $+$4.4 [$+$1.5, $+$7.2] \\
Overexposed & 307 & \textbf{80.0} & 71.6 & 60.4 & 50.2 & 73.5 & \underline{75.9} & 23.9 & 30.1 & 61.1 & $+$4.1 [$+$1.1, $+$6.4] \\
Hand--object occlusion & 3{,}634 & \textbf{78.6} & \underline{76.4} & 56.5 & 47.4 & 74.0 & 75.0 & 29.9 & 28.1 & 60.8 & $+$3.6 [$+$1.6, $+$5.8] \\
Hand--hand overlap & 5{,}328 & \textbf{76.1} & \underline{73.4} & 54.7 & 43.8 & 72.1 & 73.2 & 24.2 & 28.9 & 54.7 & $+$2.9 [$+$1.0, $+$4.8] \\
One wearer hand & 1{,}954 & \textbf{85.1} & 80.4 & 53.6 & 53.8 & 78.8 & \underline{82.6} & 27.2 & 33.1 & 70.5 & $+$2.5 [$-$0.5, $+$4.9] \\
Partly hidden (per hand) & 6{,}285 & \textbf{73.4} & \underline{71.3} & 51.7 & 42.6 & 69.3 & 71.2 & 26.5 & 26.0 & 56.6 & $+$2.2 [$+$0.4, $+$4.0] \\
Hand-like distractors & 522 & \textbf{81.3} & 77.0 & 57.0 & 41.7 & 78.6 & \underline{79.3} & 26.2 & 22.2 & 54.1 & $+$2.0 [$-$1.4, $+$5.2] \\
Enters or leaves & 4{,}200 & \textbf{78.4} & 73.5 & 53.5 & 42.8 & 74.2 & \underline{77.2} & 27.4 & 25.3 & 60.3 & $+$1.2 [$-$0.8, $+$3.3] \\
Crossing & 2{,}505 & \textbf{82.2} & 80.9 & 58.1 & 52.2 & 79.4 & \underline{81.0} & 25.4 & 34.2 & 65.6 & $+$1.2 [$-$1.2, $+$3.5] \\
Bystander & 2{,}928 & \underline{81.7} & 78.5 & 54.6 & 54.5 & 80.0 & \textbf{82.8} & 27.7 & 33.6 & 68.2 & $-$1.0 [$-$3.8, $+$1.4] \\
Fast head motion & 863 & \underline{76.5} & 70.9 & 48.3 & 46.6 & 74.6 & \textbf{79.6} & 26.3 & 32.3 & 64.4 & $-$3.2 [$-$8.5, $+$1.5] \\
\bottomrule
\end{tabular}
\end{adjustbox}
\end{table*}

\clearpage
\section{Human Assessment Protocols}
\label{app:humanstudy}
\runin{Selection.} The study contains 600 five-second clips, 200 each from Lightwheel, GenRobot and Xperience-10M~\cite{lightwheel2026egosuite,genrobot2026humanego,ropedia2026xperience10m}. Candidates were sampled within mined condition pools and visually screened. It also includes 47 clips from an earlier comparison (14 Lightwheel, 33 GenRobot), selected to probe expected strengths (12) and weaknesses (35), mainly gloves and confusion with bystanders or feet. Xperience-10M contributes one clip per recording. The source mix is EgoStandard (137), EgoProStandard (44), EgoStandard-body (13), EgoProStandard-body (6), Gen-HumanEgo (124) and Gen-HumanWholeBody (76). The clip list records provenance and selection.

\runin{Presentation and graders.} Three graders independently score four anonymous panels in randomized positions, using the same left-view video and 21-joint rendering without boxes or confidence scores. Graders are members of the in-house quality-assurance team that reviewed the benchmark references. They receive training on the grading rubric but do not know panel identities. Grades range from 1 to 5 (5 best), reflecting the portion of the clip affected by missing, extra, swapped, misaligned or unstable hands. Cannot-judge reviews are excluded.

\runin{Inputs.} Released annotations are rendered as distributed; Xperience-10M labels come from the April 2026 pipeline. Stereo uses both cameras; Perceptron and EgoHand use monocular input. Perceptron outputs were obtained through its API on 5--21 November 2026, using native-resolution 15-second videos around each graded clip.

\runin{Aggregation.} Mean grades pool usable reviews. Paired differences and win/tie/loss counts first average grades within each clip; wins compare these means, not majority votes. Paired 95\,\% intervals use 2{,}000 clip-bootstrap resamples. The ratings assess perceived annotation quality on these selected clips rather than metric 3D accuracy or everyday failure frequency.

\runin{Agreement and sensitivity.} Krippendorff's interval $\alpha$ is 0.61 across all panels and 0.42 for Stereo. Of the 577 clips with three usable reviews, 40\,\% have unanimous agreement on the ordering of Stereo and Perceptron. Stereo's positive mean difference on every source persists when retaining only reviews that played all frames and took at least 90\,s, and when normalizing each grader's scores to z-scores.

\end{document}